\PassOptionsToPackage{headheight=50pt,headsep=0pt}{geometry}
\documentclass{style}
\usepackage{amsmath,amssymb}
\usepackage{adjustbox,flafter,needspace,wrapfig}
\ExplSyntaxOn
\prop_new:N \l_arxiv_here_prop
\prop_new:N \l_arxiv_after_prop
\prop_new:N \l_arxiv_body_prop
\tl_new:N \l_arxiv_source_tl
\tl_new:N \l_arxiv_text_tl

\NewDocumentCommand \PlaceFloat {m m m}
  {
    \tl_if_blank:nTF {#2}
      { \prop_put:Nnn \l_arxiv_here_prop {#1} {#3{#1}} }
      {
        \prop_put:Nnn \l_arxiv_here_prop {#1} {}
        \prop_put:Nnn \l_arxiv_after_prop {#2} {#3{#1}}
      }
  }
\NewDocumentCommand \ArxivLabel {m}
  {
    \label{#1}
    \prop_get:NnNT \l_arxiv_after_prop {#1} \l_tmpa_tl { \tl_use:N \l_tmpa_tl }
  }
\NewDocumentCommand \ArxivBody {m}
  {
    \prop_get:NnNTF \l_arxiv_body_prop {#1} \l_tmpa_tl
      { \tl_use:N \l_tmpa_tl }
      { \PackageError{arxiv}{Missing~float~#1}{Check~the~chapter~labels.} }
  }

\cs_new_protected:Npn \arxiv_scan:w #1 \begin #2
  {
    \tl_put_right:Nn \l_arxiv_text_tl {#1}
    \str_case:nnF {#2}
      {
        {arxivstop}{}
        {figure}  { \arxiv_take:n {#2} }
        {figure*} { \arxiv_take:n {#2} }
        {table*}  { \arxiv_take:n {#2} }
      }
      {
        \tl_put_right:Nn \l_arxiv_text_tl { \begin{#2} }
        \arxiv_scan:w
      }
  }
\NewDocumentCommand \arxiv_take:n {m o}
  { \IfValueTF{#2}{\arxiv_collect:nnnw {#1}{[#2]}{}}{\arxiv_collect:nnnw {#1}{}{}} }
\cs_new_protected:Npn \arxiv_collect:nnnw #1#2#3#4 \end #5
  {
    \str_if_eq:nnTF {#1}{#5}
      { \arxiv_store:nnn {#1}{#2}{#3#4} \arxiv_scan:w }
      { \arxiv_collect:nnnw {#1}{#2}{#3#4\end{#5}} }
  }
\cs_new:Npn \arxiv_key:w #1 \label #2 #3 \q_stop {#2}
\cs_new_protected:Npn \arxiv_store:nnn #1#2#3
  {
    \tl_set:Ne \l_tmpa_tl { \arxiv_key:w #3 \label{} \q_stop }
    \prop_get:NVNTF \l_arxiv_here_prop \l_tmpa_tl \l_tmpb_tl
      {
        \prop_put:NVn \l_arxiv_body_prop \l_tmpa_tl {#3}
        \tl_put_right:NV \l_arxiv_text_tl \l_tmpb_tl
      }
      { \tl_put_right:Nn \l_arxiv_text_tl { \begin{#1}#2#3\end{#1} } }
  }
\NewDocumentCommand \ArxivChapter {+m}
  {
    \tl_set:Nn \l_arxiv_source_tl {#1}
    \tl_clear:N \l_arxiv_text_tl
    \exp_after:wN \arxiv_scan:w \l_arxiv_source_tl \begin{arxivstop}
    \tl_replace_all:Nnn \l_arxiv_text_tl {\label} {\ArxivLabel}
    \tl_replace_all:Nnn \l_arxiv_text_tl {\subsection} {\Needspace{10\baselineskip}\subsection}
    \tl_replace_all:Nnn \l_arxiv_text_tl {\subsubsection} {\ArxivHeading}
    \tl_use:N \l_arxiv_text_tl
  }
\ExplSyntaxOff

\makeatletter
\newcommand{\ArxivHeading}[1]{%
  \@ifnextchar\ArxivLabel{\ArxivLabeledHeading{#1}}{\subsubsection{#1}}}
\def\ArxivLabeledHeading#1\ArxivLabel#2{%
  \ifstrequal{#2}{sec:history_memory_representations}{\FloatBarrier\Needspace{29\baselineskip}}{%
    \ifstrequal{#2}{sec:higgs_audiovisual_generation}{\Needspace{24\baselineskip}}{\Needspace{3.5\baselineskip}}}%
  \subsubsection{#1}\ArxivLabel{#2}}
\newcommand{\DuplexFig}{\@afterindenttrue\SideFig{20}}
\makeatother

\newcommand{\WideFig}[2][!ht]{%
  \par\begin{figure}[#1]\ArxivBody{#2}\end{figure}}
\newcommand{\InteractionLoop}[1]{%
  \begingroup\setlength{\intextsep}{9pt}\WideFig{#1}\endgroup}
\newcommand{\WideTable}[1]{%
  \par\begin{table}[!ht]\ArxivBody{#1}\end{table}}
\newcommand{\SideFig}[2]{%
  \par\begin{wrapfigure}[#1]{r}{.49\textwidth}%
    \vspace{-.5\baselineskip}%
    \setlength{\columnwidth}{\linewidth}%
    \captionsetup{font=small,skip=5pt}%
    \ArxivBody{#2}%
  \end{wrapfigure}}

\newsavebox{\MemoryBox}
\newcommand{\MemoryOverview}[1]{%
  \setlength{\intextsep}{10pt plus 2pt minus 2pt}%
  \setlength{\textfloatsep}{16pt plus 2pt minus 2pt}%
  \sbox{\MemoryBox}{\begin{minipage}{.47\textwidth}
    \captionsetup{type=figure,font=small,skip=5pt}%
    \ArxivBody{fig:memory_representations_compression}%
  \end{minipage}}%
  \WideFig{#1}}
\newcommand{\MemorySide}[1]{%
  \par\begin{wrapfigure}[25]{r}{\wd\MemoryBox}%
    \vspace{-.5\baselineskip}\usebox{\MemoryBox}%
  \end{wrapfigure}}

\PlaceFloat{fig:paper_overview}{}{\WideFig[ht]}
\PlaceFloat{fig:user_interaction_loop}{sec:core_technologies}{\InteractionLoop}
\PlaceFloat{tab:perception_control_methods}{sec:streaming_understanding_interaction}{\WideTable}
\PlaceFloat{fig:autoregressive_method_lineage}{sec:causal_streaming_generation}{\WideFig}
\PlaceFloat{fig:rolling_wavefront}{sec:generation_paradigms}{\WideFig[!t]}
\PlaceFloat{fig:memory_retrieval_updating}{sec:history_and_Memory}{\MemoryOverview}
\PlaceFloat{fig:memory_representations_compression}{sec:memory_construction_compression}{\MemorySide}
\PlaceFloat{tab:memory_methods}{sec:memory_retrieval_updating}{\WideTable}
\PlaceFloat{tab:realtime_acceleration_methods}{sec:real_time_generation}{\WideTable}

\PlaceFloat{tab:live_duplex_systems}{sec:higgs_realtime_duplex}{\WideTable}
\PlaceFloat{fig:higgs_duplex_pipeline}{sec:higgs_interaction_policies}{\DuplexFig}
\PlaceFloat{tab:digital_human_systems}{sec:digital_humans}{\WideTable}
\PlaceFloat{fig:streaming_editing_timeline}{sec:streaming_editing}{\WideFig}
\PlaceFloat{fig:gaming_timeline}{sec:interactive_world_model_and_gaming}{\WideFig}
\PlaceFloat{fig:embodied_roadmap}{sec:embodied_ai}{\WideFig}
\PlaceFloat{fig:wam_closed_loop}{}{\Needspace{28\baselineskip}\SideFig{26}}

\graphicspath{{figures/}}
\newcommand{\IEEEPARstart}[2]{#1#2}
\newcommand{\PaperTitleBreak}{\space}

\newcommand{\PaperTableBold}[1]{{\bfseries #1}}
\AtBeginEnvironment{tabular}{\let\textbf\PaperTableBold}
\BeforeBeginEnvironment{tabular}{\begin{adjustbox}{max width=\linewidth}}
\AfterEndEnvironment{tabular}{\end{adjustbox}}

\newcommand{\PaperTitle}{Perceive, Remember, Respond: Towards Interactive Streaming Video Generation}

\newcommand{\PaperAuthors}{Haoran Jia, Qingyu Shi, Ziye Li, Haiyi Qiu, Jinrong Zhang, Yueyi Sun, Fang Li, Kai Zou, Jinbin Bai, Xiangpeng Yang, Xingyuan Bu, Hualiang Wang, Kai Wang, Henghui Ding, Jason Li, Jianlong Wu, Yunhai Tong, Shuicheng Yan}

\newcommand{\PaperAbstract}{Interactive streaming video generation produces visual output incrementally within a closed loop. 
Users or agents can act on the output available so far, and the resulting control signals and environmental observations can influence subsequent frames.
Our work examines how models and runtime systems jointly support closed-loop interaction. 
We trace how systems interpret asynchronous inputs for online control, generate video causally from the information available, retain and retrieve scene state beyond the local context window, and schedule computation for real-time feedback.
Generation and playback schedules jointly determine when a new input can take effect. Even during smooth playback, frames already committed under an earlier control can delay the first visible response to a new one.
We compare how feedback operates in live video interaction, conversational digital humans, streaming video editing, playable world models, and embodied control. 
This comparison links response timing to each application's needs and examines how systems preserve an edit, maintain world state across revisits, or revise a robot's plan in light of observations acquired after execution.
We identify open problems in maintaining editable state and responding to feedback over extended interactions, and review datasets, benchmarks, and protocols for assessing control-to-display latency, control accuracy, and long-term consistency.
The project page is at \url{https://haoran-jia.github.io/Awesome-Interactive-Streaming-Video-Generation/}.
}

\newcommand{\PaperKeywords}{Interactive video generation, streaming generation,
causal generation, multimodal interaction.}

\title{\PaperTitle}
\author{\PaperAuthors}
\abstract{\PaperAbstract}
\checkdata[Keywords]{\PaperKeywords}
\hypersetup{pdftitle={\PaperTitle}}

\newcommand{\PaperOverviewRef}{Figs.~\ref{fig:generation_modes} and~\ref{fig:paper_overview}}

\begin{document}
\maketitle
\noindent\begin{minipage}{\linewidth}
  \captionsetup{type=figure,skip=7pt}
  \centering
  \includegraphics[width=\linewidth]{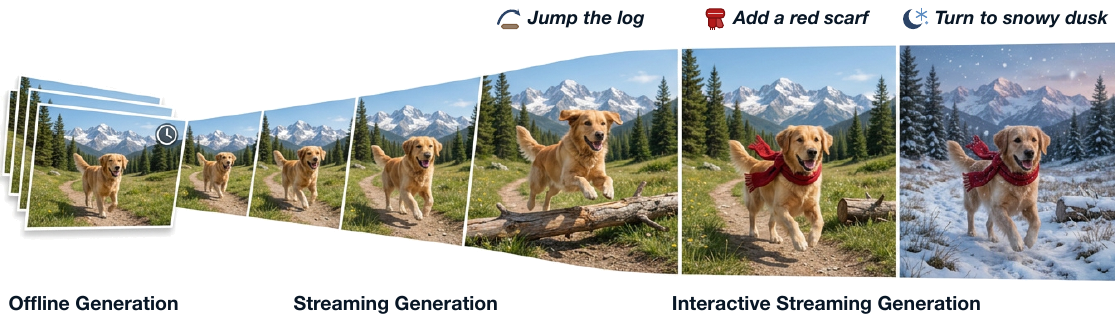}
  \caption{Three modes of video generation. Offline generation returns a complete clip, while streaming generation delivers frames incrementally. Interactive streaming generation lets viewers steer later frames as they watch. In this example, the viewer directs the dog to jump over a log, adds a red scarf, and requests a snowy scene at dusk.}
  \label{fig:generation_modes}
\end{minipage}\par
\newpage
\begingroup
  \setstretch{0.95}
  \setlength{\cftbeforesecskip}{4pt}
  \tableofcontents\par
\endgroup
\newpage
\section{Introduction}
\label{sec:introduction}
\ArxivChapter{%
\providecommand{\PaperOverviewRef}{Fig.~\ref{fig:paper_overview}}
\IEEEPARstart{O}{ffline} video generators typically synthesize a clip from conditioning information specified before generation begins~\cite{yang2024cogvideox,wan2025video,wang2024motionctrl}.
In a closed loop, observations and control signals continue to arrive during synthesis and can depend on earlier outputs and their consequences.
We use \emph{interactive streaming video generation} to describe this coupling between incremental video synthesis and online feedback (\PaperOverviewRef).
Streaming specifies when output becomes available. Interactivity specifies how feedback on the output produced so far can influence subsequent frames.
Responsiveness directly governs usability: added latency impairs direct-touch control~\cite{jota2013latency}, while conversational turn-taking peaks within 0--200\,ms across languages~\cite{stivers2009turntaking}.

\begin{figure*}[!t]
  \centering
  \includegraphics[width=\textwidth]{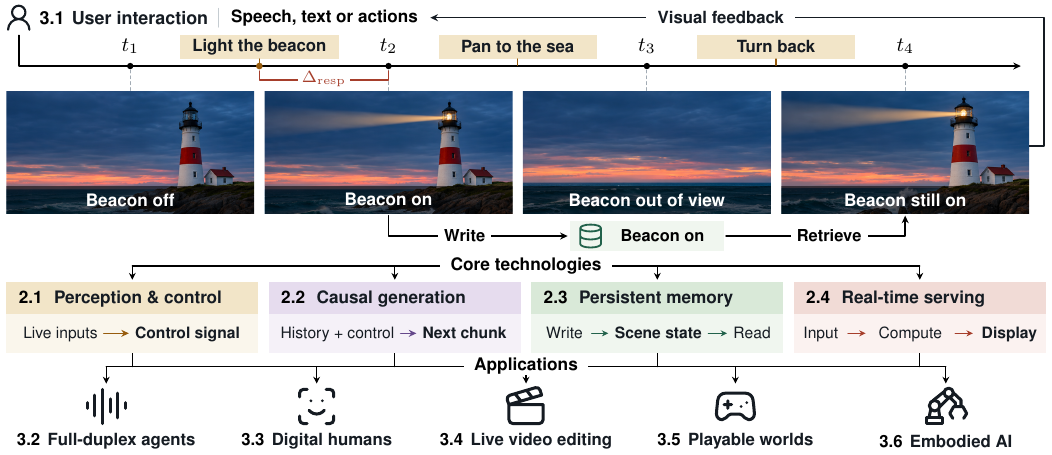}
  \caption{Overview of interactive streaming video generation and the survey taxonomy. The user asks the system to light the beacon. The control-to-display latency $\Delta_{\mathrm{resp}}$ measures the time from this command to the first displayed frame with the beacon lit. The system stores the new state before the camera pans out to sea. When the user turns back, the system retrieves that state and shows the beacon still lit. The lower panel links perception and control, causal generation, persistent memory, and real-time serving to five application areas.}
  \label{fig:paper_overview}
\end{figure*}

Interactive streaming requires four capabilities that correspond to distinct operations in the feedback loop (Fig.~\ref{fig:user_interaction_loop}).
At the input stage, \emph{perception and online control} require the system to interpret asynchronous user signals while generation continues. Streaming encoders map these signals to conditioning features and align them with the frames they can still influence~\cite{li2025gamecraft,boson2026higgsduplex}.
During synthesis, \emph{causal streaming generation} can be implemented with autoregressive diffusion over short video chunks. Each chunk is denoised using the controls received so far and the generated history, and training on the model's own rollouts helps limit error accumulation over successive chunks~\cite{yin2025causvid,huang2025selfforcing}.
Across chunks, \emph{history and persistent memory} retain state beyond the local context window. One approach writes representations of selected chunks to an archive and retrieves relevant entries by feature similarity or camera geometry, allowing earlier scene content to guide synthesis within a bounded context budget~\cite{zhang2026memoryforcing,hu2026longliverag,sun2025worldplay}.
At the output stage, systems support \emph{real-time serving and acceleration} by scheduling computation against per-frame playback deadlines~\cite{feng2025streamdiffusionv2}. Responsiveness is measured by control-to-display latency---the interval from input arrival to the first displayed frame reflecting it~\cite{streameval2026}. This interval includes input handling, waiting for the next uncommitted chunk boundary, generation and decoding, and playback buffering.

\begin{figure*}[t]
  \centering
  \includegraphics[width=\textwidth]{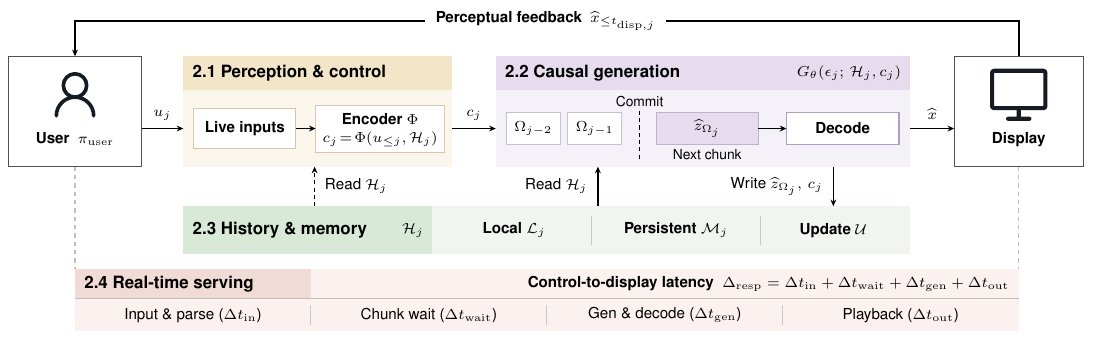}
  \caption{The user--system interaction loop. The user chooses input $u_j$ based on the frames displayed so far. The encoder combines inputs $u_{\leq j}$ with history $\mathcal H_j$ to form control $c_j$. The generator uses $c_j$ and $\mathcal H_j$ to produce the next uncommitted chunk. The system updates local and persistent memory and displays the decoded frames. The bottom row breaks down $\Delta_{\mathrm{resp}}$ into input processing, waiting for a chunk boundary, generation and decoding, and playback.}
  \label{fig:user_interaction_loop}
\end{figure*}

Existing surveys examine streaming multimodal understanding~\cite{yang2026onlineinteractors}, controllable and long-form video synthesis~\cite{ma2026controllable,li2024longvideo}, and efficient video diffusion~\cite{shao2026efficient}.
Closely related surveys cover interactive generative video~\cite{yu2025interactive} and interactive video world models and their evaluation~\cite{liu2026interactiveworld}.
An open issue across these areas is how to relate the capabilities of individual components to the behavior of a system under continuous feedback.
We take the closed-loop feedback cycle as the unit of analysis, linking modeling, memory, execution, and applications. We examine how decisions about perception, generation, memory, and execution jointly determine which frames a new input can affect, what prior state those frames preserve, and when the response becomes observable.

Section~\ref{sec:interactive_systems} examines closed-loop interaction across application domains, tracing how generated outputs inform subsequent actions and how user or environmental feedback shapes subsequent generation.
In direct scene manipulation and streaming video editing, users retain control during playback. Motion commands change how a generated scene evolves, while revised edit instructions change the transformation applied to an incoming video stream~\cite{shin2026motionstream,lyu2026rtrdit}.
In full-duplex interaction and conversational digital humans, feedback also carries information about turn-taking. The timing of a partner's speech and gestures guides when the system speaks, yields the floor, or produces a visible listening response~\cite{boson2026higgsduplex,chen2026dystream}.
In playable world models, each rendered observation informs the player's next action, and the consequences of earlier actions must remain consistent across viewpoints and revisits~\cite{xiao2025worldmem,zhang2026playgen2}.
Embodied systems extend this analysis to agent--environment interaction, where observations obtained after physical execution can correct a visual prediction before the controller selects its next action~\cite{ye2026dreamzero}.
Comparing these systems on common terms reveals how the role of feedback changes the criterion for a successful response, from preserving the scope of an edit to respecting conversational timing or maintaining an actionable world state.

Our survey focuses on interactive streaming systems developed during recent years and draws on earlier work to establish their technical foundations.
Section~\ref{sec:core_technologies} organizes the underlying methods by the four requirements above and analyzes the trade-offs among visual fidelity, temporal consistency, and control-to-display latency.
The cross-domain synthesis in Section~\ref{sec:interactive_systems} relates these trade-offs to application-specific demands on control, state persistence, and response timing.
Section~\ref{sec:future_work} identifies open problems in full-duplex generation, editable memory, low-latency execution, physical grounding, and multi-turn correction. Appendix~\ref{sec:datasets_evaluation} reviews the datasets, benchmarks, and protocols used to assess perceptual quality, responsiveness, and consistency over the course of an interaction.
}%

\section{Core Technologies}
\ArxivLabel{sec:core_technologies}
\ArxivChapter{%

Consider a user who drags the mouse to turn back toward a doorway seen earlier (Fig.~\ref{fig:user_interaction_loop}; formalized in Section~\ref{sec:user_centric_interaction_mechanisms}), exercising all four pillars of interactive streaming.
At step $j$, \emph{perception and online control} (Section~\ref{sec:streaming_understanding_interaction}) encode the incoming signal $u_j$ into a control $c_j$.
Next, \emph{causal streaming generation} (Section~\ref{sec:causal_streaming_generation}) synthesizes the next uncommitted chunk $\widehat{z}_{\Omega_j}$ from $c_j$ and retained history $\mathcal{H}_j$ without future lookahead.
Across chunks, \emph{history and persistent memory} (Section~\ref{sec:history_and_Memory}) combine local context $\mathcal{L}_j$ and persistent memory $\mathcal{M}_j$ to recall the doorway rather than hallucinating a new room.
Finally, \emph{real-time serving and acceleration} (Section~\ref{sec:real_time_generation}) cuts denoising steps, model cost, serving stalls, and codec delay to keep control-to-display latency $\Delta_{\mathrm{resp}}$ within tight interactive budgets.

\subsection[Perception and Online Control]{\texorpdfstring{ Perception and Online Control}{Perception and Online Control}}
\label{sec:streaming_understanding_interaction}

Turning live user and scene signals into actionable controls spans two stages (Table~\ref{tab:perception_control_methods}): streaming perception and reasoning to interpret incoming feeds (Section~\ref{sec:streaming_multimodal_perception}), followed by multimodal conditioning and closed-loop control to steer generation (Section~\ref{sec:controllable_video_generation}).

\subsubsection{Streaming Multimodal Perception\PaperTitleBreak and Online Reasoning}
\label{sec:streaming_multimodal_perception}
\label{sec:online_semantic_understanding_and_reasoning}

Interpreting live streams under tight latency budgets hinges on three directions: (1)~\emph{causal visual encoding and token sparsification} to curb per-frame attention growth, (2)~\emph{adaptive frame sampling and active perception} to capture transient motion dynamically, and (3)~\emph{online semantic reasoning and proactive turn-taking} to decide when to act without stalling incoming frames.

\medskip\noindent\textbf{Causal Visual Encoding and Token Sparsification.}
Standard vision encoders emit hundreds of patch tokens per frame~\cite{dosovitskiy2020image} and often apply non-causal temporal pooling~\cite{tang2026videollmsurvey}, rapidly saturating live attention memory.
One line of work keeps visual tokens out of the main autoregressive sequence via causal cross-attention or persistent key--value (KV) states~\cite{yan2025learning,yan2026omnistream,liu2024streamchat}.
For example, MOSS-VL-Realtime~\cite{wang2026moss} adds gated cross-attention so the language decoder pulls compact visual states only on demand, sharply lowering time-to-first-token (TTFT) as history grows.
A complementary line prunes redundant tokens directly before prefill.
While patch- and layer-dropping methods~\cite{yao2025timechat,wu2024videollm} discard static tokens inside the transformer, Mage-VL~\cite{yang2026mage} reads motion vectors and residuals straight from the compressed video bitstream before encoding.

\medskip\noindent\textbf{Adaptive Frame Sampling and Active Perception.}
Sparsifying each frame trims spatial redundancy, yet uniform low-FPS sampling~\cite{shen2026simple} still misses brief actions in fast scenes such as sports or gameplay~\cite{hu2026fastbench}.
Instead of fixing one rate, adaptive budget methods vary token density over time.
JoyAI-VL-Interaction~\cite{yao2026joyai} uses AdaCodec to expand or shrink per-frame visual tokens online according to scene motion and interaction state.
Going a step further, active perception lets the model control its own sensor inputs in a closed loop.
ProactiveFrame~\cite{hu2026fastbench} emits control tokens to raise or restore the incoming frame rate and buffers recent high-FPS clips in a dual-tier sliding window, while VideoLLM-EyeWO~\cite{yu2025eyes} requests high-resolution frames when low-resolution views look ambiguous.

\medskip\noindent\textbf{Online Semantic Reasoning and Proactive Turn-Taking.}
Compact features and adaptive capture alone cannot decide when to speak, when to stop during an interruption, or when to invoke slow background tools.
Early streaming video LLMs such as VideoLLM-online~\cite{chen2024videollmonline}, LiveCC~\cite{chen2025livecc}, and QueryStream~\cite{zhang2026querystream} learn to trigger responses proactively as visual evidence unfolds rather than waiting for explicit turn boundaries~\cite{wang2025proactivevideoqa}.
To prevent long answers from blocking incoming frames, Dispider~\cite{qian2025dispider} splits perception, decision, and reaction into asynchronous modules that run in parallel.
For conversational audiovisual agents, parallel speech turn-taking in Moshi~\cite{defossez2024moshi} and interruption alignment~\cite{ohashi2026interactivity} handle overlapping speakers directly on a shared clock.
Extending this duplex idea to video and tools, Higgs Realtime Duplex~\cite{boson2026higgsduplex} runs low-latency turn-taking on a front interaction model while delegating sustained reasoning and tool calls to a background model over shared context~\cite{thinkingmachines2026interactionmodels}.
For streaming generation, these modules provide the live intent, turn triggers, and compact states translated into controls in Section~\ref{sec:controllable_video_generation}.

\begin{table*}[t]
  \centering
  \caption{Comparison of Representative Streaming Perception, Conditioning, and Online Interaction Methods (Section~\ref{sec:streaming_understanding_interaction}). We list the method, category, core mechanism, control \& update mode, and key trade-off.}
  \label{tab:perception_control_methods}
  \scriptsize
  \setlength{\tabcolsep}{5.0pt}
  \renewcommand{\arraystretch}{1.14}
  \begin{tabular}{@{}l l l l l@{}}
    \toprule
    \textbf{Method} & \textbf{Category} & \textbf{Core Mechanism} & \textbf{Control \& Update Mode} & \textbf{Key Trade-off} \\
    \midrule
    \multicolumn{5}{@{}l}{\textit{Streaming Multimodal Perception and Online Reasoning}} \\
    MOSS-VL-Realtime~\cite{wang2026moss} & Causal encoding & Gated cross-attn.\ to visual states & Live video + text (online) & Faster TTFT; indirect patches \\
    Mage-VL~\cite{yang2026mage} & Token pruning & Drops $>75\%$ patches via bitstream & Video bitstream (online) & Low prefill; codec-dependent \\
    JoyAI-VL-Interaction~\cite{yao2026joyai} & Adaptive budget & AdaCodec scales tokens by motion & Live video (online) & Smooth budget; no capture ctrl. \\
    ProactiveFrame~\cite{hu2026fastbench} & Active perception & Control tokens adapt FPS + window & Live video (closed-loop) & Catches fast cues; variable FPS \\
    Dispider~\cite{qian2025dispider} & Active reasoning & Async perception, decision, reaction & Live video + QA (online) & Non-blocking QA; module sync \\
    Higgs Duplex~\cite{boson2026higgsduplex} & Duplex reasoning & Fast front turns + background tools & Duplex AV (closed-loop) & Low turn lag; async sync \\
    \midrule
    \multicolumn{5}{@{}l}{\textit{Controllable Generation (Multimodal, Spatiotemporal, and Reference)}} \\
    HunyuanVideo~\cite{hyvideo2025} & Text fusion & Dual- then single-stream text--vid.\ attn. & Text prompt (pre-gen) & Rich semantics; coarse geom. \\
    Hallo3~\cite{cui2025hallo3} & Audio animation & Speech injected via DiT audio attn. & Speech + image (pre-gen) & Tight lip sync; limited edits \\
    MotionCtrl~\cite{wang2024motionctrl} & Camera/trajectory & Separate camera \& object encoders & Pose + tracks (pre-gen) & Disentangled; dense inputs \\
    SparseCtrl~\cite{guo2024sparsectrl} & Sparse anchors & Synthesis from sparse keyframe/depth & Keyframes (pre-gen) & Low effort; looser in-betweens \\
    DreamVideo~\cite{wei2024dreamvideo} & Reference control & Separate subject \& motion adapters & Ref.\ image/clip (pre-gen) & Reusable; adapter tuning \\
    FullDiT2~\cite{he2025fulldit2} & In-context control & Dynamic context selection \& caching & Unified cues (pre-gen) & Composable; cache selection \\
    \midrule
    \multicolumn{5}{@{}l}{\textit{Online Control and Closed-Loop Interaction}} \\
    CausVid~\cite{yin2025causvid} & Dynamic prompts & Switches prompts across causal chunks & Text edits (chunk-online) & Clean switch; chunk lag \\
    Hunyuan-GameCraft~\cite{li2025gamecraft} & Action streams & Maps key/mouse to shared camera pose & Key/mouse (chunk-online) & Smooth nav.; domain-specific \\
    UniSim~\cite{yang2023unisim} & Visual feedback & Feeds generated frames to policy & Actions (closed-loop) & Interactive plan; rollout drift \\
    \bottomrule
  \end{tabular}
\end{table*}

\subsubsection{Controllable Generation and Online Interaction}
\label{sec:controllable_video_generation}
\label{sec:online_control}

Once live perception yields semantic intent and timing cues, video generation binds user inputs across four levels: (1)~\emph{text and audio conditioning} for high-level semantics and speech timing, (2)~\emph{spatiotemporal control} for explicit camera and object motion, (3)~\emph{reference and multimodal in-context control} for subject identity and unified cue fusion, and (4)~\emph{online control and feedback-driven interaction} for continuous closed-loop steering.

\medskip\noindent\textbf{Text and Audio Conditioning.}
Text defines high-level scenes and actions, whereas audio supplies dense timing cues for speech-driven motion or spoken commands.
HunyuanVideo~\cite{hyvideo2025} merges text and video tokens through staged dual-stream and single-stream attention, echoing expert-transformer fusion in CogVideoX~\cite{yang2024cogvideox} and discrete multimodal tokens in VideoPoet~\cite{kondratyuk2024videopoet}.
For speech-driven portrait animation, audio features such as Wav2Vec~2.0 or HuBERT are time-aligned with frames before injection~\cite{wang2024vexpress,xu2024hallo,tian2024emo}.
Hallo3~\cite{cui2025hallo3} brings dedicated audio-attention layers into video diffusion transformers for expressive facial dynamics, whereas VASA-1~\cite{xu2024vasa} models speech-driven motion in a disentangled latent space and EchoMimicV2~\cite{meng2025echomimicv2} adds pose cues for semi-body animation.

\medskip\noindent\textbf{Spatiotemporal Control.}
Because text and audio leave camera geometry and object kinematics underconstrained, MotionCtrl~\cite{wang2024motionctrl} decouples camera-pose conditioning from object-trajectory guidance so users can steer both independently.
Related methods specialize further on 3D camera trajectories~\cite{he2025cameractrl,he2025cameractrlii} or user-drawn motion tracks and bounding boxes~\cite{yin2023dragnuwa,wang2024boximator,li2025magicmotion}.
Dense per-frame layouts and flow fields~\cite{wang2023videocomposer,lin2024videodirectorgpt} offer fine guidance but demand heavy manual input.
To lighten user effort, SparseCtrl~\cite{guo2024sparsectrl} conditions generation on sparse structural anchors---such as sketches, depth maps, or keyframes at selected timestamps---leaving intermediate motion to the generator~\cite{wang2025generativeinbetweening}.

\medskip\noindent\textbf{Reference and Multimodal In-Context Control.}
Whereas spatiotemporal cues govern where entities move, preserving subject identity and unifying mixed inputs rely on reference and in-context conditioning.
Image-reference methods preserve appearance via feed-forward adapters~\cite{jiang2024videobooth,yuan2025consisid}, while video-reference methods transfer holistic motion patterns~\cite{zhao2024motiondirector}.
DreamVideo~\cite{wei2024dreamvideo} combines both through separate subject-identity and motion adapters so appearance and dynamics compose freely without retraining a joint controller~\cite{huang2025videomage}.
Rather than stacking task-specific adapters for every input mix, unified in-context interfaces pack text, references, and masks into one shared token sequence~\cite{ju2025fulldit,jiang2025vace}.
Because long multi-cue sequences inflate attention cost, FullDiT2~\cite{he2025fulldit2} adds dynamic context-token selection and selective caching to keep unified conditioning tractable.

\medskip\noindent\textbf{Online Control and Feedback-Driven Interaction.}
Unlike the pre-generation interfaces above, live streaming must update controls mid-rollout as frames render.
At the semantic level, CausVid~\cite{yin2025causvid} and GameGen-X~\cite{che2025gamegenx} switch text prompts or instructions across autoregressive chunks.
For continuous navigation, Hunyuan-GameCraft~\cite{li2025gamecraft} maps live keyboard and mouse inputs into a shared camera-action representation so holding or reversing a key updates motion smoothly.
Finally, feedback-driven systems close the loop between rendered output and the next control: UniSim~\cite{yang2023unisim} feeds newly generated frames back to planners and policies, while world environments such as Genie~\cite{bruce2024genie}, Genie~2~\cite{bruce2024genie2}, and Oasis~\cite{quevedo2024oasis} let users steer exploration directly from displayed frames.

\subsection{Causal Streaming Generation}
\label{sec:causal_streaming_generation}

Taking live perception cues and online commands from Section~\ref{sec:streaming_understanding_interaction}, causal streaming generation produces video chunks continuously as inputs arrive (Fig.~\ref{fig:autoregressive_method_lineage}).
Two notions of causality govern this pillar: \emph{wall-clock causality} restricts the generator to observations and controls already received, whereas \emph{video-time causality} restricts each frame or chunk to earlier latent timestamps.
We examine both layers in turn: causal tokenization and streaming decoding (Section~\ref{sec:causal_architectures}), followed by autoregressive generation paradigms and concurrent execution schedules (Section~\ref{sec:generation_paradigms}).

\begin{figure*}[t]
    \centering
    \includegraphics[width=\textwidth]{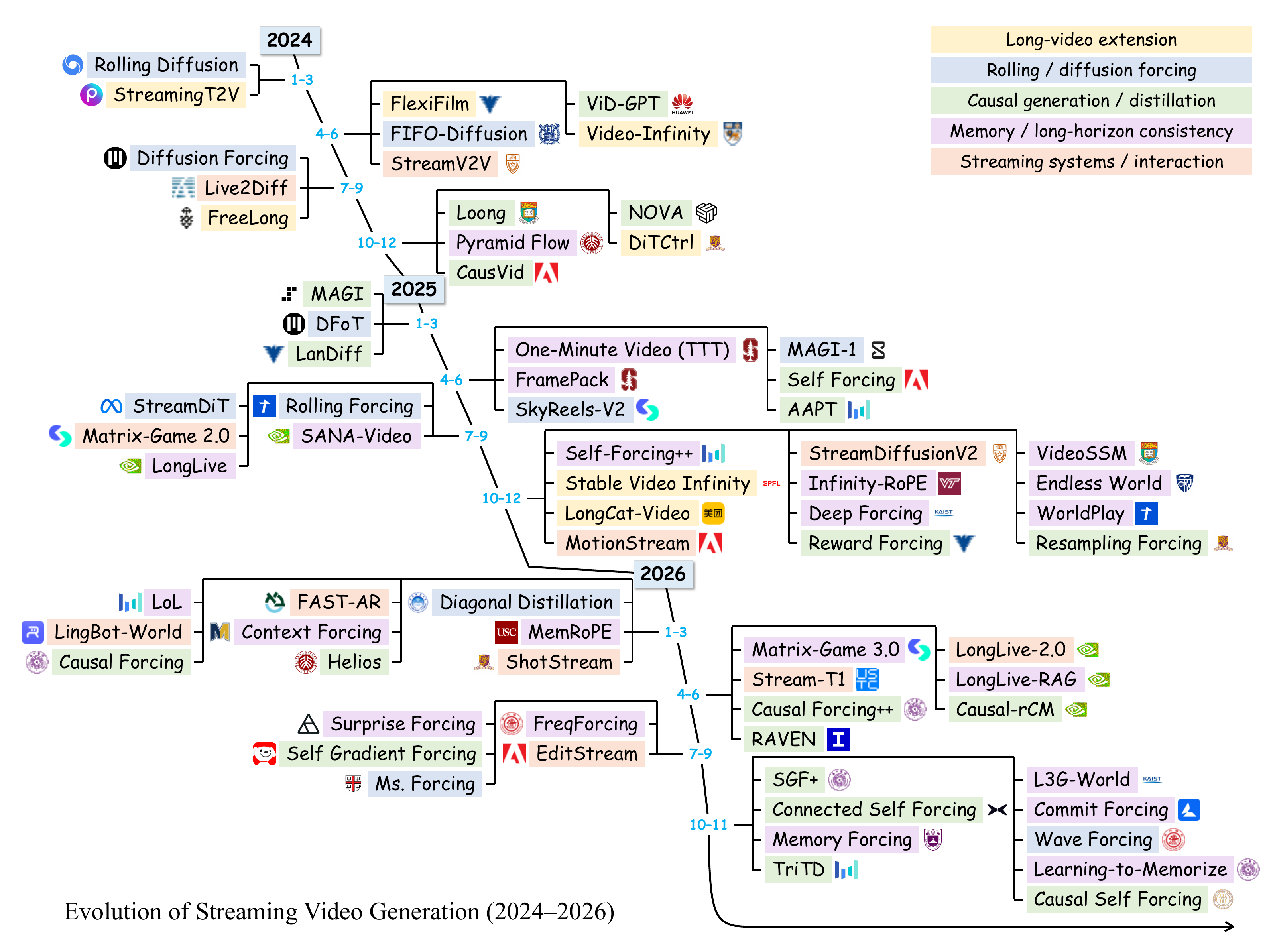}
    \caption{Evolution of streaming video generation methods. Blue numbers mark month ranges. Label colors group methods by contribution.}
    \label{fig:autoregressive_method_lineage}
\end{figure*}

\begin{figure*}[t]
    \centering
    \includegraphics[width=\textwidth]{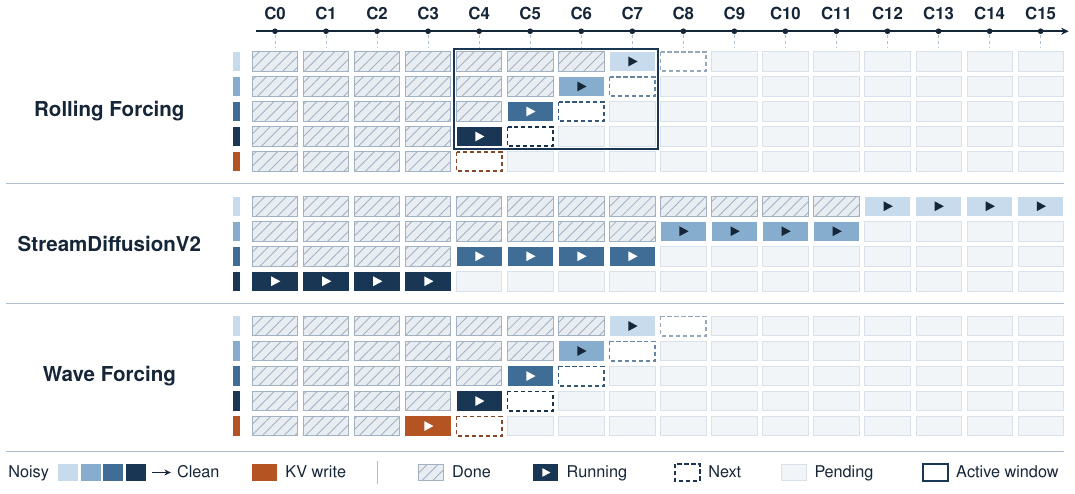}
    \caption{Concurrent schedules for streaming video generation. Columns represent successive video chunks, and denoising proceeds from top to bottom. Rolling~Forcing jointly denoises the chunks in the outlined sliding window. In this example, StreamDiffusionV2 batches four chunks per noise level. Wave~Forcing writes the previous chunk's keys and values to the cache (orange) while denoising subsequent chunks.}
    \label{fig:rolling_wavefront}
\end{figure*}

\subsubsection{Causal Video Tokenization and Streaming Decoding}
\label{sec:causal_architectures}

Let $x_{1:T}$ denote RGB frames, $z_{1:N}$ latent frames, $c$ conditioning inputs, and $\tau\in[0,1]$ the diffusion noise level ($\tau=0$ clean, $\tau=1$ pure noise).
Each latent frame $z_n$ covers pixel interval $\mathcal I_n$ ending at $t_n=\max\mathcal I_n$.
Under video-time causality, token-level causality requires the encoder $\mathcal E$ to forbid dependence on any pixel after $t_n$:
\begin{equation}
z_n=\mathcal E(x_{1:t_n}),\qquad
\frac{\partial z_n}{\partial x_t}=0\quad(t>t_n).
\label{eq:token_causality}
\end{equation}
A causal denoiser still stalls if its codec reads future frames, and zero-padding each chunk in isolation causes visible seam artifacts.
Building on the left-padded causal 3D convolutions popularized by MAGVIT-v2~\cite{yu2024magvitv2}, convolutional streaming codecs avoid both issues by carrying boundary activations across chunks~\cite{feng2025streamdiffusionv2}: Wan-VAE~\cite{wan2025video} propagates causal features with causality-preserving normalization, Cosmos Tokenizer~\cite{agarwal2025cosmos} provides both continuous and discrete finite scalar quantization (FSQ) causal video tokenizers via causal convolutions and attention, and DC-VideoGen~\cite{chen2025dcvideogen} pushes chunk-causal compression up to $4\times 64\times 64$ to cut latent token counts.
Taking an adaptive transformer route, ElasticTok~\cite{yan2025elastictok} and AdapTok~\cite{li2025adaptok} perform block-causal variable-length tokenization in 1D latent spaces to allocate tokens dynamically by scene complexity, while FlashDecoder~\cite{kang2026flashdecoder} replaces convolutional upsampling with a causal transformer that decodes one latent frame at a time from a fixed past window.
With codec lookahead removed (Eq.~\eqref{eq:token_causality}), latency and stability depend on how latent chunks are generated and scheduled across time (Section~\ref{sec:generation_paradigms}).

\subsubsection{Generation Paradigms and Execution Schedules}
\label{sec:generation_paradigms}

Streaming generators operate under two main execution regimes: \emph{sequential autoregressive generation}, which focuses on few-step causal distillation, self-rollout alignment, and serial latency--delay trade-offs, and \emph{sliding-context concurrent schedules}, which overlap unfinished chunks to break that serial throughput ceiling.

\medskip\noindent\textbf{Sequential Autoregressive Generation.}
Partitioning the latent sequence $z_{1:N}$ into $J$ chunks $\Omega_1,\ldots,\Omega_J$, sequential generation enforces chunk-level video-time causality by completing chunk $\Omega_j$ before starting $\Omega_{j+1}$.
Under a fixed condition $c$, the joint distribution factorizes as
\begin{equation}
 p_\theta(z_{1:N}\mid c)=
 \prod_{j=1}^{J}p_\theta(z_{\Omega_j}\mid z_{\Omega_{<j}},c),
 \label{eq:chunk_factorization}
\end{equation}
where wall-clock online control replaces $c$ with the control history $c_{\le j}$ (summarized by active conditioning $c_j$) available when chunk $j$ begins.
In practice, chunk-causal attention masks allow bidirectional mixing inside $\Omega_j$ while attending only to prior chunks (typically bounded to a local sliding window plus initial sink tokens), balancing motion coherence against commit latency~\cite{yin2025causvid,huang2025selfforcing}.
Conditioning pathways uphold the same contract under Eq.~\eqref{eq:chunk_factorization}: online controls enter only after arrival, and text tokens in joint attention blocks must not attend to future video tokens.
Following Su et al.~\cite{su2026streamingvideo}, causal generator training separates two orthogonal choices: the \emph{context distribution} and the \emph{supervision signal}. Methods further differ in noise schedules, teacher visibility, and cross-chunk gradients. Because the ``Forcing'' label is now overloaded across training, scheduling, and cache modules (Section~\ref{sec:history_and_Memory}), we group methods by what they actually modify.

\smallskip\noindent\emph{Context Distribution and Noise Schedules.}
Exposure bias arises when training conditions on ground truth while inference feeds back generated chunks. Let $G_\theta(\epsilon_j;\,\cdot)$ denote the chunk sampler driven by noise $\epsilon_j$. Training paradigms differ first in how history is formed:
\begin{equation}
 \begin{aligned}
 \mathrm{TF}:\quad \widehat z_{\Omega_j}&=G_\theta(\epsilon_j;z_{\Omega_{<j}}^{\mathrm{data}},c_j),\\
 \mathrm{DF}:\quad \widehat z_{\Omega_j}&=G_\theta(\epsilon_j;\widetilde z_{\Omega_{<j}}^{\mathrm{data}},c_j),\\
 \mathrm{SF}:\quad \widehat z_{\Omega_j}&=G_\theta(\epsilon_j;\widehat z_{\Omega_{<j}},c_j),\\
 \mathrm{Hybrid}:\quad \widehat z_{\Omega_j}&=G_\theta(\epsilon_j;\widehat z_{\Omega_{<j}}^{\mathrm{res}},c_j),
 \end{aligned}
 \label{eq:self_rollout}
\end{equation}
Teacher Forcing (TF) uses clean ground truth $z_{\Omega_{<j}}^{\mathrm{data}}$. Diffusion Forcing (DF)~\cite{chen2024diffusionforcing} adds per-frame noise $\widetilde z_{\Omega_{<j}}^{\mathrm{data}}$, extended by DFoT~\cite{song2025dfot}, SkyReels-V2~\cite{chen2025skyreelsv2}, and ramped noise in MAGI-1~\cite{sandai2025magi1}. Self Forcing (SF)~\cite{huang2025selfforcing} conditions on student rollouts $\widehat z_{\Omega_{<j}}$. Hybrid schemes such as Resampling Forcing~\cite{guo2025resamplingforcing} and SVI~\cite{li2026svi} re-noise real history for student completion or recycle errors while keeping paired targets.
TF versus DF remains debated. Causal Forcing~\cite{zhu2026causalforcing} shows that TF yields sharper autoregressive teachers than DF. Conversely, DF instills noisy-history robustness for rolling schedules and lets causal DF teachers mask student drift~\cite{ou2026csf}. Thus, TF suits clean teacher adaptation when downstream self-rollout handles exposure bias, whereas DF suits noise-robust scoring and rolling schedules.

\smallskip\noindent\emph{Supervision Signals and Distribution Matching Distillation.}
Orthogonal to Eq.~\eqref{eq:self_rollout}, supervision spans four families. First, \emph{denoising regression} trains multi-step predictors under TF, DF, or hybrid histories. Second, \emph{trajectory alignment} learns teacher ODE maps via ODE regression, consistency models (CM/LCM)~\cite{song2023consistencymodels,luo2023lcm,wang2023videolcm}, PCM~\cite{wang2024pcm} (Hunyuan-GameCraft~\cite{li2025gamecraft}), shortcut models~\cite{frans2025shortcut} (MAGI-1~\cite{sandai2025magi1}), Causal CD (Causal Forcing++~\cite{zhao2026causalforcingpp}), or velocity imitation ($\pi$-Flow~\cite{chen2026piflow}, Pi-E-Flow~\cite{park2026pieflow}). Trajectory methods preserve diversity but blur at 1--2 steps and degrade under bidirectional--causal mismatch. Third, \emph{distribution alignment} needs no paired targets and directly supervises self-rollouts via score-based DMD/DMD2~\cite{yin2023dmd,yin2024dmd2} or adversarial distillation (ADD~\cite{sauer2024add}, APT~\cite{lin2025apt}, AAPT~\cite{lin2025aapt}); it yields sharp outputs but risks dynamics drop or GAN instability. Fourth, \emph{hybrid objectives} (rCM~\cite{zheng2026rcm}, Causal-rCM~\cite{zheng2026causalrcm}, TriTD~\cite{li2026tritd}) combine mode-covering trajectory terms with mode-seeking score distillation.

DMD underpins most real-time self-rollout generators using three networks: the student $G_\theta$, a frozen real-score teacher $s_{\mathrm{real}}$, and an online fake-score critic $s_{\mathrm{fake}}$~\cite{yin2023dmd,yin2024dmd2}. Student updates follow $s_{\mathrm{fake}} - s_{\mathrm{real}}$ on re-noised outputs. Streaming variants differ in teacher visibility (bidirectional, sliding window, or causal DF), rollout source, auxiliary losses, and baked-in CFG---which cuts inference cost but forfeits test-time guidance scale and negative prompts.

\smallskip\noindent\emph{Costs of Self-Rollout DMD and Remedies.}
Pairing SF (Eq.~\eqref{eq:self_rollout}) with DMD cures exposure bias from CausVid~\cite{yin2025causvid} onward, but introduces five practical costs.
\emph{(1) Initialization gap.} Bidirectional ODE initialization (CausVid, Self Forcing) violates frame-level injectivity and causes blur that DMD cannot fully fix. Causal Forcing~\cite{zhu2026causalforcing} initializes from a TF autoregressive teacher first. Causal Forcing++~\cite{zhao2026causalforcingpp} replaces offline trajectories with online Causal CD before Stage-3 DMD, Causal-rCM~\cite{zheng2026causalrcm} initializes from TF consistency models, and native autoregressive pretraining with Causal Score Distillation~\cite{wu2026nativear} avoids bidirectional conversion altogether.
\emph{(2) Horizon limits.} DMD is bounded by teacher clip length. LongLive~\cite{yang2025longlive} and Self-Forcing++~\cite{cui2025selfforcingpp} supervise sampled windows on long rollouts, while Helios~\cite{yuan2026helios} adds compressed history. CSF~\cite{ou2026csf} scores rollouts with a causal DF teacher under heavy history noise to mask drift, and Fr\'echet Forcing~\cite{zhao2026frechet} drops teachers and critics by matching short-clip Fr\'echet statistics.
\emph{(3) Dynamics loss.} Mode-seeking DMD dampens motion. Hybrid consistency--score objectives (rCM, Causal-rCM, TriTD) counter this directly, while Reward Forcing~\cite{lu2025rewardforcing} pairs reward-weighted DMD with dynamic EMA-Sink KV updates.
\emph{(4) Memory and detached gradients.} Holding three networks plus rollouts forces Self Forcing to detach KV states $\mathcal K_j$, blocking gradients into the writer $W_\theta$.
Self Gradient Forcing (SGF)~\cite{zhuang2026sgf} shifts the stop-gradient $\operatorname{sg}(\cdot)$ back onto the generated latents:
\begin{equation}
 \begin{aligned}
 \mathcal K_j^{\mathrm{SF}}&=\operatorname{sg}\!\left[W_\theta(\widehat z_{\Omega_j};\mathcal K_{<j})\right],\\
 \mathcal K_j^{\mathrm{SGF}}&=W_\theta\!\left(\operatorname{sg}(\widehat z_{\Omega_j});\mathcal K_{<j}\right).
 \end{aligned}
 \label{eq:context_gradient_boundary}
\end{equation}
Because context writing and denoising induce conflicting gradients on shared weights, SGF+~\cite{su2026sgfplus} decouples writer and denoiser parameters while keeping sequential inference speed unchanged.
Self-Replay Forcing (SRF) in Vidu S2 and Vidu S3~\cite{zhang2026vidus2,zhang2026vidus3} restores cross-chunk gradients without backpropagating through the rollout itself.
The student first rolls out chunks with gradients disabled, selects a contiguous window $\widehat z_{\Omega_{a:b}}$, and re-noises each chunk independently.
A single differentiable causal pass then replays that window with the earlier KV cache $\mathcal K_{<a}$ held fixed.
Supervising all replayed chunks with distribution matching and perceptual losses propagates gradients across chunk boundaries while keeping memory bounded, alongside Shortcut Gradient Replay in Connected Self Forcing~\cite{zhang2026connectedselfforcing}.
\emph{(5) Coarse response granularity.} Chunk-wise 4-step DMD delays live reactions. Causal Forcing++~\cite{zhao2026causalforcingpp} reaches 1--2 step frame-wise generation, complementing 1-step adversarial emission in AAPT~\cite{lin2025aapt}.

\smallskip\noindent\emph{Latency, Throughput, and Control-to-Display Latency.}
Once distillation and self-rollout training stabilize sequential decoding, runtime responsiveness hinges on chunk size $b=|\Omega_j|$ and stage overlap.
Consider a chunk of $b$ latent frames decoding to $n_{\mathrm{rgb}}(b)$ RGB frames, with $N_{\mathrm{step}}$ denoising steps of time $D(b)$ each, KV-writing time $T_{\mathrm{kv}}(b)$, and decoding time $V(b)$.
Serial execution yields per-chunk latency and steady-state frame rate
\begin{equation}
 \begin{aligned}
 \Delta_{\mathrm{serial}}(b)&=N_{\mathrm{step}} D(b)+T_{\mathrm{kv}}(b)+V(b),\\
 f_{\mathrm{out}}(b)&=\frac{n_{\mathrm{rgb}}(b)}{\Delta_{\mathrm{serial}}(b)}.
 \end{aligned}
 \label{eq:chunk_latency}
\end{equation}
Overlapping denoising and decoding on separate devices lowers the \emph{steady-state chunk period} to
\begin{equation}
 \Delta_{\mathrm{pipe}}(b)\gtrsim \max\{N_{\mathrm{step}} D(b)+T_{\mathrm{kv}}(b),V(b)\}.
 \label{eq:chunk_pipeline}
\end{equation}
Enlarging $b$ raises throughput $f_{\mathrm{out}}(b)$ at the cost of higher control-to-display latency $\Delta_{\mathrm{resp}}$ (Section~\ref{sec:user_centric_interaction_mechanisms}), yet denoising and KV writing ($N_{\mathrm{step}} D(b)+T_{\mathrm{kv}}(b)$) remain strictly serialized across chunks.

\medskip\noindent\textbf{Concurrent Chunk Schedules.}
Denoising several chunks in parallel eases the bottleneck in Eqs.~\eqref{eq:chunk_latency}--\eqref{eq:chunk_pipeline}.
Following work on noise ramps~\cite{ruhe2024rolling}, diagonal queues~\cite{kim2024fifodiffusion}, and mixed-noise training~\cite{chen2025skyreelsv2}, we order $S$ chunks by increasing noise level ($0<\tau_1<\cdots<\tau_S=1$) in a sliding window:
\begin{equation}
 \mathcal A_i=(z_{\Omega_i}^{\tau_1},z_{\Omega_{i+1}}^{\tau_2},\ldots,z_{\Omega_{i+S-1}}^{\tau_S}).
 \label{eq:rolling_state}
\end{equation}
Each pass advances all $S$ chunks by one denoising step, emits the clean chunk $z_{\Omega_i}^0$, and appends fresh noise.
Rolling~Forcing~\cite{liu2025rolling} applies bidirectional attention across $\mathcal A_i$ (Eq.~\eqref{eq:rolling_state}).
StreamDiffusionV2~\cite{feng2025streamdiffusionv2} batches several chunks per noise level.
Wave~Forcing~\cite{jin2026waveforcing} restricts cross-chunk attention to cleaner predecessors. In Fig.~\ref{fig:rolling_wavefront}, it updates the KV cache for C3 while denoising C4--C7.

\subsection[History and Persistent Memory]{\texorpdfstring{ History and Persistent Memory}{History and Persistent Memory}}
\label{sec:history_and_Memory}

Maintaining identity, 3D layout, and prior edits beyond a local sliding window requires bounded persistent memory across three stages (Table~\ref{tab:memory_methods}): (1)~\emph{representations and compression} to encode and pack past state (Section~\ref{sec:history_memory_representations}), (2)~\emph{online retrieval and updating} to query, refresh, and write memory per chunk (Section~\ref{sec:memory_retrieval_updating}), and (3)~\emph{memory-aware optimization} to align training distributions, memory operators, and cross-chunk gradients with imperfect rollouts (Section~\ref{sec:memory_aware_optimization}).

\subsubsection{Memory Representations and Compression}
\label{sec:history_memory_representations}
\label{sec:memory_construction_compression}

Encoding past observations under finite capacity follows three directions (Fig.~\ref{fig:memory_representations_compression}): \emph{neural history forms} cache visual, KV, recurrent, or weight states directly; \emph{structured scene and dynamic world states} ground memory in 3D geometry and evolving entities; and \emph{budgeted compression and coordinate indexing} pack tokens and KV bytes for affordable long-horizon reads.

\medskip\noindent\textbf{Neural History Forms.}
Separate banks such as Context as Memory~\cite{yu2025contextmemory} and StoryMem~\cite{zhang2025storymem} store past RGB frames or keyframes for direct visual recall, whereas KV-based caches store contextualized attention features directly.
To balance recent detail with distant coverage, RELIC~\cite{hong2025relic} pairs an uncompressed rolling KV cache with a spatially compressed older KV branch conditioned on absolute camera poses.
Because storing individual entries still grows with stream length, recurrent designs compress evicted history into fixed capacity~\cite{po2025ssmworld}.
VideoSSM~\cite{yu2025videossm}, for instance, combines local sink-and-window KV attention with a fixed-size gated recurrent state summarizing all out-of-window tokens at each layer, and Hybrid Forcing~\cite{li2026hybridforcing} similarly pairs a bounded causal window with a parallel linear history pathway that absorbs evicted tokens into a compressed global state.
Alternatively, SlowFast-VGen~\cite{hong2024slowfastvgen} folds completed trajectories into temporary inference-time LoRA weights (Temp-LoRA), trading direct frame recall for compact parameter storage.

\begin{figure}[t]
  \centering
  \includegraphics[width=\columnwidth]{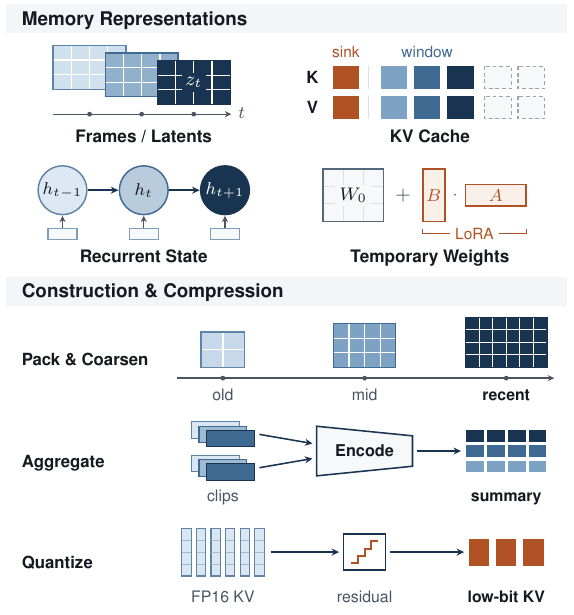}
  \caption{Neural history representations and compression operators for long-horizon interactive streaming video generation. Packing assigns fewer tokens to older frames. Aggregation summarizes clips, and quantization reduces the bits per cached value.}
  \label{fig:memory_representations_compression}
\end{figure}

\medskip\noindent\textbf{Structured Scene and Dynamic World States.}
While neural caches and compressed states preserve earlier appearances, they neither align views in 3D geometry nor update unseen entities after user actions~\cite{xiao2025worldmem,wu2022slotformer}.
Geometric scene memories anchor visual evidence in 3D space through point-cloud caches~\cite{ren2025gen3c}, surfel indices~\cite{li2025vmem}, world-localized patches~\cite{yu2026mosaicmem}, or persistent 3D-aware guidance~\cite{zhang2025endlessworld}.
Combining geometry with episodic detail, SPMem~\cite{wu2025spmem} maintains a truncated signed distance function (TSDF)-fused static point map for stable layout, recent working frames for motion continuity, and sparse episodic views for fine appearance.
Still, static geometry cannot explain how an action changes an object outside the current camera view.
Dynamic world-state models separate state evolution from pixel rendering: PERSIST~\cite{garcin2026persist} predicts an evolving local semantic voxel proxy, LiveWorld~\cite{duan2026liveworld} runs localized monitors to advance off-screen foreground events, and StateCraft~\cite{venturoli2026statecraft} tracks an explicit graph of scene views and components, predicting sparse action-induced graph updates before rendering.

\medskip\noindent\textbf{Budgeted Compression and Coordinate Indexing.}
Whether history resides in neural caches or structured states, scaling over long streams faces three budgets: stored source observations, historical tokens read per step, and cached KV bytes.
With $n_{\ell h r}$ stored entries of dimension $d_{\ell h}$ and scalar byte widths $q_{\ell h r}^{K},q_{\ell h r}^{V}$ across layer $\ell$, head $h$, and precision block $r$, packed KV storage is
\begin{equation}
 B_{\mathrm{KV}}=
 \sum_{\ell,h,r}n_{\ell h r}d_{\ell h}
 (q_{\ell h r}^{K}+q_{\ell h r}^{V}).
 \label{eq:memory_kv_payload}
\end{equation}
Input-packing methods shrink the token budget fed into the denoiser without discarding the source bank.
FramePack~\cite{zhang2025framepack} applies variable 3D patchification kernels so older latents take exponentially fewer tokens while recent frames stay sharp, and WorldPack~\cite{oshima2025worldpack} extends packing with spatial relevance; Infinite-World~\cite{wu2026infiniteworld} instead feeds selected windows through a shared hierarchical summary encoder (HPMC).
At the KV-payload level, TempoKV~\cite{hu2026tempokv} predicts each frame's keys and values from prior reconstructed states and quantizes only the smaller temporal residuals.
Other works compress history spatially onto fixed-grid spatiotemporal planes~\cite{shi2026honeycomb} or perturb rotary phases to prevent sink collapse~\cite{cui2026lol}.

\subsubsection{Memory Retrieval and Updating}
\label{sec:memory_retrieval_updating}

Given a compressed memory representation, each streaming chunk actively queries, maintains, and updates persistent state (Fig.~\ref{fig:memory_retrieval_updating}).
Let $\mathcal L_j$ denote recent local context, $\mathcal M_j$ persistent memory, $c_j$ active conditioning, and $G_\theta$ the noise-driven chunk sampler from Section~\ref{sec:generation_paradigms}.
Under read budget $B_r$ and storage budget $B_m$, each step refreshes state to $(\mathcal L_j^{\mathrm{ref}},\mathcal M_j^{\mathrm{ref}})$, constructs a retrieval query via $\mathcal Q$ to fetch evidence $\mathcal R_j$, samples $\widehat z_{\Omega_j}$ from noise $\epsilon_j$, and commits the update via $\mathcal U$:
\begin{equation}
 \begin{aligned}
 (\mathcal L_j^{\mathrm{ref}},\mathcal M_j^{\mathrm{ref}})
  &=\operatorname{Refresh}(\mathcal L_j,\mathcal M_j;c_j),\\
 \mathcal R_j
  &=\operatorname{Read}\bigl(\mathcal Q(\mathcal L_j^{\mathrm{ref}},c_j),\mathcal M_j^{\mathrm{ref}};B_r\bigr),\\
 \widehat z_{\Omega_j}
  &=G_\theta(\epsilon_j;\mathcal L_j^{\mathrm{ref}},\mathcal R_j,c_j),\\
 \mathcal M_{j+1}
  &=\mathcal U\bigl(\mathcal M_j^{\mathrm{ref}},\\
  &\qquad\operatorname{Write}(\widehat z_{\Omega_j};\mathcal L_j^{\mathrm{ref}},\mathcal R_j,c_j);B_m\bigr),
 \end{aligned}
 \label{eq:memory_lifecycle}
\end{equation}
while the sliding local context advances to $\mathcal L_{j+1}$ by appending $\widehat z_{\Omega_j}$ and evicting the oldest local chunk.
Implementing this loop spans three mechanisms: \emph{memory retrieval} to select relevant evidence under $B_r$, \emph{memory management and conditioning refresh} to govern eviction under $B_m$ and prompt switches, and \emph{memory writing} to commit newly generated chunks.

\begin{figure*}[!t]
  \centering
  \includegraphics[width=\textwidth]{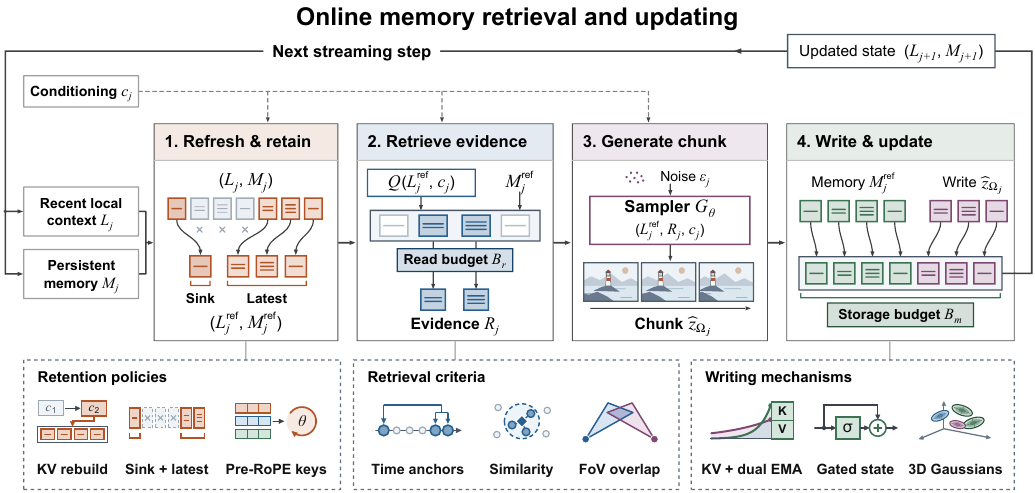}
  \caption{Closed-loop memory retrieval and updating lifecycle across streaming chunks (Eq.~\eqref{eq:memory_lifecycle}). The system uses control $c_j$ to decide what to retain. It retrieves evidence within the read budget $B_r$ and combines it with local context to generate a chunk. It then updates memory within the storage budget $B_m$. The lower panels compare retention policies, retrieval criteria, and write mechanisms.}
  \label{fig:memory_retrieval_updating}
\end{figure*}

\medskip\noindent\textbf{Memory Retrieval.}
Within budget $B_r$, retrieval queries past state by temporal position, content similarity, or 3D geometry.
Temporal rules pair recent frames with early anchors~\cite{henschel2024streamingt2v,ouyang2024flexifilm,li2026freqforcing}, but miss intermediate events on scene revisits.
Content-based lookup recovers non-local history via feature similarity~\cite{liang2024streamv2v,ji2026forcingkv}: LongLive-RAG~\cite{hu2026longliverag} queries archived chunks with compact latent embeddings, filters near-duplicate recent frames, and reuses the selected context across the next denoising chunk.
When camera poses exist, geometric retrieval resolves visual ambiguity directly: WorldPlay~\cite{sun2025worldplay} fetches non-adjacent frames by field-of-view overlap and camera distance and compresses relative rotary gaps via Temporal Reframing, as also adopted in Matrix-Game~3.0~\cite{wang2026matrixgame3}.
Together, these strategies trade query generality and simplicity against 3D revisit precision.

\medskip\noindent\textbf{Memory Management and Conditioning Refresh.}
Reliable retrieval assumes the bounded store $B_m$ retains diverse, non-stale history as streams grow and prompts shift.
Adaptive eviction policies keep informative past tokens based on attention participation~\cite{yi2025deepforcing} or novelty~\cite{shi2026surpriseforcing}.
To maintain diverse coverage with clean positional coordinates, Memory Forcing~\cite{zhang2026memoryforcing} partitions KV storage into sink, archive, and working banks, promotes the least similar working chunk into the archive, and stores pre-rotary position embedding (pre-RoPE) keys for bank-aware indexing at read time.
When prompts change mid-stream, refresh policies trade retained visual evidence against switch latency: LongLive~\cite{yang2025longlive} rebuilds cached KV under the new prompt, whereas Infinity-RoPE~\cite{yesiltepe2025infinityrope} flushes intermediate KV entries while keeping only the global sink and latest frame alongside block-relative RoPE.

\medskip\noindent\textbf{Memory Writing.}
Whereas eviction and refresh prune or reset existing state, long-horizon fidelity equally depends on how each new chunk is written back into memory.
For KV-based memory, Commit Forcing~\cite{jing2026commitforcing} restricts each writing pass to the preceding chunk's cache, while aggregate writers fold evicted tokens into compact summaries~\cite{lu2025rewardforcing}.
In particular, MemRoPE~\cite{kim2026memrope} keeps unrotated keys and updates separate slow and fast exponential-moving-average streams with online rotary indexing, preserving both stable appearance and recent motion.
Recurrent models instead update fixed-size states directly via gated residuals~\cite{yu2025videossm} or cumulative linear-attention statistics~\cite{chen2026sana}.
In 3D spatial memory, visibility-gated admission~\cite{wu2025spmem} and depth-aligned appending~\cite{ren2025gen3c} expand coverage as new regions appear, while L3G-World~\cite{choi2026l3gworld} refines visible 3D Gaussians carrying VAE features and inserts new primitives wherever rendered opacity is low or RGB error is high.

\begin{table*}[t]
  \centering
  \caption{Comparison of Representative History and Memory Mechanisms for Long-Horizon Streaming (Section~\ref{sec:history_and_Memory}). We list the method, category, memory form, core mechanism, and primary trade-off.}
  \label{tab:memory_methods}
  \scriptsize
  \setlength{\tabcolsep}{5.0pt}
  \renewcommand{\arraystretch}{1.14}
  \begin{tabular}{@{}l l l l l@{}}
    \toprule
    \textbf{Method} & \textbf{Category} & \textbf{Memory Form} & \textbf{Core Mechanism} & \textbf{Primary Trade-off} \\
    \midrule
    \multicolumn{5}{@{}l}{\textit{Representations, Structured States, and Budgeted Compression}} \\
    RELIC~\cite{hong2025relic} & Hierarchical KV & Uncomp.+comp.\ KV & Pose-conditioned compressed KV branch & View recall; cache grows \\
    VideoSSM~\cite{yu2025videossm} & Recurrent state & Local KV + SSM & Gated recurrent summary of evicted KV & Fixed state; lossy recall \\
    SPMem~\cite{wu2025spmem} & Geometric memory & Point map + views & TSDF static map + working/episodic views & Stable 3D; extra map cost \\
    StateCraft~\cite{venturoli2026statecraft} & Dynamic world state & Component graph & Sparse graph updates before synthesis & Tracks edits; needs schema \\
    FramePack~\cite{zhang2025framepack} & Token packing & Multi-res.\ latents & Exponential 3D patch compression by age & Fixed reads; stores source \\
    TempoKV~\cite{hu2026tempokv} & Predictive KV quant. & Low-bit KV resid. & Predicts KV; quantizes temporal residuals & Low bytes; serial decode \\
    \midrule
    \multicolumn{5}{@{}l}{\textit{Online Retrieval, Management, Refresh, and Writing}} \\
    LongLive-RAG~\cite{hu2026longliverag} & Content retrieval & Archived chunk KV & Fetches non-local chunks by embedding & Broad recall; query drift \\
    WorldPlay~\cite{sun2025worldplay} & Geometric retrieval & Pose-indexed frames & FoV-overlap lookup + Temporal Reframing & Good revisit; stale objects \\
    Memory Forcing~\cite{zhang2026memoryforcing} & Multi-bank cache & Sink/archive/work & Diversity promotion + pre-RoPE indexing & Fixed KV; FIFO archive loss \\
    Infinity-RoPE~\cite{yesiltepe2025infinityrope} & Prompt refresh & Sink + latest KV & Flushes mid-history + block-relative RoPE & Fast switch; drops detail \\
    MemRoPE~\cite{kim2026memrope} & Aggregate writing & Dual-scale EMA KV & Slow/fast EMA streams + online RoPE & Bounded; blurs events \\
    L3G-World~\cite{choi2026l3gworld} & Spatial writing & 3D Gaussians + VAE & Refines visible Gaussians on high error & Direct render; static bias \\
    \midrule
    \multicolumn{5}{@{}l}{\textit{Memory-Aware Optimization and Credit Assignment}} \\
    Resampling Forcing~\cite{guo2025resamplingforcing} & History augment. & Noised AR prefixes & AR-denoises real noisy history prefixes & Cuts drift; keeps GT target \\
    GIM-World~\cite{wei2026gimworld} & Memory-state loss & Compact 3D memory & Decodes past geometry vs.\ 3D teacher & Enforces 3D; training cost \\
    L2M~\cite{zhu2026learningtomemorize} & Learnable retention & Routed KV anchors & Frame router trained via full teacher & Adaptive; router overhead \\
    Connected SF~\cite{zhang2026connectedselfforcing} & Cross-chunk grad. & Replayed rollout KV & Shortcut Gradient Replay to past chunks & Longer credit; replay cost \\
    \bottomrule
  \end{tabular}
\end{table*}

\subsubsection{Memory-Aware Optimization}
\label{sec:memory_aware_optimization}

Online retrieval and writing still degrade if trained only on clean prefixes with fixed heuristics; memory-aware optimization closes this gap through \emph{training history distributions and memory objectives} and through \emph{learnable memory operators and temporal credit assignment}.

\medskip\noindent\textbf{Training History Distributions and Memory Objectives.}
Because memory built from clean ground-truth frames drifts quickly once self-generated errors enter the cache~\cite{huang2025selfforcing}, memory-aware training builds directly on the noised, resampled, and self-rollout history distributions in Section~\ref{sec:generation_paradigms} (Eq.~\eqref{eq:self_rollout}), populating caches from perturbed prefixes (DFoT~\cite{song2025dfot}, Resampling Forcing~\cite{guo2025resamplingforcing}) or extended student rollouts (LongLive~\cite{yang2025longlive}, Self-Forcing++~\cite{cui2025selfforcingpp}).
Beyond standard output-level matching or reward weighting~\cite{lu2025rewardforcing}, newer objectives supervise retained memory directly.
GIM-World~\cite{wei2026gimworld} queries its compressed memory from past camera poses to decode 3D geometry features matched against a frozen 3D teacher (discarded at inference), whereas LIVE~\cite{huang2026live} trains long-horizon recall by reversing forward rollouts and penalizing errors in recovering the initial frames.

\medskip\noindent\textbf{Learnable Memory Operators and Temporal Credit Assignment.}
Beyond adapting the generator to realistic histories under a fixed memory rule~\cite{yang2025longlive,sun2025worldplay,wang2026matrixgame3}, recent approaches train the memory operators themselves, including learned input packing~\cite{zhang2025framepack,chen2026contextforcing}, retrieval encoders~\cite{hu2026longliverag}, test-time memory weights~\cite{dalal2025tttvideo}, and retention routers.
In particular, Learning-to-Memorize (L2M)~\cite{zhu2026learningtomemorize} trains a lightweight frame router with full-context teacher supervision and sparsity regularization to select and periodically refresh long-term KV anchors.
A deeper bottleneck is temporal credit assignment across chunk boundaries (Eq.~\eqref{eq:context_gradient_boundary}), where the gradient-routing schemes reviewed in Section~\ref{sec:generation_paradigms} (SGF/SGF+~\cite{zhuang2026sgf,su2026sgfplus}, SRF~\cite{zhang2026vidus2,zhang2026vidus3}, and Connected Self Forcing~\cite{zhang2026connectedselfforcing}) extend credit from KV writers back into selected historical chunks without retaining the full rollout graph.
Recurrent and 3D memories such as VideoSSM~\cite{yu2025videossm} and L3G-World~\cite{choi2026l3gworld} similarly couple updater training with multi-window rollout or view-reconstruction supervision.

Persistent caches, spatial maps, and online refreshes preserve long-horizon coherence, yet they add extra compute and memory reads to every chunk.
Section~\ref{sec:real_time_generation} examines how acceleration and serving optimizations meet strict real-time latency budgets.

\subsection[Real-Time Serving and Acceleration]{\texorpdfstring{ Real-Time Serving and Acceleration}{Real-Time Serving and Acceleration}}
\label{sec:real_time_generation}

Running causal generation (Section~\ref{sec:causal_streaming_generation}) together with persistent memory (Section~\ref{sec:history_and_Memory}) puts heavy pressure on per-chunk latency (Eq.~\eqref{eq:chunk_latency}), KV memory footprint (Eq.~\eqref{eq:memory_kv_payload}), and per-step read traffic.
Real-time systems tackle this stack across four layers (Table~\ref{tab:realtime_acceleration_methods}): (1)~\emph{sampling acceleration and step distillation} to cut denoiser evaluations (Section~\ref{sec:sampling_schedule_acceleration}), (2)~\emph{model compression} to shrink per-call cost (Section~\ref{sec:model_compression}), (3)~\emph{efficient attention and parallel serving} to accelerate 3D kernels and overlap stages (Section~\ref{sec:efficient_attention_parallel}), and (4)~\emph{streaming VAE acceleration and decoder-free pixel generation} to remove codec bottlenecks (Section~\ref{sec:vae_acceleration}).

\subsubsection{Sampling Acceleration and Step Distillation}
\label{sec:sampling_schedule_acceleration}
\label{sec:distillation_acceleration}

For chunk $j$, let $\mathcal{S}_j$ be the sequence of denoiser evaluations, $n_e$ the active latent frames in evaluation $e$, and $\rho_e$ their spatial resolution.
Total denoising time decomposes as
\begin{equation}
 T_{\mathrm{den},j}
   =\sum_{e\in\mathcal{S}_j}D_e(n_e,\rho_e)+T_{\mathrm{aux},j},\qquad
 \mathrm{NFE}_j=|\mathcal{S}_j|,
 \label{eq:sampling_evaluation_cost}
\end{equation}
where $D_e$ is single-call cost, $T_{\mathrm{aux},j}$ is auxiliary scheduling overhead, and $\mathrm{NFE}_j$ is the number of function evaluations.
Two lines cut $T_{\mathrm{den},j}$ without losing fidelity or control accuracy: \emph{fast solvers, adaptive schedules, and multi-scale trajectories} lower $\mathrm{NFE}_j$, $n_e$, and early $\rho_e$ with little or no retraining, while \emph{few-step and guidance distillation} fold multi-step sampling and classifier-free guidance into 1--4 single-branch passes.

\medskip\noindent\textbf{Fast Solvers, Adaptive Schedules, and Multi-Scale Trajectories.}
Training-free acceleration cuts steps without changing model weights.
Deterministic and higher-order solvers such as DDIM~\cite{song2021ddim}, DPM-Solver++~\cite{lu2022dpmsolverpp}, and UniPC~\cite{zhao2023unipc} reduce discretization error at low step counts, while Align Your Steps~\cite{sabour2024ays} optimizes where timesteps sit along the trajectory and AdaptiveDiffusion~\cite{ye2024adaptivediffusion} skips redundant evaluations online.
Exploiting video redundancy directly, RhymeFlow~\cite{dai2026rhymeflow} picks keyframes after a short warm-up, gives non-keyframes larger strides, and projects skipped states so cross-frame attention stays aligned.
Taking a multi-scale trajectory approach instead, Pyramid Flow~\cite{jin2024pyramidflow} runs early denoising stages at compressed spatial resolutions and upsamples with corrective renoising only at the end, lowering per-call cost $D_e$ alongside total compute.
In causal streaming, any adaptive reuse cache must stay inside the active window and clear immediately on prompt edits.

\medskip\noindent\textbf{Few-Step and Guidance Distillation.}
When training-free solvers and adaptive trajectories reach their quality floor, distillation trains a student to reproduce multi-step sampling and dual-branch classifier-free guidance (CFG, $\widehat\epsilon_{\mathrm{cfg}}=\widehat\epsilon_{\mathrm{u}}+w(\widehat\epsilon_{\mathrm{c}}-\widehat\epsilon_{\mathrm{u}})$)~\cite{ho2022cfg} in 1--4 single-branch passes.
Building on progressive step halving~\cite{salimans2022progressivedistillation} and the trajectory-alignment, distribution-matching, and adversarial causal distillation families detailed in Section~\ref{sec:generation_paradigms} (including 1-step frame emission in AAPT~\cite{lin2025aapt}), streaming systems such as StreamDiT~\cite{kodaira2025streamdit} and JoyAI-Video-Edit~\cite{xiao2026joyaivideoedit} cut $\mathrm{NFE}_j$ to 1--4 evaluations per chunk.
To eliminate the 2$\times$ overhead of explicit CFG branches, guided distillation~\cite{meng2022guideddistillation} folds guidance into the student predictor itself: Waypoint-1.5~\cite{rajpal2026waypoint} collapses roughly 120 guided teacher passes into four single-branch calls for action-conditioned video.
When explicit guidance branches remain at test time, inference-time methods such as residual CFG~\cite{kodaira2025streamdiffusion}, CFG-Cache~\cite{lv2024fastercache}, and lightweight external guides~\cite{hsiao2024pnpdistillation} offer modular savings instead.

Once schedules and distillation reduce $\mathrm{NFE}_j$ to a few evaluations, further speedups depend on shrinking the cost $D_e$ of each forward pass (Section~\ref{sec:model_compression}).

\subsubsection{Model Compression}
\label{sec:model_compression}

Under a roofline model, single-evaluation latency $D_e$ (Eq.~\eqref{eq:sampling_evaluation_cost}) scales as
\begin{equation}
 D_e(n_e,\rho_e)
 \approx \max\!\left(\frac{\mathrm{FLOPs}_e}{\Pi_{\mathrm{comp}}},\,\frac{\mathrm{Bytes}_e}{\Pi_{\mathrm{mem}}}\right),
 \label{eq:compression_roofline}
\end{equation}
where $\Pi_{\mathrm{comp}}$ and $\Pi_{\mathrm{mem}}$ are effective compute throughput and memory bandwidth.
Under Eq.~\eqref{eq:compression_roofline}, because single-user streaming runs at batch size one, cutting weight and KV-cache traffic ($\mathrm{Bytes}_e$) is often as vital as cutting $\mathrm{FLOPs}_e$.
Three lines target this cost: \emph{low-bit quantization} to shrink tensor and KV traffic, \emph{structural pruning and dynamic token reduction} to drop redundant layers and patches, and \emph{compact codecs and linear backbones} to reduce token count or quadratic attention.

\medskip\noindent\textbf{Low-Bit Quantization.}
Quantizing weights, activations, and KV caches from 16-bit to 8-, 4-, or 2-bit formats directly cuts memory traffic and unlocks low-precision tensor cores~\cite{li2023q,xiao2023smoothquant,wu2024ptq4dit}.
Post-training quantization (PTQ) adapts precision without full retraining, using group scaling in Q-DiT~\cite{chen2025q}, token-wise mixed precision in ViDiT-Q~\cite{zhao2024vidit}, and sensitivity-aware mixed precision for few-step diffusion in MixDQ~\cite{zhao2024mixdq}.
To reach W4A4 without severe distortion, SVDQuant~\cite{li2024svdquant} absorbs extreme activation outliers into a fused 16-bit low-rank branch.
When ultra-low bit-widths stack onto few-step distilled students, quantization-aware fine-tuning (QAT) such as EfficientDM~\cite{he2024efficientdm} and QVGen~\cite{huang2026qvgen} recovers quality by adapting weights directly to rounding noise.
Beyond static weights, growing historical caches motivate on-the-fly KV quantization~\cite{ranganath2026kv}: Quant VideoGen (QVG)~\cite{xi2026quant} combines semantic smoothing with progressive residual quantization for training-free 2-bit KV caches, complementing predictive residual quantization in TempoKV~\cite{hu2026tempokv}.

\newcommand{\longRunInHeading}[1]{%
  \medskip\noindent\textbf{#1}%
  \ifdim\columnwidth<\textwidth\hfil\penalty0\hfilneg\fi}
\longRunInHeading{Structural Pruning and Dynamic Token Reduction.}
Whereas quantization shrinks tensor bit-width on a fixed graph, structural pruning removes redundant layers or channels permanently and token reduction merges similar video patches at runtime~\cite{li2024vidtome}.
Static depth pruning methods such as TinyFusion~\cite{fang2025tinyfusion} and SANA-1.5~\cite{xie2025sana} drop entire transformer blocks with minimal recovery tuning for uniform hardware speedups.
Bridging static pruning and adaptive execution, DyDiT~\cite{zhao2025dynamic} adjusts channel widths across timesteps and routes spatial tokens across layers so complex foregrounds receive more compute than static backgrounds, while Ms.~Forcing~\cite{li2026msforcing} applies noise-dependent multi-scale patchification and attention to cut rolling-window compute.
In interactive streams, however, aggressive spatial merging can blur small user-controlled objects and introduce per-chunk latency jitter.

\begin{table*}[t]
  \centering
  \caption{Comparison of Representative Real-Time Acceleration and Serving Methods (Section~\ref{sec:real_time_generation}). We list the method, acceleration layer, core mechanism, target cost, and streaming fit / trade-off.}
  \label{tab:realtime_acceleration_methods}
  \scriptsize
  \setlength{\tabcolsep}{5.0pt}
  \renewcommand{\arraystretch}{1.14}
  \begin{tabular}{@{}l l l l l@{}}
    \toprule
    \textbf{Method} & \textbf{Acceleration Layer} & \textbf{Core Mechanism} & \textbf{Target Cost} & \textbf{Streaming Fit / Trade-off} \\
    \midrule
    \multicolumn{5}{@{}l}{\textit{Sampling Schedules and Step / CFG Distillation}} \\
    RhymeFlow~\cite{dai2026rhymeflow} & Adaptive schedule & Keyframe strides + state projection & Frame evals ($n_e$) & Needs causal adaptation \\
    Pyramid Flow~\cite{jin2024pyramidflow} & Multi-scale trajectory & Low-res early + full-res final stage & Per-step cost ($D_e$) & Needs multi-scale training \\
    AAPT~\cite{lin2025aapt} & Few-step distill. & Adversarial post-train + student-forcing & Step count ($\mathrm{NFE}_j$) & 1-step causal emission \\
    Waypoint-1.5~\cite{rajpal2026waypoint} & Joint CFG+step distill. & Folds dual-branch CFG into 4 steps & Guidance + $\mathrm{NFE}_j$ & Fixed scale; fast actions \\
    \midrule
    \multicolumn{5}{@{}l}{\textit{Model, KV-Cache, and Codec Compression}} \\
    SVDQuant~\cite{li2024svdquant} & Low-bit PTQ (W4A4) & Fused 16-bit low-rank branch for outliers & Weights + FLOPs & Low traffic; kernel fusion \\
    QVG~\cite{xi2026quant} & KV quantization & Semantic smoothing + 2-bit residuals & KV bytes ($B_{\mathrm{KV}}$) & Training-free; drift risk \\
    DyDiT~\cite{zhao2025dynamic} & Dynamic pruning & Timestep-adaptive widths + token routing & Active FLOPs & Content-dependent jitter \\
    LTX-Video~\cite{hacohen2024ltx} & High-comp.\ codec & 1:192 spatio-temporal causal 3D VAE & Token count ($N_{\mathrm{tok}}$) & Cuts DiT + VAE latency \\
    SANA-Video~\cite{chen2026sana} & Linear-attn.\ DiT & Blockwise $O(N_{\mathrm{tok}})$ linear attention states & Attention ($O(N_{\mathrm{tok}})$) & Constant mem.; detail cap \\
    \midrule
    \multicolumn{5}{@{}l}{\textit{Efficient Attention Kernels, Caching, and Unified Serving}} \\
    SageAttention2/3~\cite{zhang2024sageattention2,zhang2026sageattention3} & Quantized dense attn. & INT4/FP4 $QK^\top$ \& FP8 $PV$ w/ smoothing & Attn.\ HBM/ALU & Plug-and-play; GPU-gen \\
    SVG2~\cite{yang2026sparse} & Tile-aligned sparsity & Semantic token permutation to blocks & Sparse $T_{\mathrm{attn}}$ & Fast; needs mem.\ pairing \\
    TaylorSeer~\cite{liu2025reusing} & Predictive caching & Taylor extrapolation of skipped features & Multi-step calls & Best on $>4$-step models \\
    StreamDiffusionV2~\cite{feng2025streamdiffusionv2} & Multi-GPU pipeline & Cross-GPU pipeline + SLO Stream Batch & Steady-state FPS & High FPS; pipeline delay \\
    vLLM-Omni~\cite{yin2026vllm} & Disaggregated serving & Unified MLLM--DiT--VAE async graph & E2E tail latency & Hides codec; complex sys. \\
    \midrule
    \multicolumn{5}{@{}l}{\textit{Streaming VAE Acceleration and Decoder-Free Pixel Emission}} \\
    Flash-VAED~\cite{zhu2026flashvaed} & Conv-VAE compression & Pruning + staged op opt.\ + distillation & Decode ($V$) & $\sim 6\times$ decode; drop-in \\
    LiveVAE~\cite{an2026livevae} & Enc.+dec.\ streaming VAE & $7\times 7$ causal window + 1-frame KV & Encode + decode & $13.4\times$ enc+dec; V2V fit \\
    FastFrames~\cite{chou2026fastframes} & Direct pixel head & 3-block causal ConvNeXt on DiT tokens & Decode ($V$) & $\sim 1$\,ms decode; DiT-tied \\
    PixVid~\cite{song2026pixvid} & Pixel-space lifting & Remove temporal compression + conv head & Ctrl.\ latency & 1-frame ctrl.\ (34\,ms) \\
    \bottomrule
  \end{tabular}
\end{table*}

\medskip\noindent\textbf{Compact Codecs and Linear Backbones.}
Rather than compressing a quadratic DiT post hoc~\cite{kim2024bk} at the risk of jitter, recent architectures cut the latent token count $N_{\mathrm{tok}}$ at the codec or replace $O(N_{\mathrm{tok}}^2)$ self-attention with linear mixers.
Building on deep spatial compression~\cite{chen2025deep}, LTX-Video~\cite{hacohen2024ltx} adopts a 1:192 spatio-temporal causal 3D Video-VAE so the denoiser operates on far fewer latent tokens, lowering both denoising and decoding latency (with dedicated streaming codec acceleration detailed in Section~\ref{sec:vae_acceleration}).
At the sequence-mixer level, SANA-Video~\cite{chen2026sana} extends linear-attention DiTs~\cite{xie2024sana} to streaming video through blockwise $O(N_{\mathrm{tok}})$ linear attention with constant-memory state updates, parallel to Mamba-based state-space video backbones such as LinGen~\cite{wang2025lingen} and ZigMa~\cite{hu2024zigma}.

Even with few-step compressed backbones, 3D attention kernels and multi-stage serving stalls still govern tail latency; Section~\ref{sec:efficient_attention_parallel} reviews system-level execution optimizations.

\subsubsection{Efficient Attention and Parallel Serving}
\label{sec:efficient_attention_parallel}

Across $p$ accelerators, effective step latency scales as
\begin{equation}
 T_{\mathrm{step}}(p)
 = \frac{T_{\mathrm{attn}}^{\mathrm{sparse}} + T_{\mathrm{linear}}}{p}
   + T_{\mathrm{comm}}(p)
   - T_{\mathrm{overlap}}(p),
 \label{eq:parallel_step_latency}
\end{equation}
where $T_{\mathrm{linear}}$ is non-attention linear and feed-forward time, $T_{\mathrm{comm}}(p)$ is inter-device communication, and $T_{\mathrm{overlap}}(p)\le T_{\mathrm{comm}}(p)$ is transfer time hidden via asynchronous execution.
System optimizations target this latency along three fronts: \emph{low-precision and sparse attention kernels} to lower $T_{\mathrm{attn}}^{\mathrm{sparse}}$, \emph{cross-step feature caching and serving KV management} to avoid redundant recomputation, and \emph{multi-device pipelining and unified omni-modal serving} to parallelize across $p$ GPUs and maximize $T_{\mathrm{overlap}}(p)$.

\longRunInHeading{Low-Precision and Sparse Attention Kernels.}
FlashAttention-2 and FlashAttention-3~\cite{dao2024flashattention,shah2024flashattention} cut HBM traffic via on-chip SRAM tiling while keeping full dense connectivity.
Building plug-and-play quantized dense attention atop this tiling, the SageAttention family~\cite{zhang2025sageattention} smooths outliers and lowers precision to per-thread INT4 $QK^\top$ and FP8 $PV$ in SageAttention2~\cite{zhang2024sageattention2}, and to microscaling FP4 tensor cores in SageAttention3~\cite{zhang2026sageattention3}.
To drop weak token pairs directly in long 3D streams, structured sparsity aligns masks with GPU tiles~\cite{xiao2024efficient,yang2025longlive,zhang2025fast,xi2025sparse}.
Sparse VideoGen~2 (SVG2)~\cite{yang2026sparse} permutes semantically similar tokens into dense blocks to raise effective sparsity without losing visual fidelity, alongside $O(N_{\mathrm{tok}}\log N_{\mathrm{tok}})$ Radial Attention~\cite{li2026radial} and hybrid Sparse-Linear Attention~\cite{zhang2026sla}.

\medskip\noindent\textbf{Cross-Step Feature Caching and Serving KV Management.}
Beyond accelerating individual kernels, caching eliminates redundant computation across steps and chunks.
Multi-step denoisers exhibit strong feature redundancy across adjacent steps~\cite{ma2024deepcache}, motivating broadcast and adaptive reuse policies such as PAB~\cite{zhao2025real}, FasterCache~\cite{lv2024fastercache}, ToCa~\cite{zou2024accelerating}, and TeaCache~\cite{liu2025timestep}.
Moving from direct reuse to forecasting, TaylorSeer~\cite{liu2025reusing} extrapolates skipped DiT features via Taylor series from cached trajectories to lower error at high skip ratios.
Once few-step distillation compresses sampling to 1--4 steps, runtime caching shifts from step features to cross-chunk KV management.
Serving engines then adopt paged blocks from PagedAttention~\cite{kwon2023efficient} and prefix reuse from RadixAttention~\cite{zheng2024sglang}, paired with strict cache invalidation when user prompts change~\cite{yang2025longlive}.

\medskip\noindent\textbf{Multi-Device Pipelining and Unified Omni-Modal Serving.}
When single-GPU kernels and caching still cannot meet real-time targets, multi-device parallelism scales compute across accelerators ($p>1$ in Eq.~\eqref{eq:parallel_step_latency}) and overlaps stage handoffs.
Sequence-parallel primitives such as DeepSpeed-Ulysses~\cite{jacobs2023deepspeed}, Ring Attention~\cite{liu2024ringattention}, DistriFusion~\cite{li2024distrifusion}, Video-Infinity~\cite{tan2024videoinfinity}, and xDiT~\cite{fang2024xdit} cut single-step latency by splitting tokens across GPUs, whereas temporal pipelining~\cite{kodaira2025streamdiffusion} overlaps consecutive frames to raise steady-state FPS.
Tailoring multi-GPU execution to live causal video, StreamDiffusionV2~\cite{feng2025streamdiffusionv2} combines cross-GPU pipeline orchestration, service-level-objective (SLO)-aware Stream Batch scheduling, and motion-aware noise control to sustain real-time frame rates under dynamic prompts.
In production, interactive systems also chain multimodal large language models (MLLMs), action encoders, diffusion backbones, and VAEs, where ad-hoc multi-process scripts add severe synchronization stalls.
Extending disaggregated LLM serving~\cite{zhong2024distserve} to multimodal graphs, vLLM-Omni~\cite{yin2026vllm} executes autoregressive encoders, diffusion backbones, and VAEs inside one disaggregated runtime with asynchronous inter-stage pipelining and low-overhead tensor connectors, hiding codec latency behind denoising (Eq.~\eqref{eq:chunk_pipeline}) to bound tail jitter.

Yet once few-step distillation and fast kernels compress denoising to tens of milliseconds, the video codec itself becomes the critical path in both serial execution and pipelined loops; Section~\ref{sec:vae_acceleration} reviews dedicated VAE acceleration and decoder-free pixel emission.

\subsubsection{Streaming VAE Acceleration\PaperTitleBreak and Decoder-Free Pixel Generation}
\label{sec:vae_acceleration}

For $b$ latent frames, per-chunk codec time is written as
\begin{equation}
 T_{\mathrm{codec}}(b) = \mathbb{I}_{\mathrm{enc}}\,E(b) + V(b),
 \label{eq:codec_latency_cost}
\end{equation}
where $V(b)$ is decoding latency (Eq.~\eqref{eq:chunk_latency}) and $\mathbb{I}_{\mathrm{enc}}\in\{0,1\}$ activates live encoding $E(b)$ in editing or closed-loop perception.
Under 1--4 step distillation, an unoptimized VAE can take over half of chunk latency~\cite{kang2026flashdecoder,chou2026fastframes} and bottleneck $\Delta_{\mathrm{pipe}}(b)$ (Eq.~\eqref{eq:chunk_pipeline}), while temporal compression ties control-to-display latency to multi-frame latent chunks~\cite{song2026pixvid}.
Three strategies reduce $T_{\mathrm{codec}}(b)$ in Eq.~\eqref{eq:codec_latency_cost}: compressed causal Conv-VAEs for drop-in decoding, causal transformer codecs for fast live encoding and decoding ($\mathbb{I}_{\mathrm{enc}}=1$), and decoder-free pixel heads that bypass the external VAE.

\medskip\noindent\textbf{Compressed and Factorized Causal Conv-VAEs.}
Boundary-cached causal Conv-VAEs (Section~\ref{sec:causal_streaming_generation}; e.g., Wan-VAE and StreamDiffusionV2~\cite{feng2025streamdiffusionv2}) remove lookahead stalls, yet high-resolution upsampling remains expensive.
Preserving pretrained latent spaces for drop-in replacement, Flash-VAED~\cite{zhu2026flashvaed} combines channel pruning, staged operator optimization, and distillation, while LightVAE~\cite{gu2026lightvae} factorizes causal 3D convolutions into spatial responses paired with cached low-rank temporal updates.
Targeting edge GPUs and mobile deployment, Turbo-VAED~\cite{zou2026turbovaed} adopts 3D depthwise separable convolutions and decoupled pixel shuffle, whereas lightweight proxy decoders in DiagDistill~\cite{liu2026diagdistill} trade minor reconstruction fidelity for millisecond decoding alongside FP8 and kernel-remapped streaming editing codecs~\cite{xiao2026joyaivideoedit,zhao2026sanastreaming}.

\medskip\noindent\textbf{Causal Transformer and Encoder-Decoder Streaming Codecs.}
Moving beyond convolutional upsampling, attention and shifted-window codecs lower high-resolution activation cost, align with generator chunks, and extend acceleration to live encoding.
FlashDecoder~\cite{kang2026flashdecoder} decodes one latent frame at a time via a causal transformer with a rolling KV cache to sharply cut the decoder's share of chunk latency, while StreamRender-H3~\cite{li2026streamrenderh3} combines pruned decoder depth with shifted spatial windows over short latent chunks.
When live inputs require continuous encoding ($\mathbb{I}_{\mathrm{enc}}=1$), LiveVAE~\cite{an2026livevae} applies local causal window attention with single-frame KV caching symmetrically across both encoder and decoder, and FastVAE in M2R~\cite{shin2026mesh} distills symmetric encoder-decoder shifted-window codecs aligned to the Wan~2.2 latent space.
Complementing fixed-rate VAEs, deep-compression and adaptive-budget streaming tokenizers~\cite{chen2025dcvideogen,yan2025elastictok,li2025adaptok} (Section~\ref{sec:causal_architectures}) shrink token count $N_{\mathrm{tok}}$ directly to lower denoiser, KV-cache, and codec costs together.

\medskip\noindent\textbf{Decoder-Free Pixel Emission and Frame-Level Control.}
Even accelerated latent codecs retain an external decoding stage and multi-frame chunk granularity; to bypass external upsampling entirely, recent work predicts RGB directly from DiT features.
FastFrames~\cite{chou2026fastframes} attaches lightweight causal 3D ConvNeXt blocks to a frozen DiT on the low-resolution token grid followed by linear unfolding, bringing per-latent decoding down to $\sim 1$\,ms and substantially cutting control-to-frame delay (the pre-buffering portion of $\Delta_{\mathrm{resp}}$) on causal backbones such as Causal Forcing++~\cite{zhao2026causalforcingpp}; conversely, DWD~\cite{chen2026dwd} fine-tunes the final DiT blocks with a last-step linear pixel head on pretrained video generators.
Removing temporal compression altogether, PixVid~\cite{song2026pixvid} decodes single-frame tokens via a cached causal head, trading steady-state throughput for much lower single-frame control-to-display latency and highlighting the trade-off between drop-in latent codecs and DiT-coupled pixel emitters.

Together, the perception, causal generation, persistent memory, and real-time serving primitives in Sections~\ref{sec:streaming_understanding_interaction}--\ref{sec:real_time_generation} form the core stack integrated into the interactive systems and applications reviewed next in Section~\ref{sec:interactive_systems}.
}%

\section{Interactive Systems and Applications}
\label{sec:interactive_systems}
\ArxivChapter{%
\subsection{User-Centric Closed-Loop Interaction Mechanisms}
\label{sec:user_centric_interaction_mechanisms}
\label{sec:closed_loop_human_feedback}

In direct manipulation, users adjust their actions as they observe the effects~\cite{shneiderman1983direct}. A correction may arrive while newer frames await playback.
At step $j$ in Fig.~\ref{fig:user_interaction_loop}, the user's input $u_j$ is drawn from user response policy $\pi_{\mathrm{user}}$ conditioned on the frames displayed so far, $\widehat{x}_{\le t_{\mathrm{disp},j}}$. For model history $\mathcal{H}_j$ (abstracting the local and persistent state $(\mathcal{L}_j,\mathcal{M}_j)$ from Section~\ref{sec:history_and_Memory}), the loop takes the form
\begin{equation}
  \begin{aligned}
    u_j &\sim \pi_{\mathrm{user}}\!\big(\cdot \mid \widehat{x}_{\le t_{\mathrm{disp},j}}\big), \qquad
    c_j = \Phi\!\big(u_{\le j},\, \mathcal{H}_j\big), \\
    \widehat{z}_{\Omega_j} &= G_\theta\!\big(\epsilon_j;\, \mathcal{H}_j,\, c_j\big), \qquad
    \mathcal{H}_{j+1} = \mathcal{U}\!\big(\mathcal{H}_j,\, \widehat{z}_{\Omega_j},\, c_j\big).
  \end{aligned}
  \label{eq:user_feedback_loop}
\end{equation}
The encoder $\Phi$ maps incoming signals to a control $c_j$, which guides the chunk sampler $G_\theta$ to synthesize the next uncommitted latent chunk $\widehat{z}_{\Omega_j}$ from noise $\epsilon_j$. A streaming decoder produces the frames for playback, and $\mathcal{U}$ updates the history (Section~\ref{sec:core_technologies}).

\medskip\noindent\textbf{Interaction signals.}
Users can specify where an object should move by dragging points in MotionStream~\cite{shin2026motionstream}, or specify what acts on it by varying a force in StreamForce~\cite{wang2026streamforce}.
Hunyuan-GameCraft maps keyboard and mouse input to camera motion~\cite{li2025gamecraft}. Genie lets users choose among discrete actions learned from unlabeled video~\cite{bruce2024genie}.
During playback, a user can switch the style reference in RTR-DiT~\cite{lyu2026rtrdit} or interrupt a spoken reply in Higgs Realtime Duplex~\cite{boson2026higgsduplex}.
DyStream uses implicit cues from both participants' audio to animate the listener's reactions~\cite{chen2026dystream}.

\medskip\noindent\textbf{Applying a correction.}
In chunkwise generators such as CausVid~\cite{yin2025causvid}, the chunk boundary determines when a new command can first influence synthesis. Frames queued under the previous command delay its visible effect unless the player discards them.
In robot control, real-time chunking fixes the actions that will execute during inference and replans the rest~\cite{black2025realtimechunking}.

A superseded prompt can persist in the generator's cache. LongLive recomputes cached keys and values from previously generated frames and the new prompt to preserve scene continuity through a switch~\cite{yang2025longlive}.
On a return visit, WorldMem uses camera poses and timestamps to recover the relevant view of a changing scene~\cite{xiao2025worldmem}.
DreamZero replaces predicted frames in its cache with camera observations after each robot action chunk~\cite{ye2026dreamzero}.

\medskip\noindent\textbf{Measuring responsiveness.}
Control-to-display latency $\Delta_{\mathrm{resp}}$ runs from an input event to the first displayed frame that reflects it (Fig.~\ref{fig:user_interaction_loop}):
\begin{equation}
  \Delta_{\mathrm{resp}}
  = \Delta t_{\mathrm{in}}
  + \Delta t_{\mathrm{wait}}
  + \Delta t_{\mathrm{gen}}
  + \Delta t_{\mathrm{out}}.
  \label{eq:control_to_display_latency}
\end{equation}
The four terms cover input handling and parsing, waiting for the next chunk boundary that accepts controls, generation and decoding, and playback buffering and display.
FastFrames reports 36\,ms to generate a single 480p frame with its 1.3B model on one B200~\cite{chou2026fastframes}. Batching frames can raise throughput while delaying the next response, motivating deadline-aware batching (Section~\ref{sec:efficient_attention_parallel})~\cite{feng2025streamdiffusionv2}.
In a direct-touch study, added latency impaired dragging most for small or distant targets~\cite{jota2013latency}. In conversation, Stivers et al.\ found that the modal interval from question end to response onset was 0--200\,ms in each of ten languages~\cite{stivers2009turntaking}. Standardized protocols for jointly evaluating control-to-display latency, steady-state throughput, and long-horizon consistency appear in Appendix~\ref{sec:benchmarks_evaluation}.

\subsection{Live Video Interaction and Full-Duplex Systems}
\label{sec:live_video_interaction}
\label{sec:higgs_realtime_duplex}

A drag gesture can deform a photograph, specify motion for an entire clip, or redirect an object during playback. In full-duplex dialogue, incoming speech or video can change an agent's response while it is speaking. Table~\ref{tab:live_duplex_systems} identifies where each system accepts input and what it produces online.

\begin{table*}[!tb]
  \centering
  \caption{Scene manipulation and duplex dialogue. Clip-level controls are supplied before synthesis. For streaming systems, timing figures are those reported by the authors.}
  \label{tab:live_duplex_systems}
  \scriptsize
  \setlength{\tabcolsep}{5.0pt}
  \renewcommand{\arraystretch}{1.14}
  \begin{tabular}{@{}l l l l@{}}
    \toprule
    \textbf{Method} & \textbf{Input} & \textbf{Mechanism} & \textbf{Output and Timing} \\
    \midrule
    \multicolumn{4}{@{}l}{\textit{Scene Manipulation}} \\
    Generative Image Dynamics~\cite{li2024generativeimagedynamics} & Drag on an image & Predicted oscillation modes & Interactive image deformation \\
    PhysGen~\cite{liu2024physgen} & Force or torque & Rigid-body simulation & Live simulation, offline diffusion refinement \\
    Motion Prompting~\cite{geng2025motionprompting} & Point tracks & Trajectory conditioning & Video clip \\
    Go-with-the-Flow~\cite{burgert2025gowiththeflow} & Optical flow & Flow-warped noise & Video clip \\
    Force Prompting~\cite{gillman2025forceprompting} & Point force or wind & Force-conditioned diffusion & Video clip \\
    MotionStream~\cite{shin2026motionstream} & Live drag or camera path & Causal trajectory conditioning & Up to 29\,FPS at 480p on one H100 \\
    StreamForce~\cite{wang2026streamforce} & Time-varying forces & Masked force maps & 16.6\,FPS at $832\times480$ on one H200, 0.6\,s latency \\
    \midrule
    \multicolumn{4}{@{}l}{\textit{Duplex Conversation}} \\
    Moshi~\cite{defossez2024moshi} & Speech & Parallel speaker streams & Speech during the user's turn \\
    MiniCPM-o 4.5~\cite{cui2026minicpmo45} & Video and speech & Time-aligned multimodal streams & Spoken responses to a live scene \\
    Wan-Streamer v0.1~\cite{huang2026wanstreamer} & Video and speech & Joint audio and video generation & Synchronized speech and video at 25\,FPS \\
    Duo v1~\cite{cao2026duo} & Video and speech & Turn-taking and causal diffusion & Audio and video in 17-frame chunks at 24\,FPS \\
    Higgs Realtime Duplex~\cite{boson2026higgsduplex} & Video, speech, tool results & Front model and causal decoders & Speech and face in 160\,ms chunks \\
    \bottomrule
  \end{tabular}
\end{table*}

\subsubsection{Direct Scene Manipulation and Causal Control}
\label{sec:live_image_dynamics}
\label{sec:live_motion_force_conditioning}
\label{sec:live_causal_control}

\noindent\textbf{Simulating a scene.}
Davis et al.~\cite{davis2015modalbases} extracted vibration modes from optical flow in a recorded video to simulate how the object would respond to a new force. Generative Image Dynamics~\cite{li2024generativeimagedynamics} predicts related modes from a single photograph. Dragging a branch and releasing it excites those modes, so the branch continues to oscillate. PhysGen~\cite{liu2024physgen} instead estimates rigid-body parameters and simulates contact under an applied force or torque. Its browser demo displays the simulation directly. The full method adds a diffusion pass to refine the rendered clip.

\medskip\noindent\textbf{Specifying motion before synthesis.}
A trajectory specifies where an object should go. DragAnything~\cite{wu2024draganything} assigns separate paths to selected objects, while Motion Prompting~\cite{geng2025motionprompting} accepts sparse or dense point tracks for both object and camera motion. Go-with-the-Flow~\cite{burgert2025gowiththeflow} encodes motion in the initial noise by warping it along optical flow. A force specifies what acts on an object and leaves the resulting path to the model. Force Prompting~\cite{gillman2025forceprompting} learns the effects of a local push or wind from simulated examples. In all four methods, the user supplies the control for the clip in advance.

\medskip\noindent\textbf{Revising motion during playback.}
MotionStream~\cite{shin2026motionstream} accepts new drag points as frames arrive. Its causal generator uses CausVid's initialization from a bidirectional teacher~\cite{yin2025causvid} and trains on its own rollouts as in Self Forcing~\cite{huang2025selfforcing} (Section~\ref{sec:causal_streaming_generation}). Its attention cache retains the initial frame to limit drift, though the model can then preserve elements of the starting scene after the camera has moved elsewhere. 4DStreamCtrl~\cite{li20264dstreamctrl} uses 3D point tracks to control camera and object motion jointly, including changes in depth. For physical interaction, StreamForce~\cite{wang2026streamforce} accepts changes in the direction and magnitude of local or global forces during generation. PhysStream~\cite{chen2026physstream} lets users change an object's velocity in a tabletop scene and feeds position and tracking maps from the generated frames back into the next prediction.

\subsubsection{Full-Duplex Audiovisual Agents\PaperTitleBreak and Asynchronous Execution}
\label{sec:higgs_audiovisual_generation}
\label{sec:higgs_asynchronous_execution}
\label{sec:higgs_interaction_policies}

\noindent\textbf{Dual-track synchronization and clock pacing.}
Moshi~\cite{defossez2024moshi} represents the user's and the agent's speech as parallel streams, so a listener can acknowledge or interrupt the speaker mid-utterance. MiniCPM-o 4.5~\cite{cui2026minicpmo45} aligns incoming video and audio with outgoing speech on a common timeline, allowing a change in the scene to prompt a spoken comment. Wan-Streamer v0.1~\cite{huang2026wanstreamer} uses a single transformer with block-causal attention to generate both speech and video. The authors measure about 200\,ms of model-side control-to-display latency and estimate 550\,ms for a remote user, assuming a 350\,ms network round trip.
In Duo v1~\cite{cao2026duo}, the autoregressive Intent module uses live video and transcripts to decide every 17 frames whether to speak or wait. The Realization module generates audio and video from Intent's hidden states, even when the agent waits.
Across duplex designs, a key trade-off is sampling cadence across modalities: coupling high-rate audio with slower visual polling lowers compute cost, yet risks missing transient visual cues between frames. For example, Higgs Realtime Duplex~\cite{boson2026higgsduplex} advances on a fixed 160\,ms clock (even during silence) with one audio token per step while polling camera frames only every six steps (0.96\,s), feeding causal flow-matching speech and diffusion facial decoders conditioned on a reference voice and portrait (Fig.~\ref{fig:higgs_duplex_pipeline}).

\begin{figure}[t]
  \centering
  \includegraphics[width=\columnwidth]{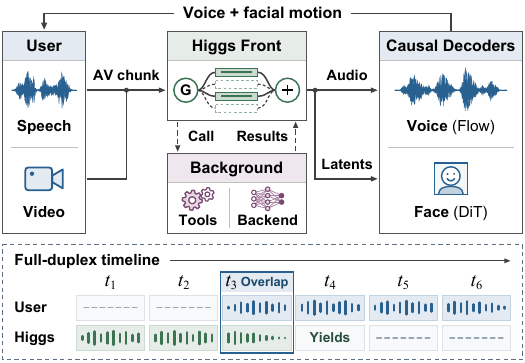}
  \caption{Representative dual-speed full-duplex audiovisual architecture (illustrated via Higgs Realtime Duplex~\cite{boson2026higgsduplex}). The front model receives speech and camera input while generating voice and facial motion. Tool results can arrive during either speaker's turn.}
  \label{fig:higgs_duplex_pipeline}
\end{figure}

\medskip\noindent\textbf{Asynchronous reasoning, memory, and tool delegation.}
To prevent multi-second reasoning or external API queries from stalling the live audiovisual clock, full-duplex agents decouple fast turn-level interaction from slow background execution.
Thinking Machines Lab's interaction model delegates work to a background model that can use tools while the foreground model continues the exchange~\cite{thinkingmachines2026interactionmodels}, echoing asynchronous perception--decision--reaction splits in streaming video agents such as Dispider~\cite{qian2025dispider}.
In dual-speed audiovisual pipelines (Fig.~\ref{fig:higgs_duplex_pipeline}), a lightweight foreground model maintains conversational pacing and injects partial tool results as soon as they arrive, while a larger background model operates over shared context paired with sliding audiovisual windows and compacted text summaries~\cite{smola2026talking}.

\medskip\noindent\textbf{Turn-taking policies and visual reactivity.}
A listener's ``mm-hm'' can encourage the agent to continue, while a correction calls for it to yield. Ohashi et al.~\cite{ohashi2026interactivity} train Moshi and PersonaPlex with separate rewards for pauses, turn-taking, backchannels, and interruptions, while policy distillation integrates conversational pacing, delegation, and task completion into unified foreground controllers~\cite{boson2026higgsduplex}, and interruption-aware schedulers such as AVTR-1~\cite{kravtsov2026avtr} discard uncommitted speech upon barge-in. Yet live agents still rarely let subtle visual cues such as gaze and head motion alter spoken responses~\cite{mazumdar2026videofdb}; Appendix~\ref{sec:benchmarks_understanding_avatars} reviews full-duplex dialogue, proactive visual triggering, and tool-completion benchmarks.

\subsection{Digital Humans}
\label{sec:digital_humans}

Talking-head synthesis traditionally focuses on synchronizing a speaker's face with speech~\cite{meng2026talkingheadsurvey,zhang2026talkingheadpractice}.
A conversational avatar also moves while listening. A partner's words or gestures may prompt a nod, a change of gaze, or a smile~\cite{ng2022learningtolisten,ki2026avatarforcing}.
Both kinds of motion must preserve the avatar's appearance across turns and reach the viewer in time for a reply. Table~\ref{tab:digital_human_systems} compares how portrait and conversational systems generate these movements.

\begin{table*}[!tb]
\centering
\caption{Speech-driven avatar methods and their reported operating conditions. Renderer throughput, audio lookahead, and time to first frame are reported separately.}
\label{tab:digital_human_systems}
\scriptsize
\setlength{\tabcolsep}{5.0pt}
\renewcommand{\arraystretch}{1.14}
\begin{tabular}{@{}l l l@{}}
\toprule
\textbf{Method} & \textbf{Representation and Conditioning} & \textbf{Output or Reported Timing} \\
\midrule
\multicolumn{3}{@{}l}{\textit{Speech-Driven Portraits}} \\
VASA-1~\cite{xu2024vasa} & Face dynamics and head pose in a learned motion space & Talking face from one portrait and a speech stream \\
Ditto~\cite{li2025ditto} & Motion-space diffusion with overlapping audio segments & Streamed portrait with pose, gaze, and expression controls \\
EMO / Hallo3~\cite{tian2024emo,cui2025hallo3} & Audio-conditioned video diffusion & Portrait video synthesized from a supplied audio clip \\
GSTalker~\cite{chen2024gstalker} & Person-specific 3D Gaussians deformed by speech & 125\,FPS rendering after fitting to 3--5 minutes of footage \\
\midrule
\multicolumn{3}{@{}l}{\textit{Streaming Generation and Conversational Motion}} \\
Live Avatar~\cite{huang2026liveavatar} & Causal video diffusion with denoising steps split across GPUs & 45\,FPS at $720\times400$ on five H100s, 1.21\,s to first frame \\
SoulX-FlashTalk~\cite{shen2026flashtalk} & Bidirectional denoising within each chunk & 32\,FPS at $720\times416$ on eight H800s, 0.87\,s startup \\
SoulX-FlashHead~\cite{yu2026flashhead} & Video diffusion with a compressed latent representation & Lite model renders 96\,FPS on one RTX 4090 \\
AvatarForcing (Cui et al.)~\cite{cui2026avatarforcing} & Joint denoising of chunks at different noise levels & One clean chunk emitted per window update \\
StreamAvatar~\cite{sun2026streamavatar} & Reference-conditioned video with speaking and listening branches & 25\,FPS at $928\times704$ on two H800s, 1.20\,s including buffering \\
DyStream~\cite{chen2026dystream} & Autoregressive face motion from two audio tracks & Up to 60\,ms audio lookahead for speech, zero for listening \\
Avatar Forcing (Ki et al.)~\cite{ki2026avatarforcing} & Diffusion forcing conditioned on user audio and motion & Reactions to verbal and facial cues \\
\bottomrule
\end{tabular}
\end{table*}

\subsubsection{Speech-Driven Motion and Identity over Time}
\label{sec:digital_humans_conditioning}
\label{sec:digital_humans_memory}

Speech can drive lip pixels, facial geometry, or an entire portrait. Wav2Lip uses a pretrained audiovisual synchronization model to supervise mouth movements~\cite{prajwal2020wav2lip}. FaceFormer predicts a sequence of 3D face meshes from speech features and past facial motion~\cite{fan2022faceformer}.
VASA-1 and Ditto separate motion from appearance, so one portrait can be animated across utterances~\cite{xu2024vasa,li2025ditto}. EMO and Hallo3 synthesize portrait video directly, whereas GSTalker learns an audio-driven deformation field for each person's 3D Gaussians~\cite{tian2024emo,cui2025hallo3,chen2024gstalker}.

In a live system, each prediction depends on how much speech has arrived. Let $A_j$ contain the audio features available when chunk $j$ is generated, $z^{\mathrm{port}}$ the reference portrait latent, $\mathcal H_j$ the retained history, and $c_j$ any expression or pose controls. For an avatar, the generation step in Eq.~\eqref{eq:user_feedback_loop} becomes
\begin{equation}
\widehat z_{\Omega_j} = G_\theta\!\left(\epsilon_j;\,
\mathcal H_j,A_j,z^{\mathrm{port}},c_j\right).
\label{eq:streaming_avatar}
\end{equation}
Even a causal visual decoder (Eq.~\eqref{eq:streaming_avatar}) must wait for the samples its audio encoder uses. Ditto adapts HuBERT to 0.4\,s audio segments using cached context and blends motion where segments overlap~\cite{li2025ditto}. DyStream's speaking branch uses up to 60\,ms of future audio to anticipate mouth movements, while its listening branch responds using only current and past audio~\cite{chen2026dystream}.

As older frames leave the visual context, a bounded history can lose the cues that identify the speaker (Section~\ref{sec:history_and_Memory}). StreamAvatar keeps the portrait in its attention cache and reassigns its relative position as the window moves~\cite{sun2026streamavatar}. Cui et al.\ use a separate appearance anchor and recent clean frames to preserve both identity and continuity at chunk boundaries~\cite{cui2026avatarforcing}. SoulX-FlashTalk instead trains on its own preceding chunks so that the model learns to recover from earlier errors~\cite{shen2026flashtalk}.

Speech constrains lip motion more tightly than hand trajectories. For upper-body animation, EchoMimicV2 uses pose guidance, and OmniHuman-1 mixes audio and pose conditioning during training~\cite{meng2025echomimicv2,lin2025omnihuman1}. LiveGesture generates full-body SMPL-X motion from incoming speech with zero lookahead~\cite{saleem2026livegesture}, while StreamAvatar renders gestures directly in a stream of video frames~\cite{sun2026streamavatar}.

\subsubsection{Conversational Timing and Listener Motion}
\label{sec:digital_humans_realtime}
\label{sec:digital_humans_interaction}

Throughput is commonly expressed as the real-time factor
\begin{equation}
\mathrm{RTF}=\frac{T_{\mathrm{compute}}}{T_{\mathrm{media}}}.
\label{eq:avatar_rtf}
\end{equation}
An RTF below one means that generation keeps pace with playback on average. The user may still wait for the first visible response. For example, StreamAvatar's reported 1.20\,s delay includes 0.48\,s to collect one input chunk~\cite{sun2026streamavatar}. An interruption tests a different part of the system. AVTR-1 measures interruption delay from the voice agent's stop signal to the end of audible avatar speech. Its scheduler drops speech still awaiting admission, while the portion already committed to playback sets a lower bound on how quickly the avatar can fall silent~\cite{kravtsov2026avtr}.

Listener motion admits several plausible responses to the same utterance. Ng et al.\ model this variation by sampling facial reactions from the partner's speech and facial motion~\cite{ng2022learningtolisten}. INFP uses both audio tracks to infer when the avatar speaks or listens~\cite{zhu2024infp}. UniLS first learns spontaneous motion without audio, then conditions that motion on the two voices~\cite{chu2026unils}. Ki et al.\ use responses generated with the user's cues removed as negative examples during preference training~\cite{ki2026avatarforcing}.

Short clips from HDTF support evaluation of a speaker's lip synchronization~\cite{zhang2021flow,prajwal2020wav2lip}. For listeners, AVTR-1 tests whether the partner's speech helps predict a reaction after accounting for past listener motion and the speaker's movements~\cite{kravtsov2026avtr}. Live Avatar's GenBench adds sequences longer than five minutes to test whether appearance drifts over time~\cite{huang2026liveavatar}. Appendix~\ref{sec:benchmarks_understanding_avatars} reviews speech and avatar benchmarks.

\subsection{Real-Time Streaming Video Editing}
\label{sec:streaming_editing}

\subsubsection{Source Conditioning and Causal Distillation}
\label{sec:editing_formulation}
\label{sec:editing_distillation}

A live edit changes the requested content while preserving motion and appearance elsewhere. Early online stylization methods reduced flicker by warping features from the preceding frame~\cite{chen2017coherentstyle}. Lai et al.\ stabilized colorization and stylization with a recurrent filter over original and processed frames, without computing optical flow at inference~\cite{lai2018blindconsistency}.

\begin{figure*}[t]
\centering
\includegraphics[width=\textwidth]{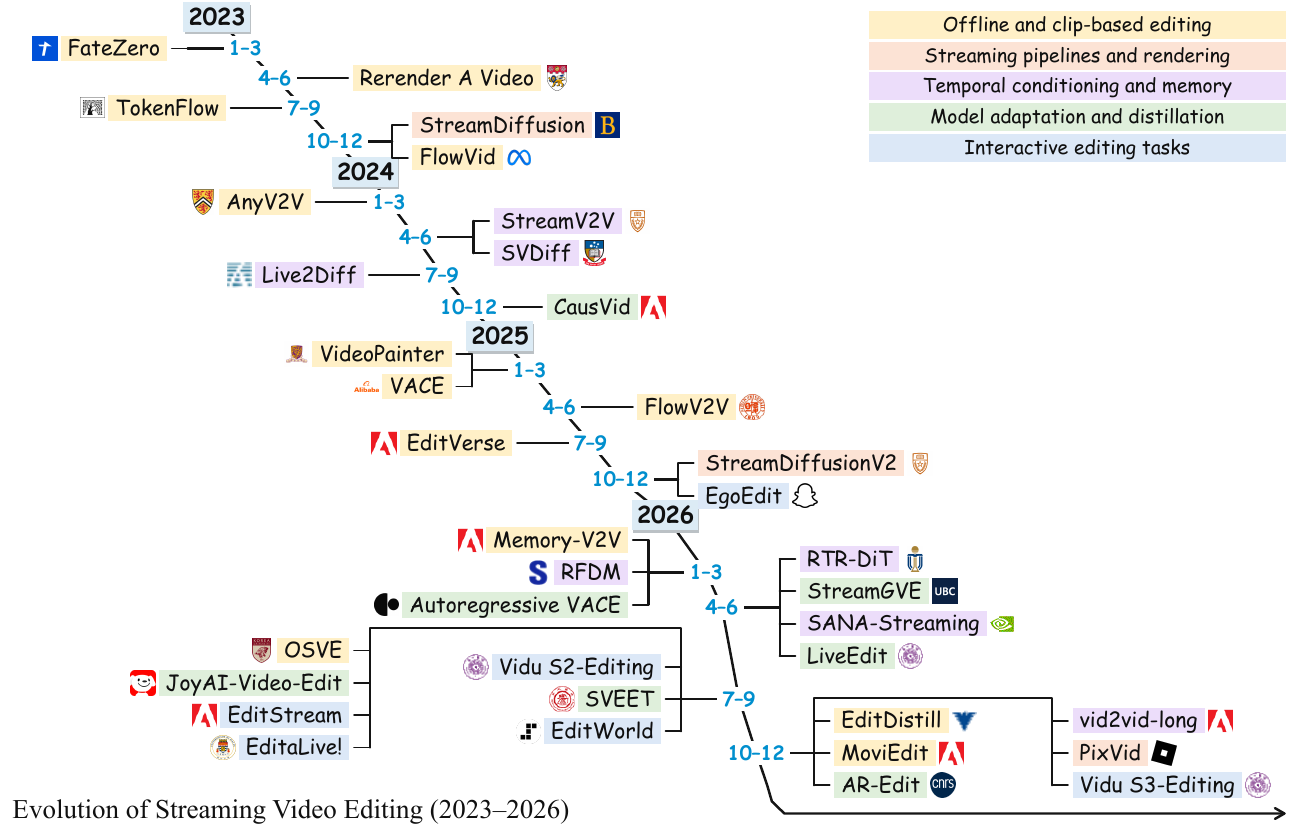}
\caption{Evolution of streaming video editing methods. Blue numbers mark month ranges. Label colors group methods by contribution.}
\label{fig:streaming_editing_timeline}
\end{figure*}

Given the current source chunk $z^{\mathrm{src}}_{\Omega_j}$, control $c_j$, and retained source and edit history $\mathcal H_j$, the editor generates
\begin{equation}
\begin{aligned}
\widehat{z}_{\Omega_j} &= G_\theta\!\left(\epsilon_j;\,\mathcal H_j,\,z^{\mathrm{src}}_{\Omega_j},\,c_j\right),\\
\mathcal H_{j+1} &= \mathcal U\!\left(\mathcal H_j,\,\widehat{z}_{\Omega_j},\,
z^{\mathrm{src}}_{\Omega_j},\,c_j\right).
\end{aligned}
\label{eq:streaming_editing}
\end{equation}
Equation~\eqref{eq:streaming_editing} excludes later source chunks. Collecting a chunk of $n_{\mathrm{rgb}}(b)$ input RGB frames (corresponding to $b$ latent frames) delays the first frame by $n_{\mathrm{rgb}}(b)-1$ frame intervals. Frame-level causality also requires a source encoder with zero lookahead.

\medskip\noindent\textbf{From clip editing to streaming.}
Clip editors propagate changes through diffusion features~\cite{qi2023fatezero,geyer2024tokenflow}, edited keyframes~\cite{yang2023rerender,ku2024anyv2v,editdistill2026}, or optical flow~\cite{liang2024flowvid,wang2026flowv2v} (Fig.~\ref{fig:streaming_editing_timeline}). OSVE denoises a window in one step but needs every frame in that window~\cite{lim2026osve}. Decart's open-weight Lucy Edit processes clips, whereas its MirageLSD demonstration edits a live feed~\cite{decart2025lucy,decart2025miragelsd}.

SDEdit preserves source structure by denoising a partially noised input~\cite{meng2022sdedit}. StreamDiffusion pipelines denoising across incoming images~\cite{kodaira2025streamdiffusion}. To reduce flicker, Live2Diff attends to past and warm-up frames, StreamV2V retrieves earlier edited features, and SVDiff propagates a recurrent spatial state~\cite{xing2024live2diff,liang2024streamv2v,chen2025svdiff}. RFDM predicts the residual between the current target and the previous edited frame~\cite{salehi2026rfdm}.

\medskip\noindent\textbf{Representing the requested edit.}
A mask locates the edit, while an exemplar specifies appearance across poses~\cite{ju2026editverse,lin2026kiwiedit}. EditStream appends aligned inputs along feature channels and encodes unaligned references as separate tokens~\cite{zhou2026editstream}. Vidu S2-Editing releases each source frame after its matching target frame attends to it, retaining the reference~\cite{zhang2026vidus2}. Vidu S3-Editing keeps this frame-aligned conditioning on a sparse MoE backbone and stores only edited chunks in its temporal cache. It expands S2's style, garment, subject, and background edits to local object editing and visual effects~\cite{zhang2026vidus3}. EditaLive! animates an edited character reference with pose and expression from the source~\cite{li2026editalive}. An autoregressive VACE adaptation moves references into a separate conditioning path~\cite{jiang2025vace,fosdick2026vacear}. SVEET transfers a control module trained on a bidirectional backbone to a streaming model~\cite{hu2026sveet}.

\medskip\noindent\textbf{Few-step editing.}
Causal generators such as CausVid~\cite{yin2025causvid} can be adapted for editing without retraining. StreamGVE, originally called StreamEdit, couples source and target branches through self-attention~\cite{jiao2026streamedit}. AR-Edit extracts source attention values once and injects them while denoising from Gaussian noise~\cite{margaryan2026aredit}. LiveEdit uses chunkwise teacher forcing to adapt a bidirectional editor, then distills a four-step student~\cite{wang2026liveedit}. EditStream matches teacher and student velocity moments, while JoyAI-Video-Edit distills source and text guidance for two-step editing~\cite{zhou2026editstream,xiao2026joyaivideoedit}. To limit drift over longer edits, EditaLive! trains on its own rollout histories, Vidu S2-Editing and Vidu S3-Editing train with Self-Replay Forcing (Section~\ref{sec:generation_paradigms}), and SANA-Streaming reconstructs the source from its edits on unpaired long videos~\cite{li2026editalive,zhang2026vidus2,zhang2026vidus3,zhao2026sanastreaming}.

\subsubsection{Edit Preservation, Interactive Switching,\PaperTitleBreak and Live Serving}
\label{sec:editing_preservation_memory}
\label{sec:editing_live_systems}

\medskip\noindent\textbf{Reusing unchanged regions.}
LiveEdit uses the difference between the preceding edited and source latents to identify spatial positions $(u,v)$ that need fresh computation in chunk $j$~\cite{wang2026liveedit},
\begin{equation}
M^{\mathrm{edit}}_{j,u,v} = \mathbb{I}\!\left(\big\|\widehat{z}_{\Omega_{j-1},u,v} - z^{\mathrm{src}}_{\Omega_{j-1},u,v}\big\|_2 > \delta\right).
\label{eq:edit_mask_cache}
\end{equation}
In Eq.~\eqref{eq:edit_mask_cache}, the adaptive threshold $\delta$ selects the active region. Elsewhere the model reuses self-attention features. SmoothDiffusion-VE adapts cache length to frame similarity and interpolates skipped frames between neighboring edits, introducing lookahead for those frames~\cite{munir2026smoothdiffusion}. EgoEdit studies object replacement and removal under camera motion and hand occlusion~\cite{li2026egoedit}. NRVBench tests whether edited objects deform plausibly while their surroundings remain intact. Its VM-Edit baseline lets the foreground evolve while anchoring the background to the source during early denoising~\cite{qu2026nrvbench}.

To recover appearances on revisits, vid2vid-long retrieves past edits by matching source patches~\cite{parmar2026vid2vidlong}. SANA-Streaming combines recurrent and local softmax attention to retain detail within bounded memory~\cite{zhao2026sanastreaming}. Memory-V2V stores visual references across editing turns~\cite{lee2026memoryv2v}. MoviEdit's causal renderer follows a draft prepared across shots, so the full editor requires later footage~\cite{lee2026moviedit}.

\medskip\noindent\textbf{Changing an edit during playback.}
When a style prompt or reference changes, RTR-DiT resets its cross-attention cache and keeps the most recent frame in its temporal cache~\cite{lyu2026rtrdit}. StreamEval tests systems including XMax X2.0 and Vidu S2-Editing on timed reference switches and cancellations. Vidu S2-Editing scored $31.20/100$ for reference matching and $15/100$ on Edit Success, which also requires correct timing and preservation of unaffected content~\cite{streameval2026}. Spatial editing extends to reshooting a source in EditStream, editing stereo views in Vidu S2 and Vidu S3, and modifying a world during navigation in EditWorld~\cite{zhou2026editstream,zhang2026vidus2,zhang2026vidus3,liao2026wbenchediting}.

\medskip\noindent\textbf{End-to-end throughput.}
Latent editors encode and decode every chunk. Flash-VAED and FlashDecoder accelerate decoding~\cite{zhu2026flashvaed,kang2026flashdecoder}, PixVid replaces the decoder with a pixel prediction head~\cite{song2026pixvid}, and multi-GPU pipelining overlaps stages across accelerators (Section~\ref{sec:efficient_attention_parallel})~\cite{feng2025streamdiffusionv2}. SANA-Streaming reports 58\,FPS for the transformer and 24\,FPS end to end at $1280\times704$ on one RTX 5090~\cite{zhao2026sanastreaming}. JoyAI-Video-Edit averages 30.19\,FPS end to end over 81 frames at $720\times1280$ on one B200~\cite{xiao2026joyaivideoedit}. Vidu S2-Editing shares GPUs across its encoder, backbone, refiner, and decoder on a single timeline to cut idle time~\cite{zhang2026vidus2}. Vidu S3-Editing adds a one-step super-resolution refiner (FastVS$^2$R-Editing) with a stateful streaming VAE decoder. Combined with W4A8 quantization and a whole-network CUDA Graph, it edits 1080p video in real time on consumer GPUs~\cite{zhang2026vidus3}. Measuring control-to-display latency requires timing the first displayed frame that reflects a new instruction (Section~\ref{sec:user_centric_interaction_mechanisms}).

\begin{figure*}[!t]
\centering
\setlength{\abovecaptionskip}{6pt}
\includegraphics[width=\textwidth]{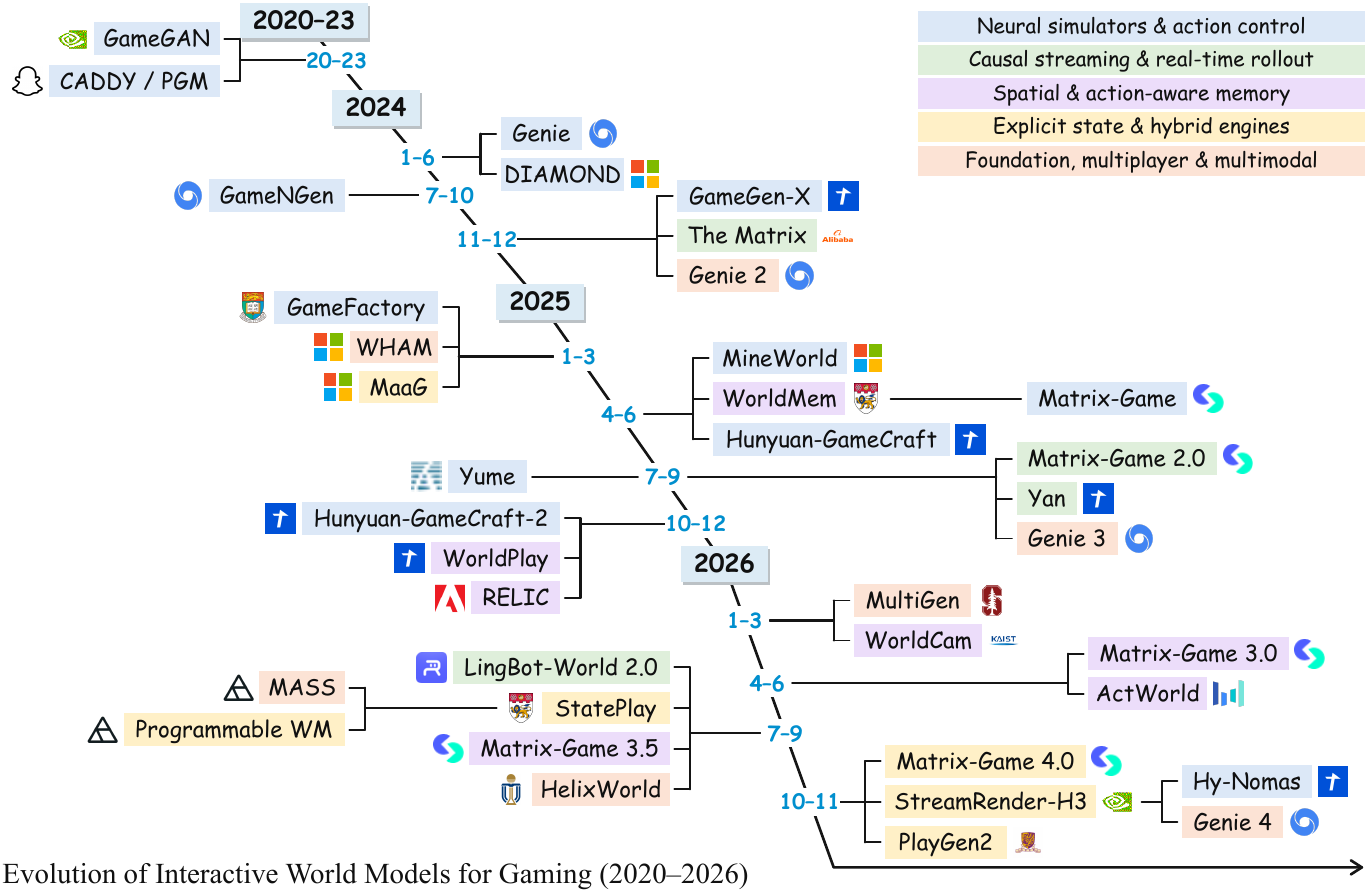}
\caption{Evolution of interactive world models for gaming. Blue numbers mark years first, then months. Label colors group methods by contribution.}
\label{fig:gaming_timeline}
\end{figure*}

\subsection{Interactive World Models and Gaming}
\label{sec:interactive_world_model_and_gaming}

A player who opens a door expects to find it open on return. In a multiplayer game, others must see the change from their own viewpoints. Figure~\ref{fig:gaming_timeline} traces how game simulators have represented player inputs and stored changes to the scene.

\subsubsection{Action Control, Latency, and Memory\PaperTitleBreak in Neural Game Simulators}
\label{sec:gaming_neural_simulators}
\label{sec:gaming_causal_memory}

At step $j$, a navigation input and an optional event command form $c_j=(a_j^{\mathrm{nav}},e_j)$. Given local history $\mathcal L_j$, the simulator can retrieve observations from memory $\mathcal M_j$ and update game state $s_j$ before sampling the next chunk with noise $\epsilon_j$:
\begin{equation}
\begin{aligned}
\mathcal R_j &= \operatorname{Read}\!\big(\mathcal Q(\mathcal L_j, c_j), \mathcal M_j\big), \\
s_{j+1} &= \mathcal T(s_j, c_j), \\
\widehat z_{\Omega_j} &= G_\theta\!\big(\epsilon_j;\, \mathcal L_j, \mathcal R_j, s_{j+1}, c_j\big),
\end{aligned}
\label{eq:gaming_loop}
\end{equation}
while $\mathcal L_j$ and $\mathcal M_j$ update across steps as in Eq.~\eqref{eq:memory_lifecycle} (using query builder $\mathcal Q$ and sampler $G_\theta$). In Eq.~\eqref{eq:gaming_loop}, video-only simulators omit the explicit transition $\mathcal T$~\cite{valevski2025gamengen}. On the critical path, the first visible response to a control input arrives after the control-to-display latency $\Delta_{\mathrm{resp}}$ in Eq.~\eqref{eq:control_to_display_latency} (Section~\ref{sec:user_centric_interaction_mechanisms}).

\noindent\textbf{Learning controls from gameplay.}
Early simulators predicted Atari frames from actions~\cite{oh2015atari}, advanced recurrent states between rendered frames~\cite{chiappa2017simulators}, and supplied simulated trajectories for training controllers~\cite{ha2018worldmodels,kaiser2020simple}. GameGAN added external memory for revisits~\cite{kim2020gamegan}. Diffusion engines include GameNGen (\emph{Doom}, 20\,FPS on one TPU)~\cite{valevski2025gamengen} and DIAMOND (Atari and \emph{Counter-Strike})~\cite{alonso2024diamond}. The Oasis block-building demo runs on a larger model than its public 500M-parameter checkpoint~\cite{quevedo2024oasis}.

CADDY and Genie learn discrete controls from footage without action labels~\cite{menapace2021caddy,bruce2024genie}. Playable Environments separates actor and camera motion~\cite{menapace2022playable}, while AdaWorld adapts latent actions to unfamiliar controls~\cite{gao2025adaworld}. VPT uses a small labeled sample to train an inverse dynamics model that infers keyboard and mouse actions in \emph{Minecraft} videos~\cite{baker2022vpt}.

\medskip\noindent\textbf{Navigation and events.}
Yume quantizes camera motion for keyboard control~\cite{mao2025yume}. Hunyuan-GameCraft unifies keyboard and mouse motion~\cite{li2025gamecraft}, while GameFactory transfers \emph{Minecraft} controls across visual styles~\cite{yu2025gamefactory}. Text can specify events as well as motion. PGM accepts desired states and action sequences~\cite{menapace2023pgm}. GameGen-X, Yume1.5, and GameCraft-2 use instructions to steer subsequent video~\cite{che2025gamegenx,mao2025yume15,tang2025gamecraft2}. Zing-0.5 accepts text and key presses during playback~\cite{chen2026zing05}, and Hy-Nomas follows successive instructions over variable-length segments~\cite{chen2026hynomas}.

\medskip\noindent\textbf{Input timing.}
MineWorld reports 4--7\,FPS with framewise decoding~\cite{guo2025mineworld}. PlayGen uses autoregressive diffusion for 2D and 3D games~\cite{yang2024playgen}. The Matrix streams windows under movement controls~\cite{feng2024thematrix}, Matrix-Game~2.0 distills a causal generator to reach 25\,FPS on one H100~\cite{he2025matrixgame2}, and Yan pairs video compression with sliding-window denoising~\cite{ye2025yan}. Pipelining denoising across chunks raises throughput~\cite{zou2026hiar}, but a mid-chunk reversal can still incur the wait in Eq.~\eqref{eq:control_to_display_latency}.

\medskip\noindent\textbf{Revisiting a location.}
Matrix-Game conditions on a reference image and recent motion~\cite{zhang2025matrixgame}. RELIC compresses past observations with their camera poses~\cite{hong2025relic}. WorldPlay, WorldCam, and Matrix-Game~3.0 retrieve history by camera geometry~\cite{sun2025worldplay,nam2026worldcam,wang2026matrixgame3}, whereas Matrix-Game~3.5 retrieves individual patches in 3D~\cite{qian2026matrixgame35}. A player can revisit the same pose after changing the scene. In WorldMem, timestamping stored views raised reconstruction PSNR from 23.17 to 25.12\,dB in its time-conditioning ablation~\cite{xiao2025worldmem}. ActWorld retains object identities and interaction events~\cite{xiong2026actworld}.

\subsubsection{Explicit Game State,\PaperTitleBreak Multiplayer Worlds, and Playability}
\label{sec:gaming_explicit_hybrid}
\label{sec:gaming_foundation_multimodal}

\noindent\textbf{Representing game rules.}
StateCraft maintains editable abstract state~\cite{venturoli2026statecraft}, while PERSIST updates a latent 3D scene~\cite{garcin2026persist}. MaaG learns event triggers and computes numerical updates outside the renderer~\cite{chen2025maag}, whereas StatePlay jointly predicts fighting-game frames, health, and timers~\cite{lin2026stateplay}. PlayGen2 updates an occupancy grid and individual entities independently of rendered frames, with 161\,ms serial backend latency in \emph{Doom} on an M4 Pro~\cite{zhang2026playgen2}.

Hybrid engines execute rules in code. Richter et al.\ used intermediate graphics buffers to enhance \emph{Grand Theft Auto V} frames~\cite{richter2023enhancement}. Programmable World Model translates instructions into executable rules~\cite{huang2026programmablewm}.
Its engine keeps track of objects even after they leave the player's view. In Code World Model, a coding agent writes a program that updates the world state~\cite{chen2026codeworldmodel}. At each step, the program renders a simplified view of the scene to guide video generation.

StreamRender-H3 renders each video chunk from the engine's semantic maps in two diffusion steps~\cite{li2026streamrenderh3}.
Matrix-Game~4.0 renders four-frame chunks from a game engine and reports 83.4\,FPS steady-state throughput with one denoising step and 112\,ms key-to-display latency (the gaming specialization of $\Delta_{\mathrm{resp}}$) at 480p on one RTX~5090~\cite{zhang2026matrixgame4}.

\medskip\noindent\textbf{Exploration and world editing.}
Google DeepMind demonstrated image-prompted worlds in Genie~2~\cite{bruce2024genie2}, 720p navigation at 24\,FPS in Genie~3~\cite{deepmind2025genie3}, and synchronized sound and dialogue in Genie~4~\cite{deepmind2026genie4}. HelixWorld generates camera-dependent stereo audio~\cite{ke2026helixworld}. Building on LingBot-World~\cite{gao2026lingbotworld}, LingBot-World~2.0 produces hour-long rollouts, though areas outside its context window can regenerate on revisits~\cite{gao2026lingbotworld2}. WHAM tests whether inserted objects persist~\cite{kanervisto2025wham}. Microsoft demonstrated live \emph{Quake II} play with WHAMM~\cite{msr2025whamm}.

\medskip\noindent\textbf{Multiplayer consistency.}
Solaris trains on its own rollouts and shares attention between two \emph{Minecraft} views so that a block placed by one player is visible to the other~\cite{savva2026solaris,huang2025selfforcing}. MultiGen uses editable shared memory~\cite{po2026multigen}. MASS learns joint state transitions in multiplayer \emph{Snake} and renders each player's view from that state~\cite{cai2026mass}. Hu et al.~\cite{hu2026multiplayerrae} condition on four players' actions to generate \emph{Rocket League} matches at 20\,FPS on one B200.

\medskip\noindent\textbf{Testing playability.}
StreamEval replays scripted inputs~\cite{streameval2026}. WMEval executes matched actions in Unity and the learned simulator to check outcomes against engine state~\cite{hu2026wmeval}. WorldRoamBench measures action following per frame and accounts for camera trajectory when scoring revisits~\cite{xu2026worldroambench}. Adaptive protocols let an agent choose its next move from the generated view. WorldProbe tests spatial exploration~\cite{wang2026worldprobe}, while PlayWorld compares progress toward common objectives across models~\cite{ding2026playworld} (Appendix~\ref{sec:benchmarks_evaluation}).

\subsection{Embodied AI}
\label{sec:embodied_ai}

\subsubsection{World-Action Models for Robot Control}
\label{sec:embodied_coupling}
\label{sec:embodied_grounding}
\label{sec:embodied_realtime}

In visual model-predictive control, Ebert et al.\ used video forecasts to plan pushes around obstacles and replanned after each new observation~\cite{ebert2017visualplanning}. More recent systems use video prediction in two ways (Fig.~\ref{fig:embodied_roadmap}). A world-action model (WAM) predicts actions and their visual consequences from the interaction history $\mathcal H_j$ and a goal $g$~\cite{lu2026wamsurvey}. A simulator predicts observations for actions supplied by a policy or planner. For an action chunk $a_{\Omega_j}$ and future visual latents $\widehat{z}_{\Omega_j}$, these distributions are
\begin{equation}
\begin{aligned}
\text{WAM policy:}\quad &p_\theta(\widehat{z}_{\Omega_j},a_{\Omega_j}\mid\mathcal H_j,g),\\
\text{World simulator:}\quad &p_\psi(\widehat{z}_{\Omega_j}\mid\mathcal H_j,a_{\Omega_j}).
\end{aligned}
\label{eq:embodied_roles}
\end{equation}
\begin{figure*}[t]
\centering
\includegraphics[width=\textwidth]{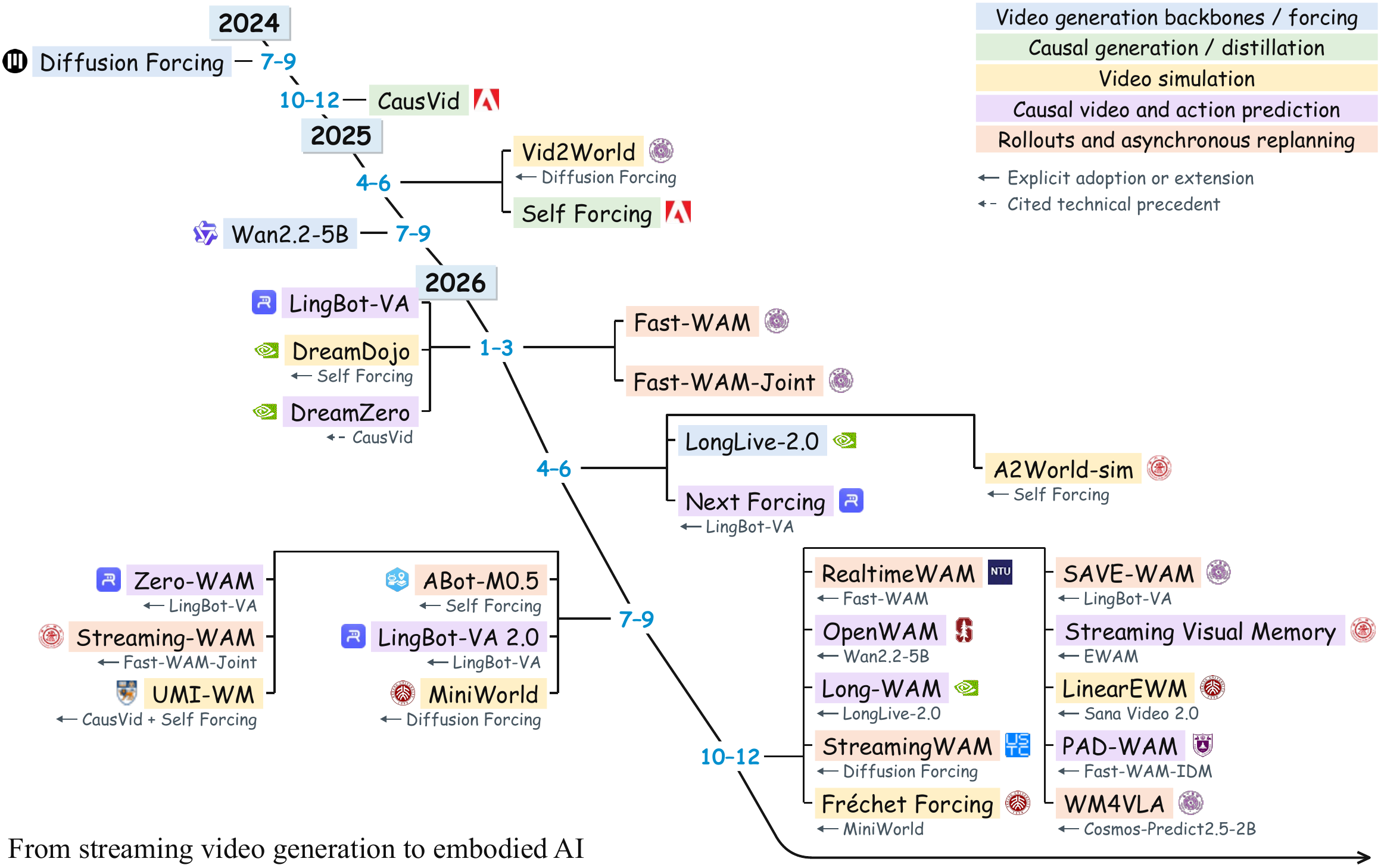}
\caption{Evolution of video prediction for robot control and simulation. Blue numbers mark month ranges. Label colors group methods by contribution.}
\label{fig:embodied_roadmap}
\end{figure*}

\medskip\noindent\textbf{From visual plans to actions.}
UniPi generates a video plan from a text goal and uses inverse dynamics to recover the commands between successive frames~\cite{du2023unipi}. DreamZero jointly denoises actions and video, while LingBot-VA trains its action expert to read partly denoised visual predictions~\cite{ye2026dreamzero,li2026lingbotva}. OpenWAM compares these prediction orders with action-first and independent generation on a common Wan~2.2-5B backbone~\cite{yu2026openwam}.
Cosmos Policy ranks candidate action sequences by predicting future observations and their expected returns~\cite{kim2026cosmospolicy}. Zero-WAM takes a human video demonstration as the task specification~\cite{zhou2026zerowam}. ABot-M0.5 learns fine-grained latent actions and trains its inverse-dynamics head on predicted video for mobile manipulation~\cite{chen2026abot}.

\begin{figure}[tbp]
\centering
\includegraphics[width=\columnwidth]{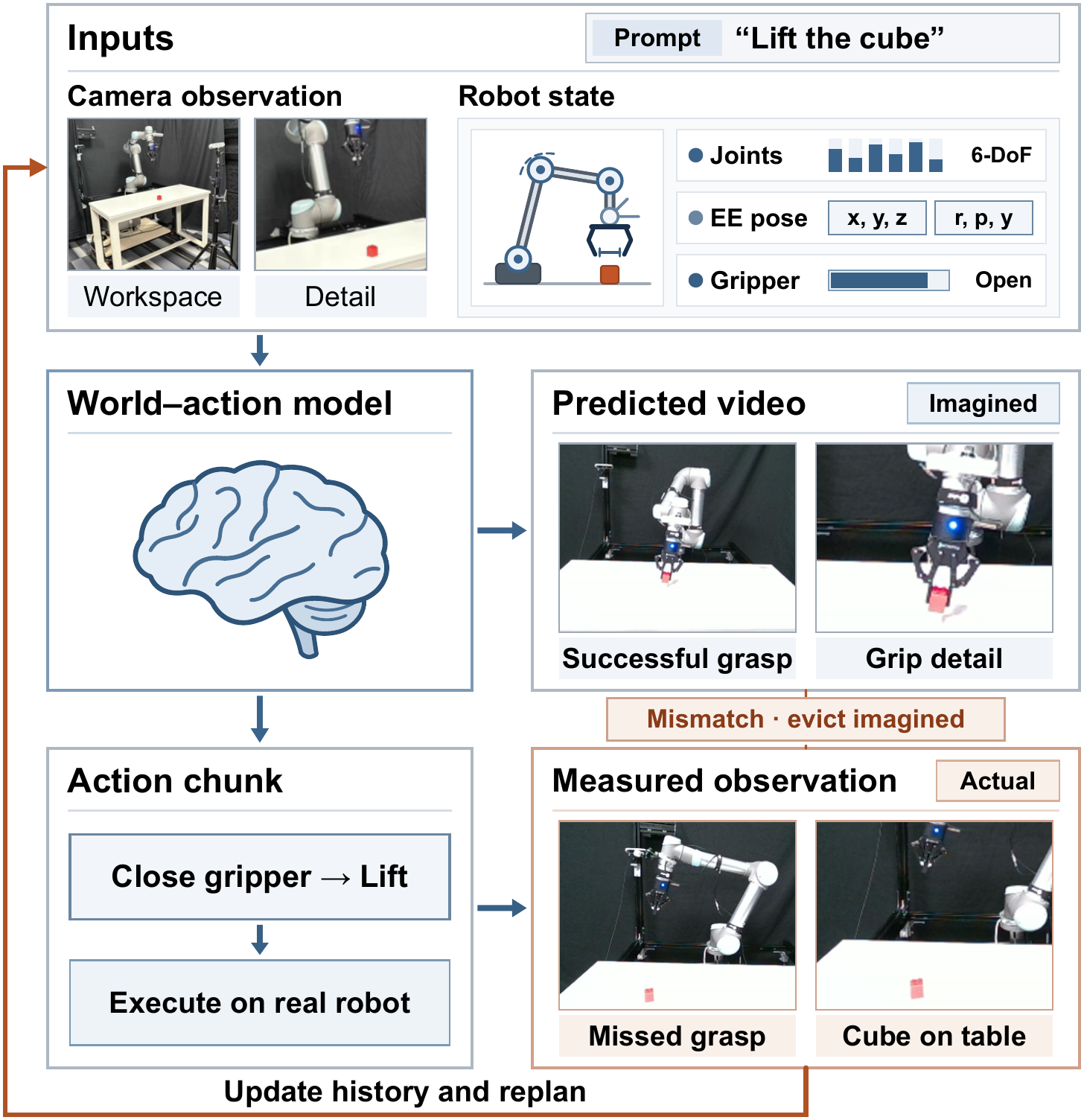}
\caption{Camera feedback after a robot acts. The model predicts a successful lift, but the cube remains on the table. The robot replans from the camera image. Photographs illustrating the predicted and observed outcomes come from separate physical trials in Xiao et al.~\cite{xiao2025dataassessment}, Appendix~H, Figs.~8--9 (\href{https://creativecommons.org/licenses/by/4.0/}{CC BY 4.0}).}
\label{fig:wam_closed_loop}
\end{figure}

\medskip\noindent\textbf{Feedback and observation history.}
If an object slips during a lift, the camera may show it on the table even as the model predicts a successful grasp. DreamZero replaces its predicted frames with camera observations before generating the next action chunk (Fig.~\ref{fig:wam_closed_loop})~\cite{ye2026dreamzero}.
Earlier observations can also distinguish stages of a task that look alike in the current frame. On simulated RoboCasa GR-1 tasks, Long-WAM with LongLive2.0-Robot initialization raised success from $63.3\%$ with only the current observation to $78.7\%$ with 19.2\,s of history~\cite{huang2026longwam,chen2026longlive2}.
EWAM with Streaming Visual Memory updates a fixed-size state as new frames arrive~\cite{zhang2026streamingvisualmemory}. StateWAM combines a 3D map with snapshots of earlier states~\cite{zhao2026statewam}.
LingBot-VA~2.0 pretrains jointly on video and actions~\cite{zhang2026lingbotva2}. Next Forcing supervises several future chunks during training~\cite{xu2026nextforcing}.

\medskip\noindent\textbf{Replanning during execution.}
Diffusion Policy executes a prefix of each predicted action sequence before replanning~\cite{chi2023diffusionpolicy}. ACT averages overlapping predictions for each control step on a bimanual robot~\cite{zhao2023act}. With asynchronous inference, the robot continues to move while the next chunk is computed. LingBot-VA forecasts the effects of commands already in flight. On three-stage tasks in RoboTwin~2.0 Easy, this raised success from $32.9\%$ under naive asynchronous execution to $85.6\%$~\cite{li2026lingbotva}.
Huang et al.'s Streaming-WAM conditions each update on the actions already scheduled. On a real paper-stamping task, mean episode time fell from 90\,s with synchronous Joint-WAM to 38\,s~\cite{huang2026streamingwam}. Ren et al.'s StreamingWAM adapts the position-dependent noise schedules of Streaming Diffusion Policy and Diffusion Forcing~\cite{hoeg2025streamingpolicy,chen2024diffusionforcing}. It denoises imminent actions first and reports 57.3\,ms per steady-state update on its real robot~\cite{ren2026streamingwam}.
WM4VLA predicts the camera view at the start of the next action chunk~\cite{ji2026wm4vla}. SAVE-WAM uses fresh observations to check pending actions and trigger replanning~\cite{xie2026savewam}.

DreamZero-Flash decouples action and video denoising schedules, and RealtimeWAM passes visual features to a one-step action expert as each transformer block completes~\cite{ye2026dreamzero,lv2026realtimewam}. Fast-WAM uses future video prediction only during training. On real-robot towel folding, its inference time was 190\,ms per call, compared with 810\,ms for its video-first inverse-dynamics variant~\cite{yuan2026fastwam}.
KIWI~\cite{bai2026kiwi} and PAD-WAM~\cite{sun2026padwam} decide whether to predict future states before each action chunk.

\subsubsection{Action-Conditioned World Simulators}
\label{sec:embodied_simulators}

In a closed-loop simulation, generated observations feed back to the policy. Vid2World adapts a video diffusion model for causal, action-conditioned prediction~\cite{huang2025vid2world}. UMI-WM jointly predicts the two wrist-camera views from each arm's camera pose and gripper width~\cite{guo2026umiwm}.
LinearEWM predicts the head and wrist camera views from gripper states and end-effector poses~\cite{yan2026linearewm}.
A2World-sim uses self-forcing to expose the model to its own rollout errors during training~\cite{huang2026a2world,huang2025selfforcing}. Hou et al.\ evaluate Fr\'echet Forcing on MiniWorld over $4{,}001$ frames of held-out DROID trajectories, measuring visual fidelity as errors accumulate~\cite{zhao2026miniworld,zhao2026frechet}.

In $\mathrm{VP}^2$, perceptual video metrics were unreliable predictors of success when the models were used to plan simulated manipulation~\cite{tian2023vp2}. SimplerEnv compares policy rankings in matched simulated and physical trials~\cite{li2024simpler}. DreamDojo was pretrained on $44{,}000$ hours of egocentric human video. Across policy checkpoints, simulated and physical scores on 20 fruit-packing scenes were highly correlated ($r=0.995$), although the simulator often overestimated how many fruits the robot packed~\cite{gao2026dreamdojo}. To model failed attempts, World-VLA-Loop trains on both successes and near misses, then updates its reward-predicting simulator with rollouts from the improved policy~\cite{liu2026worldvlaloop}.
\mbox{WorldReforge} trains on simulated slips and missed grasps~\cite{zhao2026worldreforge}. WorldTruth checks whether simulated failures match those in reference videos~\cite{worldmind2026worldtruth}.
Appendix~\ref{sec:benchmarks_embodied} details the evaluation protocols.
}%

\section{Future Works}
\label{sec:future_work}
Closing the remaining gap between visually plausible rollouts and dependable real-time interaction (Sections~\ref{sec:core_technologies}--\ref{sec:interactive_systems}) hinges on five open directions: advancing full-duplex interaction and digital humans (Section~\ref{sec:future_full_duplex}), building dynamic editable long-horizon memory (Section~\ref{sec:future_editable_world_state}), reducing physical interaction latency on edge hardware (Section~\ref{sec:future_latency_aware_scheduling}), strengthening physical grounding and multi-agent consistency (Section~\ref{sec:future_physical_grounding}), and preserving edits to multiple objects across turns (Section~\ref{sec:future_user_corrections}).

\subsection{Full-Duplex Interaction and Digital Humans}
\label{sec:future_full_duplex}
Full-duplex audiovisual agents still need to move beyond speech-driven turn-taking (Section~\ref{sec:higgs_interaction_policies}).
Current systems often miss visual cues, such as a raised hand versus a nod under identical audio~\cite{mazumdar2026videofdb}.
Although native audiovisual models align turn-taking and synthesis on one timeline~\cite{huang2026wanstreamer,shen2026nativeomni,cao2026duo}, dynamic compute allocation remains unsolved.
Future designs need adaptive visual sampling~\cite{hu2026fastbench} that catches brief user gestures without delaying outgoing responses.

Digital humans add embodied synthesis challenges on top of turn-taking (Section~\ref{sec:digital_humans_interaction}).
Beyond pausing speech, avatars must yield visibly by turning, nodding, and reacting while listening.
Committed playback audio also sets a lower bound on how fast an avatar can stop~\cite{kravtsov2026avtr}.
Future schedulers should commit speech and lip sync in short windows while planning arm motion further ahead.
When interrupted, the avatar can drop uncommitted speech and lip motion while easing out of ongoing gestures.
Validating both fronts calls for paired trials with identical audio and contrasting user gestures.
Such benchmarks should measure gesture-to-silence and gesture-to-acknowledgment delays on interruptions, alongside false-pause rates on encouraging cues.

\subsection{Dynamic Editable Long-Horizon World Memory}
\label{sec:future_editable_world_state}
Long-horizon interactive generation exposes three tightly coupled memory bottlenecks~\cite{xiao2025worldmem,ma2026stevobench,streameval2026}.
First, KV caches and static 3D scene representations~\cite{hong2025relic,sun2025worldplay,wu2025spmem} retain outdated geometry when objects move, or users edit a region outside the current field of view, causing stale states to reappear upon revisits.
Second, mid-stream prompt switches and edit cancellations force a trade-off between KV recomputation latency~\cite{yang2025longlive} and detail loss from flushing intermediate history~\cite{yesiltepe2025infinityrope}.
Third, learning retention and eviction policies end to end requires propagating credit across many chunks, which remains costly when gradients are truncated at chunk boundaries~\cite{zhuang2026sgf,zhang2026connectedselfforcing}.
Pairing editable 4D world-state representations~\cite{garcin2026persist,venturoli2026statecraft,choi2026l3gworld} with learned memory routers~\cite{zhu2026learningtomemorize} offers a promising path toward selectively updating, evolving, and rolling back scene states over hour-long sessions, even when action logs across viewpoints are incomplete.

\subsection{Reducing Interaction Latency on Edge Devices}
\label{sec:future_latency_aware_scheduling}
Deploying interactive streaming generation on commodity GPUs and edge hardware requires sustaining smooth playback while minimizing physical control-to-display latency $\Delta_{\mathrm{resp}}$ (Section~\ref{sec:real_time_generation}).
On the modeling side, combining few-step causal distillation~\cite{zhao2026causalforcingpp,lin2025aapt} with quantization-aware training~\cite{huang2026qvgen,hu2026tempokv} lowers per-step denoising cost, while linear or sparse attention~\cite{chen2026sana,zhang2026sla} complements adaptive causal tokenizers and decoder-free pixel heads~\cite{yan2025elastictok,chou2026fastframes,song2026pixvid}.
Beyond per-step speedups, latency-aware scheduling directly governs responsiveness during mid-stream control changes: StreamDiffusionV2~\cite{feng2025streamdiffusionv2} adapts batch size to per-frame deadlines, ShowNow~\cite{song2026shownow} speculatively prepares frames for likely next actions, and Swerve~\cite{duan2026swerve} revises in-flight denoising when input shifts mid-chunk.

Crucially, large chunks sustain throughput during steady camera motion yet trap stale motion inside queued frames after an abrupt reversal.
A preemption-aware runtime~\cite{yin2026vllm} should jointly condition chunk length, denoising step budget, and selective frame regeneration on the latest user input and playback queue.
Evaluating such designs under matched hardware and resolution budgets calls for reversal-latency audits that jointly track tail (e.g., 95th-percentile) reversal-to-display latency, subsequent trajectory accuracy, and visual quality stability.

\subsection{Physically Grounded World Models\PaperTitleBreak and Multi-Agent Simulation}
\label{sec:future_physical_grounding}
Predicting how a scene evolves under physical interaction remains a core weakness of generative video models: even visually realistic rollouts frequently violate contact mechanics, material deformation, or secondary physical effects~\cite{motamed2025physicsiq,qu2026nrvbench,fu2026effecterase}.
Programmable engines can enforce physical constraints as they update the world state~\cite{huang2026programmablewm,zhang2026matrixgame4}. The challenge is to preserve them across video chunks. For example, if a ball hits a wall as one chunk ends, one can compare the rebound angle and timing in the next chunk with the simulator's predictions.
In embodied settings, real-time visual, tactile, and proprioceptive feedback can correct state predictions after each action~\cite{bu2025agibot,li2026lingbotva}.

Extending interactive simulation to multi-agent worlds adds a shared-state consistency challenge: one participant's action can modify the environment outside other participants' current viewpoints.
Scaling shared-state simulation beyond a small number of viewpoints~\cite{savva2026solaris,po2026multigen} requires principled mechanisms to propagate local observations from one agent into the shared world state governing all peers' views, ensuring that off-screen object changes persist accurately when another participant later enters that region.

\subsection{Multi-Object Editing Across Turns}
\label{sec:future_user_corrections}
In live video editing and interactive creation, users frequently refine an instruction only after observing its rendered effect, requiring the system to localize the disputed change without undoing previously accepted edits.
Recent agentic frameworks begin to address iterative control---VideoBanana~\cite{zhang2026videobanana} supports versioned clip revision and undo, while StateStream~\cite{zhou2026statestream} verifies generated frames before advancing its plan or memory---yet carrying targeted corrections forward seamlessly inside an ongoing stream remains open.
Drawing on robotics methods that learn online from spoken user corrections~\cite{shi2024yell}, a promising avenue is training streaming editors on multi-turn editing dialogues that pair corrective feedback directly with the visual frames that triggered it.
For instance, after accepting a background or surface edit and then seeing the wrong object moved, a brief clarification (e.g., ``I meant the blue cup'') should selectively revert the mis-executed motion and apply the intended edit while preserving earlier accepted changes across subsequent frames, providing a clear basis for evaluating both correction accuracy and multi-turn edit persistence.

Multi-object editing remains open when users refer to edited attributes absent from the source video.
Transferring a logo onto a recolored cup, for example, must preserve earlier edits across motion.
Beyond spatial attention isolation~\cite{long2026coinve200k}, future editors should store object-level links in history $\mathcal H_j$ (Eq.~\eqref{eq:streaming_editing}).
Binding each source track to its active edits and rendered appearance grounds references in the displayed frame.
Jointly updating linked tracks also prevents stale edits from reappearing after occlusion.
Evaluating such persistence calls for extending timed benchmarks~\cite{streameval2026} with varied occlusion lengths and capture-to-display delays.
Per-frame checks should verify edited and untouched objects, measuring convergence time and exposing transient duplicated logos.

\section{Conclusion}
\label{sec:conclusion}
Our survey offers a systematic, system-level examination of interactive streaming video generation, tracing the shift from offline clip synthesis to continuous visual generation inside closed perception--action loops.
We organize the core technical stack into four interdependent pillars (Section~\ref{sec:core_technologies}): perception and online control, causal streaming generation, history and persistent memory, and real-time serving and acceleration.
Causal schedules set which frames a new input can affect, bounded memory governs what prior state persists, and co-designed codecs and runtimes determine when the response becomes observable ($\Delta_{\mathrm{resp}}$, Eq.~\eqref{eq:control_to_display_latency}).
Following that, we synthesize how these pillars integrate across five live application domains (Section~\ref{sec:interactive_systems})---scene manipulation and full-duplex audiovisual agents, conversational digital humans, real-time video editing, playable neural worlds, and embodied AI---and compile streaming datasets, benchmarks, and closed-loop evaluation protocols in Appendix~\ref{sec:datasets_evaluation}.

Looking ahead, advancing interactive streaming video generation toward general-purpose real-time visual interfaces hinges on several open directions (Section~\ref{sec:future_work}): unifying native full-duplex perception and causal generation with instant interruption handling; building dynamic, editable long-horizon world memory; reducing physical control-to-display latency on edge hardware via preemption-aware scheduling; strengthening physical grounding and multi-agent state consistency; and revising streaming outputs through multi-turn user feedback, alongside standardized closed-loop evaluation under matched hardware budgets (Appendix~\ref{sec:datasets_evaluation}).

\par\FloatBarrier
\Needspace{12\baselineskip}
\addvspace{2\baselineskip}
\beginappendix
\section{Datasets, Benchmarks, and Evaluation Protocols}
\label{sec:datasets_evaluation}
\subsection{Datasets}
\label{sec:datasets}

Interactive streaming systems across video generation, gaming, editing, online multimodal understanding, digital humans, and embodied robotics require single-shot temporal continuity, aligned multimodal/duplex streams, source--target editing pairs, 3D/4D geometric labels, and observation--action trajectories rather than short offline clips; Table~\ref{tab:datasets_all} summarizes a representative subset of these corpora.

\begin{table*}[!t]
  \centering
  \caption{Representative Datasets Adopted Across Interactive Streaming Video Generation, Video Editing, Multimodal Understanding, Digital Humans, and Embodied World-Action Models.}
  \label{tab:datasets_all}
  \scriptsize
  \setlength{\tabcolsep}{4pt}
  \renewcommand{\arraystretch}{1.07}
  \begin{tabular}{@{}l l l l@{}}
    \toprule
    \textbf{Dataset / Corpus} & \textbf{Scale} & \textbf{Annotations / Modalities} & \textbf{Primary Role} \\
    \midrule
    \multicolumn{4}{@{}l}{\textbf{Streaming Video Generation:} \textit{Pretraining, Long-Take, and Distillation Corpora}} \\
    WebVid-10M~\cite{bain2021frozen} / InternVid~\cite{wang2024internvid} / Panda-70M~\cite{chen2024panda} & 10.7M--234M & Alt-text / LLM captions & Base T2V pretraining \\
    VidProM~\cite{wang2024vidprom} / VideoUFO~\cite{wang2025videoufo} & 1.67M / 1.1M & Real-user prompts & Online DMD distillation \\
    MiraData~\cite{ju2024miradata} / LVD-2M~\cite{xiong2024lvd2m} & 330K--2M, 720p+ & Uncut long takes & Minute-scale continuation \\
    Koala-36M~\cite{wang2025koala36m} / OpenVid~\cite{nan2024openvid} / Action100M~\cite{chen2026action100m} & 1M--147M segs & Dense text, action trees & Cut-free causal adaptation \\
    \addlinespace[2pt]
    \multicolumn{4}{@{}l}{\textbf{Streaming Video Generation:} \textit{3D/4D Spatial and Driving World Corpora}} \\
    RealEstate10K~\cite{zhou2018stereo} / ScanNet++~\cite{yeshwanth2023scannetpp} & 80K + 460 scenes & SLAM poses, 3D scans & Camera control \& revisit \\
    DL3DV-10K~\cite{ling2024dl3dv} & 10.5K tours, 4K & Dense COLMAP poses & Persistent 3D memory \\
    nuScenes~\cite{caesar2020nuscenes} / Waymo~\cite{sun2020waymo} / OpenDV-2K~\cite{yang2024opendv2k} & 2K+ logs / 2K\,h & Pose, LiDAR, drive text & Driving world models \\
    SpatialVID~\cite{wang2026spatialvid} / OmniWorld~\cite{zhou2026omniworld} & 2.7M / 600K+ seqs & 4D pose, depth, flow & Dynamic 4D modeling \\
    \addlinespace[2pt]
    \multicolumn{4}{@{}l}{\textbf{Streaming Video Generation:} \textit{Gameplay, Exploration, and Explicit-State Corpora}} \\
    MineRL~\cite{guss2019minerl} / VPT~\cite{baker2022vpt} / MineDojo~\cite{fan2022minedojo} & 60M\,fr.\ / 70K\,h / 730K & Key/mouse, voxel states & Voxel world simulators \\
    Sekai~\cite{li2025sekai} / OGameData~\cite{che2025gamegenx} & 8.7K\,h / 1M & Ego trajectories, controls & Open-world exploration \\
    WildWorld~\cite{li2026wildworld} & 108M+\,fr., 1080p & 450+ actions, state, depth & Explicit-state ARPG worlds \\
    Sekai2~\cite{he2026sekai2} / WorldRover-10M~\cite{xu2026worldrover} & 2.8K\,h / 203\,h & $360^\circ$ loops, 16b depth & Loop-closed revisit \& 3D \\
    Solaris~\cite{savva2026solaris} / GameNGen / DIAMOND~\cite{valevski2025gamengen,alonso2024diamond} & 12.6M\,fr. / play logs & Multi-agent \& RL action logs & Multiplayer \& game sim \\
    \midrule
    \multicolumn{4}{@{}l}{\textbf{Video Editing:} \textit{Foundational Instruction and Mask-Localized Corpora}} \\
    InsV2V~\cite{cheng2024insv2v} / VIVID-10M~\cite{hu2024vivid10m} & 400K / 9.7M & Text instr., region masks & Early paired \& local V2V \\
    InsViE-1M~\cite{wu2025insvie1m} / Se\~norita-2M~\cite{zi2025senorita2m} & 1.0M / 2.0M & Filtered specialist teachers & Multi-task V2V teachers \\
    OpenVE-3M~\cite{he2025openve3m} / UnicEdit-10M~\cite{huang2025unicedit10m} & 3.0M / 10.0M & 8 tasks, verified reasoning & Open-domain editing base \\
    \addlinespace[2pt]
    \multicolumn{4}{@{}l}{\textbf{Video Editing:} \textit{2026 Multi-Task, Reference, Compositional, and Reverse-Target Corpora}} \\
    Ditto-1M~\cite{bai2026ditto1m} / FFP~\cite{huang2026ffp300k} / ReCo~\cite{zhang2026reco500k} & 300K--1.0M, 720p & Edited keyframe, masks & Causal V2V distillation \\
    Kiwi-RefVIE~\cite{lin2026kiwiedit} / Sparkle~\cite{lin2026sparkle} & 476K / 140K, 720p & Visual refs, FG/BG Canny & Ref.-guided \& BG swap \\
    EffectErase~\cite{fu2026effecterase} / VOID~\cite{motamed2026void} / VEFX~\cite{gao2026vefxbench} & 96K+ / 5K rated & Shadows, physics, rankings & Physical removal \& reward \\
    Goku-2M~\cite{liang2026goku} / CoinVE-200K~\cite{long2026coinve200k} & 2.0M / 200K+, HD & Multi-edit prompts, SAM & Compositional \& motion V2V \\
    RefVideo-6M~\cite{zi2026refvideo6m} & 5M vid + 1M img & 10 visual/spatial cue types & Reverse-target real videos \\
    \addlinespace[2pt]
    \multicolumn{4}{@{}l}{\textbf{Video Editing:} \textit{2026 Live-Streaming, Avatar, and Multi-Shot Corpora}} \\
    EgoEditData~\cite{li2026egoedit} & 93.6K pairs, 720p+ & Hand--object masks, text & Live egocentric editing \\
    CharEdit-50K~\cite{li2026editalive} & 50K live pairs & Reverse ref., pose/SMIRK & Live character broadcasting \\
    MoviEdit-87K~\cite{lee2026moviedit} / PhysEdit~\cite{qian2026physeditworld} & 86.6K + world & Cross-shot cinema, physics & Multi-shot \& world editing \\
    \midrule
    \multicolumn{4}{@{}l}{\textbf{Understanding \& Digital Humans:} \textit{Streaming Multimodal Understanding, Live Scene Control, and Full-Duplex Corpora}} \\
    VideoLLM-online~\cite{chen2024videollmonline} / EyeWO~\cite{yu2025eyes} & Ego4D streams & Timestamped narrations, QA & Causal streaming VLMs \\
    Live-CC-5M~\cite{chen2025livecc} & 5.05M clips & Synced live ASR transcripts & Real-time video commentary \\
    Force / Motion Control~\cite{gillman2025forceprompting,wang2026streamforce} & Synthetic + tracks & Point/wind forces, 2D tracks & Live scene manipulation \\
    Moshi / Higgs Duplex~\cite{defossez2024moshi,boson2026higgsduplex} & Multi-T tokens & Dual-track AV, overlap, tools & Full-duplex AV agents \\
    \addlinespace[2pt]
    \multicolumn{4}{@{}l}{\textbf{Understanding \& Digital Humans:} \textit{Talking-Head, Full-Body, and Dyadic Conversational Avatar Corpora}} \\
    VoxCeleb2~\cite{chung2018voxceleb2} & 1M+ utt., 6.1K IDs & In-the-wild speech + faces & Audio-visual pretraining \\
    HDTF~\cite{zhang2021flow} & 15.8\,h, 362 vids & 720p/1080p clean speech & High-res talking heads \\
    MEAD~\cite{wang2020mead} & 60 actors, 8 emot. & Multi-view audio, emotions & Expressive facial control \\
    CelebV-HQ / -Text~\cite{zhu2022celebvhq,yu2023celebvtext} & 35K--70K clips & Facial attributes, text cues & Identity \& text-guided faces \\
    EMTD / EchoMimicV2~\cite{meng2025echomimicv2} & 160\,h + 110 test & 1080p half-body, hand pose & Speech + upper-body gestures \\
    ViCo~\cite{zhou2022vico} / DyConv~\cite{zhu2024infp} / DyStream~\cite{chen2026dystream} & 483+ dyadic clips & Dual-speaker AV, nod/gaze & Dyadic listening \& turn-taking \\
    \midrule
    \multicolumn{4}{@{}l}{\textbf{Embodied AI:} \textit{Real-Robot Manipulation Corpora}} \\
    RoboNet~\cite{dasari2019robonet} / RT-1~\cite{brohan2022rt1} & 162K / 130K & 7 arms / 13 mobile bots & EEF \& base; early world sim \\
    BridgeData V2~\cite{walke2023bridgedata} / RH20T~\cite{fang2023rh20t} & 60K / 110K+ & WidowX / 7 arms; RGB-D, F/T & Tabletop \& force--torque \\
    Open X-Embodiment~\cite{openx2024} & 1.0M+ traj. & 22 robots (527 skills) & Cross-embodiment WAM base \\
    DROID~\cite{khazatsky2024droid} & 76K / 350\,h & Franka 7-DoF; stereo + wrist & In-the-wild WAM \& 4K rollout \\
    AgiBot World~\cite{bu2025agibot} & 1.0M+ / 2.98K\,h & Bimanual + tactile; 8 views & Long bimanual WAM training \\
    RoboCOIN~\cite{wu2026robocoin} / RoboMIND 2.0~\cite{hou2026robomind2} / Open-H~\cite{nelson2026openh} & 124K--330K & Dual-arm, tactile, surgical & Multi-platform \& medical WAM \\
    \addlinespace[2pt]
    \multicolumn{4}{@{}l}{\textbf{Embodied AI:} \textit{Human Action Priors and Egocentric Corpora}} \\
    SSv2~\cite{goyal2017something} / EPIC-100~\cite{damen2022rescaling} / Ego(Exo)4D~\cite{grauman2022ego4d,grauman2024egoexo4d} & 100\,h--3.7K\,h & Human ego (+ synced exo) & Motion \& dynamics priors \\
    UMI~\cite{chi2024universal} & Wild-scalable & Handheld grippers; fisheye & SLAM 6-DoF wrist simulation \\
    EgoScale~\cite{zheng2026egoscale} / DreamDojo-HV~\cite{gao2026dreamdojo} & 20.9K / 44K\,h & Daily human egocentric & 22-DoF hand \& latent actions \\
    \addlinespace[2pt]
    \multicolumn{4}{@{}l}{\textbf{Embodied AI:} \textit{Synthetic Engines and Failure-Augmented Rollouts}} \\
    GigaWorld-0~\cite{gigaworld2025} / InternData-A1~\cite{interndata2025} & 630K+ / 7.4K\,h & 4 robots + generative 3D & Physics-randomized data \\
    X2Real~\cite{ruan2026x2real} / Failure Rollouts~\cite{liu2026worldvlaloop} & 300\,h + online & Single/bimanual + slips & DAG tasks \& failure calibration \\
    Reforge~\cite{zhao2026worldreforge} & 62K trajectories & Object poses and contacts & Grasp failures in simulation \\
    \bottomrule
  \end{tabular}
\end{table*}

\subsubsection{Streaming Video Generation, Gaming,\PaperTitleBreak and Editing Datasets}
\label{sec:datasets_streaming_video}
\label{sec:datasets_editing}

\noindent\textbf{Pretraining, Long-Take, and 3D/4D World Corpora.}
Causal streaming generators (Table~\ref{tab:datasets_all}) build on web-scale video--text backbones~\cite{bain2021frozen,wang2024internvid,chen2024panda} refined with cut-filtered dense captions~\cite{nan2024openvid,wang2025koala36m} and hierarchical action labels~\cite{chen2026action100m}. Online distillation relies on real-user prompt banks~\cite{wang2024vidprom,wang2025videoufo} and uncut minute-scale takes~\cite{xiong2024lvd2m,ju2024miradata} to prevent shot-cut corruption. For camera control and persistent memory, static 3D scans~\cite{zhou2018stereo,yeshwanth2023scannetpp,ling2024dl3dv} and driving logs~\cite{caesar2020nuscenes,sun2020waymo,yang2024opendv2k} have evolved into dynamic 4D corpora~\cite{wang2026spatialvid,zhou2026omniworld}, loop-closed $360^\circ$ revisits~\cite{he2026sekai2,xu2026worldrover}, and explicit-state or multiplayer gameplay streams~\cite{guss2019minerl,li2025sekai,li2026wildworld,wu2026multiworld,savva2026solaris}.

\medskip\noindent\textbf{Paired, Reference-Guided, and Live Editing Corpora.}
Because real before/after video pairs are scarce, live editing supervision (Eq.~\eqref{eq:streaming_editing}, Section~\ref{sec:streaming_editing}; Table~\ref{tab:datasets_all}) progressed from synthetic instruction pairs and masked local edits~\cite{cheng2024insv2v,hu2024vivid10m} to multi-task teacher corpora~\cite{zi2025senorita2m,he2025openve3m,bai2026ditto1m}. Recent releases target reference guidance, physical side effects, and multi-instruction composition~\cite{lin2026kiwiedit,fu2026effecterase,liang2026goku,long2026coinve200k}, alongside \emph{reverse-target real-video} pairs~\cite{zi2026refvideo6m} that avoid synthetic blur and domain-specific streams for egocentric, avatar, and multi-shot editing~\cite{li2026egoedit,li2026editalive,lee2026moviedit}.

\subsubsection{Streaming Understanding, Full-Duplex,\PaperTitleBreak and Digital Human Datasets}
\label{sec:datasets_understanding_avatars}

\noindent\textbf{Streaming Perception, Live Control, and Full-Duplex Streams.}
Online visual reasoning (Section~\ref{sec:streaming_multimodal_perception}) shifts from offline video QA to timestamped egocentric narration streams~\cite{chen2024videollmonline,yu2025eyes} and million-scale live speech--video commentary such as Live-CC-5M~\cite{chen2025livecc} (Table~\ref{tab:datasets_all}). Direct scene control (Section~\ref{sec:live_video_interaction}) relies on synthetic force--video pairs and tracked trajectories~\cite{gillman2025forceprompting,wang2026streamforce}, whereas full-duplex audiovisual agents~\cite{defossez2024moshi,boson2026higgsduplex} require aligned multi-track streams annotated with overlapping speech, barge-ins, side conversations, and asynchronous tool traces.

\medskip\noindent\textbf{Talking-Head, Full-Body, and Dyadic Avatar Corpora.}
Streaming digital humans (Section~\ref{sec:digital_humans}) build on in-the-wild speech--face pretraining (VoxCeleb2~\cite{chung2018voxceleb2}), clean HD talking-head corpora (HDTF~\cite{zhang2021flow}), multi-view emotion and text-annotated face collections (MEAD~\cite{wang2020mead}, CelebV-HQ/-Text~\cite{zhu2022celebvhq,yu2023celebvtext}), and the EMTD test set for upper-body gestures~\cite{meng2025echomimicv2}. ViCo~\cite{zhou2022vico} pairs speech with listener reactions, while DyConv~\cite{zhu2024infp} captures unscripted two-person conversations. Training data also include RealTalk clips~\cite{chen2026dystream} and balanced samples of speaking and listening from SpeakerVid-5M and other recordings~\cite{sun2026streamavatar}.

\subsubsection{Embodied AI and World-Action Datasets}
\label{sec:datasets_embodied}

\noindent\textbf{Real-Robot and Cross-Embodiment Corpora.}
Paired robot trajectories (Table~\ref{tab:datasets_all}) ground WAMs and neural simulators (Eq.~\eqref{eq:embodied_roles}, Section~\ref{sec:embodied_ai}) in executable motor spaces. Early single-arm and force--torque benchmarks~\cite{dasari2019robonet,brohan2022rt1,walke2023bridgedata,fang2023rh20t} expanded into cross-embodiment pooling~\cite{openx2024} and calibrated in-the-wild views~\cite{khazatsky2024droid}, while recent bimanual, tactile, mobile, and surgical collections~\cite{bu2025agibot,wu2024robomind,wu2026robocoin,hou2026robomind2,nelson2026openh} extend kinematic grounding to long-horizon contact-rich manipulation.

\medskip\noindent\textbf{Egocentric Human Priors and Failure-Inclusive Data.}
To bypass teleoperation bottlenecks, embodied models incorporate hardware-decoupled human video~\cite{goyal2017something,damen2022rescaling,grauman2022ego4d,chi2024universal}, scaling past $10^4$ hours via retargeted hand joints~\cite{hoque2025egodex,zheng2026egoscale} and self-supervised latent actions~\cite{gao2026dreamdojo}. Because expert-only demonstrations cause \emph{optimism bias} in neural simulators (Section~\ref{sec:embodied_simulators}), synthetic engines~\cite{gigaworld2025,interndata2025} are increasingly paired with DAG-verified subtasks~\cite{ruan2026x2real} and on-policy failure rollouts~\cite{liu2026worldvlaloop}.

\subsection{Benchmarks and Evaluation Protocols}
\label{sec:benchmarks_evaluation}

Offline clip metrics such as FVD~\cite{unterthiner2018towards} miss closed-loop streaming failures; interactive suites must jointly audit proactive perception and turn-taking, long-horizon drift, revisit and edit consistency, lip/dyadic reactivity, and physical execution latency, with a representative subset \mbox{compiled in Table~\ref{tab:benchmarks_all}}.

\begin{table*}[!t]
  \centering
  \caption{Representative Benchmarks and Closed-Loop Evaluation Protocols Across Interactive Streaming Video Generation, Video Editing, Multimodal Understanding, Digital Humans, and Embodied AI.}
  \label{tab:benchmarks_all}
  \scriptsize
  \setlength{\tabcolsep}{4pt}
  \renewcommand{\arraystretch}{1.04}
  \begin{tabular}{@{}l l l l@{}}
    \toprule
    \textbf{Benchmark / Protocol} & \textbf{Scope / Scale} & \textbf{Core Metrics} & \textbf{Primary Diagnostic} \\
    \midrule
    \multicolumn{4}{@{}l}{\textbf{Streaming Video \& World Gen.:} \textit{Clip Quality, Physics, and Long-Horizon Drift}} \\
    VBench~\cite{huang2024vbench} / EvalCrafter~\cite{liu2024evalcrafter} & 2--5\,s; 946 / 700 & 16--17 visual/motion dims & Clip quality \& parity \\
    VisionReward~\cite{xu2024visionreward} / T2V-Comp.~\cite{sun2024t2vcompbench} & Short--Long; 700+ & 29-dim critic, binding & Preference \& RL alignment \\
    VBench-Long (VBench++)~\cite{huang2024vbenchlong} & 30--60\,s+; 40--946 & Windowed drift ($\Delta Q$) & Long-horizon exposure bias \\
    Physics-IQ~\cite{motamed2025physicsiq} / VideoPhy-2~\cite{bansal2025videophy2} / VBench-2~\cite{zheng2025vbench2} / PAI~\cite{zhou2026paibench} & Short--Med.; 3.9K+ & 6D/metric \& intuitive physics & Physical world compliance \\
    \addlinespace[2pt]
    \multicolumn{4}{@{}l}{\textbf{Streaming Video \& World Gen.:} \textit{Action Control, Driving, and Multi-Turn Interaction}} \\
    WorldScore~\cite{duan2025worldscore} / DrivingGen~\cite{zhou2026drivinggen} & 3K tasks / 14 WMs & Camera/3D/ego consistency & Trajectory \& driving fidelity \\
    MIND~\cite{ye2026mind} / WorldMark~\cite{xu2026worldmark} & 20--60\,s; 250--500 & Revisit memory, WASD dyn. & Closed-loop action control \\
    iWorld-Bench~\cite{fang2026iworldbench} / Omni-WB~\cite{wu2026omniworldbench} & 4.9K / 1.1K cases & Action follow, multi-view & Cross-domain world eval \\
    WBench(-Edit)~\cite{ying2026wbench,liao2026wbenchediting} / WorldExam~\cite{yang2026worldexam} & 10--45\,s; 1K turns & Control, reactivity, edits & Multi-turn causal reactivity \\
    WorldRoamB.~\cite{xu2026worldroambench} / WorldProbe~\cite{wang2026worldprobe} / PlayWorld~\cite{ding2026playworld} & Long roam / agents & Horizon stab., agent task SR & Playability \& spatial drift \\
    \addlinespace[2pt]
    \multicolumn{4}{@{}l}{\textbf{Streaming Video \& World Gen.:} \textit{Hidden-State Memory and Live Sessions}} \\
    ViewBench~\cite{xiang2026viewbench} / MBench~\cite{zhang2026mbench} & Long loop; 12 dims & Ray loop drift, retention & Structured long-term memory \\
    StEvo~\cite{ma2026stevobench} / WorldMemBench~\cite{zhou2026worldmembench} / WanderBench~\cite{li2026wanderbench} & 3--35\,s; 260--745 & Off-screen prog., $R_1\!\to\!R_3$ & Hidden state \& revisit decay \\
    WBench-Long~{\hypersetup{citecolor=black}\cite{ying2026wbenchlong}} & 1--60\,min, 840 sessions & Rotation error, revisit success & Control drift \& spatial memory \\
    StreamAV~\cite{liu2026streamavbench} / StreamEval~\cite{streameval2026} & 15--300\,s; 300 sess. & Exec., state, AV sync & 5-task live streaming audit \\
    \midrule
    \multicolumn{4}{@{}l}{\textbf{Video Editing:} \textit{Foundational and Open-Domain V2V Suites}} \\
    DAVIS-Edit / TGVE(+)~\cite{ponttuset2017davis,wu2023tgve,singer2024eve} & 16--64\,fr.; 100$\times$4 & PickScore, CLIP, WarpErr & Classic V2V baseline eval \\
    EditBoard~\cite{chen2025editboard} / VE-Bench~\cite{sun2025vebench} / FiVE~\cite{li2025fivebench} & Short; 420+ clips & MOS VQA, masked PSNR & Fidelity \& local preservation \\
    OpenVE-Bench~\cite{he2025openve3m} & 65--129\,fr.; 431 & MLLM compliance, consist. & Standard streaming V2V parity \\
    \addlinespace[2pt]
    \multicolumn{4}{@{}l}{\textbf{Video Editing:} \textit{2026 Gated, Reference, Physics, and Multi-Shot Suites}} \\
    EditVerseBench~\cite{ju2026editverse} / IVEBench~\cite{chen2026ivebench} & Up to 1K\,fr.; 600 & VLM align, quality, fidelity & High-res multi-cat.\ V2V \\
    NRVBench~\cite{qu2026nrvbench} / RefVIE-Bench~\cite{lin2026kiwiedit} & 60--150\,fr.; 195+ & NRVE-Acc, ref.\ harmony & Non-rigid physics \& refs \\
    VEFX-Bench~\cite{gao2026vefxbench} / Sparkle-Bench~\cite{lin2026sparkle} & 81\,fr.; 300--458 & Edit Exclusivity, FG/BG dyn. & Over-editing \& BG relighting \\
    Goku-Bench~\cite{liang2026goku} / OmniEdit~\cite{miao2026omnieditbench} / CoinVE~\cite{long2026coinve200k} & 65--201\,fr.; 1K+ & Gated score, checklists & Motion \& multi-edit V2V \\
    MoviEdit-Bench~\cite{lee2026moviedit} & 15\,s (4--6 cuts) & X-shot consist., MFS & Cross-shot target binding \\
    \addlinespace[2pt]
    \multicolumn{4}{@{}l}{\textbf{Video Editing:} \textit{2026 Causal and Live-Session Editing Suites}} \\
    EgoEditBench~\cite{li2026egoedit} / LiveEdit~\cite{wang2026liveedit} / AR-Edit~\cite{margaryan2026aredit} & Live chunks; 120+ & Hand/BG PSNR, FPS & Zero-lookahead causal V2V \\
    LongV2VBench~\cite{xiao2026joyaivideoedit} / V2VCamPose~\cite{zhou2026editstream} / CharEdit~\cite{li2026editalive} & 60\,s+; 210--472 & HoleFill, ID-SIM, E2E FPS & 1-min drift, reshoot \& avatars \\
    WBench-Edit~\cite{liao2026wbenchediting} / StreamEval~\cite{streameval2026} & 10--300\,s; 120+ & Success, Removal, $\Delta_{\mathrm{resp}}$ & Live switching \& edit removal \\
    \midrule
    \multicolumn{4}{@{}l}{\textbf{Understanding \& Digital Humans:} \textit{Streaming Multimodal Understanding and Full-Duplex Dialogue Suites}} \\
    StreamingBench~\cite{lin2024streamingbench} & 900 vids, 4.5K QA & 18 real-time/omni/ctx tasks & Causal streaming MLLM gap \\
    OVO-Bench~\cite{li2025ovobench} & 644 vids, 2.8K ann. & Backward, live, forward acc. & Timestamped online video QA \\
    LiveSports-3K~\cite{chen2025livecc} / FastBench~\cite{hu2026fastbench} & 3K sports / high-dyn. & Commentary win, fast-cue acc. & High-motion live perception \\
    ProactiveVideoQA~\cite{wang2025proactivevideoqa} & Continuous streams & PAUC (text + trigger time) & Proactive visual initiative \\
    InteractionBench~\cite{song2026interactionbench} & 812 videos, 1,060 items & Content, timing, silence compliance & False alarms on near misses \\
    Full-Duplex-Bench v1.5~\cite{lin2026duplexbench} & Overlap speech tests & Pause, backchannel, barge-in & Full-duplex turn-taking \\
    $\tau$-Voice~\cite{ray2026tauvoice} & 278 domain tasks & Pass@1, Pass$^3$, noise robust. & Voice agent tool completion \\
    \addlinespace[2pt]
    \multicolumn{4}{@{}l}{\textbf{Understanding \& Digital Humans:} \textit{Talking-Head Parity, Dyadic Listening, and Live Streaming Avatar Protocols}} \\
    HDTF~\cite{zhang2021flow} / EMTD~\cite{meng2025echomimicv2} & 362 vids / 110 clips & FID, FVD, CSIM, LSE-C/D~\cite{prajwal2020wav2lip} & Visual, ID \& lip-sync parity \\
    ViCo~\cite{zhou2022vico} / DyConv~\cite{zhu2024infp} & Dyadic face-to-face & L1/FD, diversity, head sync & Responsive listening motion \\
    Live / StreamAvatar~\cite{huang2026liveavatar,sun2026streamavatar} & Multi-minute streams & RTF, TTFF, $\Delta_{\mathrm{resp}}$, ID drift & Infinite rollout \& latency \\
    DyStream~\cite{chen2026dystream} / Avatar Forcing~\cite{ki2026avatarforcing} & Dual-speaker streams & Reactivity, barge-in cancel & Full-duplex avatar turns \\
    \midrule
    \multicolumn{4}{@{}l}{\textbf{Embodied AI:} \textit{Manipulation, OOD, Memory, and Reasoning Suites}} \\
    Meta-World~\cite{yu2020metaworld} / RLBench~\cite{james2020rlbench} / Robomimic~\cite{mandlekar2021what} & MuJoCo/Copp.; 100+ & Task SR, sample eff. & Classic MBRL \& IL baselines \\
    CALVIN~\cite{mees2022calvin} / LIBERO~\cite{liu2023libero} & 34--130 tabletop tasks & Chain len., mean SR & Standard WAM evaluation \\
    BEHAVIOR-1K~\cite{li2023behavior1k} / ManiSkill3~\cite{tao2024maniskill3} / OGBench~\cite{park2025ogbench} & Home, GPU, GC-RL & Task SR, FPS, stitching & Mobile, GPU RL \& GC WMs \\
    RoboTwin 2.0~\cite{chen2025robotwin2} / RoboCasa365~\cite{nasiriany2026robocasa365} & 50 biman. / 365 kitchen & Rand.\ SR, context SR & Bimanual \& multi-sec history \\
    LIBERO-X~\cite{wang2026liberox} / Colosseum V2~\cite{morgan2026colosseumv2} / RoboMME~\cite{dai2026robomme} & L1--L5 shifts; 16 mem. & OOD $\Delta\mathrm{SR}$, token SR & OOD \& non-Markov memory \\
    RoboEscape~\cite{RoboEscape} & 100 levels, 5 tiers & Escape rate, mean progress & Long-horizon reasoning \\
    \addlinespace[2pt]
    \multicolumn{4}{@{}l}{\textbf{Embodied AI:} \textit{Control Planning, Sim-to-Real, and Neural Evaluators}} \\
    $\mathrm{VP}^2$~\cite{tian2023vp2} / WorldSimB.~\cite{qin2025worldsimbench} / EWMBench~\cite{yue2025ewmbench} & MPC \& 4 WM envs & MPC SR, IDM SR & Control-centric WM utility \\
    SimplerEnv~\cite{li2024simpler} / PolaRiS~\cite{jain2026polaris} / X2Real~\cite{ruan2026x2real} & Calibrated Isaac/3D & Sim--real $r$, DAG prog. & Hardware-calibrated sim \\
    WoW-Eval~\cite{fan2026wowworldeval} / RoboWM~\cite{jiang2026robowmbench} & Real-to-sim execution & Step exec.\ \& sim SR & Physical video executability \\
    WorldEval~\cite{li2025worldeval} / WorldArena 2.0~\cite{shang2026worldarena2} / Ctrl-World~\cite{guo2025ctrlworld} & Neural sim, tactile, RL & EWMScore, $r$, MMRV & Neural policy eval \& bias \\
    WorldTruth~\cite{worldmind2026worldtruth} & 506 templates, 50 tasks & Failure-event preservation & 14 failure modes \\
    \addlinespace[2pt]
    \multicolumn{4}{@{}l}{\textbf{Embodied AI:} \textit{Physical Arenas and Asynchronous Timing}} \\
    RoboArena~\cite{atreya2025roboarena} / ManipArena~\cite{sun2026maniparena} & Multi-lab real robots & Blind crowd Elo & Open-world physical ranking \\
    Async Real-Time WAM~\cite{ye2026dreamzero,yuan2026fastwam,lv2026realtimewam} & Folding, bussing, slips & $t_{\mathrm{inf}}$, $T_{\mathrm{ep}}$, recovery & Latency Pareto \& recovery \\
    \bottomrule
  \end{tabular}
\end{table*}

\subsubsection{Streaming Video Generation, Gaming,\PaperTitleBreak and Editing Benchmarks}
\label{sec:benchmarks_streaming_video}
\label{sec:benchmarks_editing}

\noindent\textbf{Clip Quality, Physics, and World-Memory Suites.}
Short-clip suites~\cite{huang2024vbench,liu2024evalcrafter,xu2024visionreward} verify teacher--student parity after causal distillation (Table~\ref{tab:benchmarks_all}), complemented by intuitive and metric 6D physics audits~\cite{motamed2025physicsiq,bansal2025videophy2,zheng2025vbench2,upadhyay2026worldbench,zhou2026paibench,chen2026pvbench}. Over 30--240\,s streams, VBench-Long (VBench++)~\cite{huang2024vbenchlong} (alongside Movie Gen Bench~\cite{polyak2024moviegen}) evaluates per-dimension segmented and long--short consistency; as a complementary start-to-end diagnostic over equal-length windows $W_1,\ldots,W_K$ under a higher-is-better quality score $Q$, we summarize \emph{windowed quality drift} as
\begin{equation}
  \Delta Q = Q(W_1) - Q(W_K).
  \label{eq:temporal_drift}
\end{equation}
Whereas Eq.~\eqref{eq:temporal_drift} tracks passive quality decay over extended rollouts, interactive suites must also test control obedience and state persistence. For online control, playability, and persistent memory, recent benchmarks standardize driving and cross-domain action obedience~\cite{duan2025worldscore,zhou2026drivinggen,ye2026mind,xu2026worldmark,fang2026iworldbench,ying2026wbench}, long-horizon spatial roaming and agent-played game objectives~\cite{xu2026worldroambench,wang2026worldprobe,ding2026playworld}, loop-closure retention~\cite{xiang2026viewbench,zhang2026mbench}, state changes outside the camera's view (StEvo-Bench~\cite{ma2026stevobench}), and multi-revisit decay ($R_1\to R_3$~\cite{zhou2026worldmembench,li2026wanderbench}).
\mbox{WBench-Long}~{\hypersetup{citecolor=black}\cite{ying2026wbenchlong}} uses inverse actions to test whether models can recover earlier views across 120 environments.

\medskip\noindent\textbf{Gated Editing, Live Sessions, and Latency Profiling.}
Video editing evaluation (Table~\ref{tab:benchmarks_all}) has shifted from clip similarity and masked preservation~\cite{wu2023tgve,li2025fivebench,bian2025videopainter,he2025openve3m} to explicit anti-copying protocols---including VEFX-Bench's three-axis \emph{Edit Exclusivity} evaluation~\cite{gao2026vefxbench} and OmniEdit-Bench's \emph{accuracy-gated score}~\cite{miao2026omnieditbench}, which scales preservation $P$, realism $R$, and consistency $C$ by normalized accuracy $\widehat{A} = A/5$ (with weights $0.50, 0.20, 0.15, 0.15$):
\[
  \mathrm{Score}_{\mathrm{gated}} = w_A A + \widehat{A}\big(w_P P + w_R R + w_C C\big).
\]
Zero-lookahead streaming suites audit Eq.~\eqref{eq:streaming_editing} across egocentric, minute-scale, camera-reshoot, and avatar broadcasts~\cite{li2026egoedit,wang2026liveedit,xiao2026joyaivideoedit,zhou2026editstream,li2026editalive}. StreamEval~\cite{streameval2026} measures visual quality, command following, and the ability to apply and undo reference-guided edits across five tasks and 300 timed sessions (15--300\,s). Complementing such video task scores, closed-loop evaluations should jointly profile throughput $f_{\mathrm{out}}$, $\mathrm{NFE}_j$, peak memory, time to first frame (TTFF), and physical control-to-display latency $\Delta_{\mathrm{resp}}=t_{\mathrm{disp}}-t_{\mathrm{ctrl}}$.

\subsubsection{Streaming Understanding, Full-Duplex,\PaperTitleBreak and Digital Human Benchmarks}
\label{sec:benchmarks_understanding_avatars}

\noindent\textbf{Streaming Perception and Full-Duplex Agent Suites.}
Evaluating online understanding (Sections~\ref{sec:streaming_multimodal_perception} and~\ref{sec:higgs_audiovisual_generation}) requires timestamped, non-lookahead benchmarks (Table~\ref{tab:benchmarks_all}).
StreamingBench~\cite{lin2024streamingbench} evaluates real-time visual, omni-source, and contextual understanding, while OVO-Bench~\cite{li2025ovobench} separates backward tracing, real-time perception, and forward active responding.
LiveSports-3K~\cite{chen2025livecc} and FastBench~\cite{hu2026fastbench} stress high-motion streams.
ProactiveVideoQA~\cite{wang2025proactivevideoqa} scores response content jointly with trigger timing via PAUC.
InteractionBench~\cite{song2026interactionbench} measures control-to-display latency from each query or event trigger on the video timeline.
Full-Duplex-Bench v1.5~\cite{lin2026duplexbench} and $\tau$-Voice~\cite{ray2026tauvoice} audit overlap yielding, backchanneling, and verifiable tool completion under acoustic noise.
VideoFDB~\cite{mazumdar2026videofdb} further tests whether visual cues such as gaze and head movements change an agent's responses across two-person calls.

\medskip\noindent\textbf{Talking-Head Parity and Streaming Avatar Protocols.}
Standard short-clip benchmarks on HDTF~\cite{zhang2021flow} and EMTD~\cite{meng2025echomimicv2} report image/video quality (FID, FVD), identity preservation (CSIM), and SyncNet lip-sync metrics (LSE-C, LSE-D~\cite{prajwal2020wav2lip}). ViCo~\cite{zhou2022vico} tests listener reactions, while DyConv~\cite{zhu2024infp} covers head motion during both speaking and listening. Because short clips miss long-session drift and interruption overshoot (Section~\ref{sec:digital_humans_realtime}), streaming protocols~\cite{huang2026liveavatar,sun2026streamavatar,chen2026dystream,ki2026avatarforcing} release packetized dual-speaker audio incrementally and jointly audit RTF (Eq.~\eqref{eq:avatar_rtf}), TTFF, $\Delta_{\mathrm{resp}}$, speaking/listening reactivity, barge-in cancellation, and multi-minute identity drift.

\subsubsection{Embodied AI Benchmarks and Closed-Loop Protocols}
\label{sec:benchmarks_embodied}

\noindent\textbf{Simulation, OOD, and Memory-Centric Suites.}
Embodied benchmarks (Table~\ref{tab:benchmarks_all}) evaluate both roles of Eq.~\eqref{eq:embodied_roles} (Section~\ref{sec:embodied_ai}). Classic visuomotor suites such as LIBERO remain standard WAM testbeds~\cite{yu2020metaworld,mees2022calvin,liu2023libero,chen2025robotwin2}. Newer benchmarks stress multi-second history scaling~\cite{nasiriany2026robocasa365}, compound OOD shifts~\cite{wang2026liberox,morgan2026colosseumv2}, non-Markovian memory under bounded token budgets~\cite{dai2026robomme}, and long-horizon reasoning and physical interaction in embodied agents~\cite{RoboEscape}.

\medskip\noindent\textbf{Neural Evaluators and Physical Timing Arenas.}
Because visual metrics correlate poorly with control success, MPC and simulator-execution suites~\cite{tian2023vp2,wu2024ivideogpt,ayalew2026claw,zhang2026worldinworld,fan2026wowworldeval,jiang2026robowmbench} test physical validity directly, while hardware-calibrated simulators---including SimplerEnv~\cite{li2024simpler}, PolaRiS~\cite{jain2026polaris}, RoboDojo~\cite{chen2026robodojo}, and X2Real~\cite{ruan2026x2real}---narrow the visual--physics gap. Learned neural evaluators~\cite{li2025worldeval,quevedo2025worldgym,shang2026worldarena,shang2026worldarena2,guo2025ctrlworld,gao2026dreamdojo,tseng2026sc3eval} audit checkpoint ranking across $N_{\mathrm{ckpt}}$ checkpoints with real $\{y_i\}_{i=1}^{N_{\mathrm{ckpt}}}$ and simulated $\{\widehat{y}_i\}_{i=1}^{N_{\mathrm{ckpt}}}$ success rates via Pearson $r$, false-positive audits~\cite{liu2026worldvlaloop}, and Mean Maximum Rank Violation:
\[
  \begin{aligned}
    \mathrm{MMRV} &= \frac{1}{N_{\mathrm{ckpt}}}\sum_{i=1}^{N_{\mathrm{ckpt}}} \max_{1 \le k \le N_{\mathrm{ckpt}}} |y_i - y_k| \\
    &\quad \cdot \mathbb{I}\!\left(\mathrm{sign}(\widehat{y}_i - \widehat{y}_k) \neq \mathrm{sign}(y_i - y_k)\right).
  \end{aligned}
\]
On hardware, multi-lab blind arenas~\cite{atreya2025roboarena,sun2026maniparena,zhou2025autoeval} and asynchronous protocols~\cite{ye2026dreamzero,yuan2026fastwam,huang2026streamingwam} pair Elo and success rate with chunk latency $t_{\mathrm{inf}}$, replanning interval $\Delta t_{\mathrm{replan}}$, episode time $T_{\mathrm{ep}}$, and slip recovery (Fig.~\ref{fig:wam_closed_loop}).

\FloatBarrier

\Needspace{8\baselineskip}

\end{document}